\documentclass[pdflatex,sn-nature]{sn-jnl}

\usepackage{graphicx}
\usepackage{multirow}
\usepackage{amsmath,amssymb,amsfonts,amsthm}
\usepackage{mathrsfs}
\usepackage[title]{appendix}
\usepackage{xcolor}
\usepackage{textcomp}
\usepackage{manyfoot}
\usepackage{booktabs}
\usepackage{array}
\usepackage{algorithm}
\usepackage{algorithmicx}
\usepackage{algpseudocode}
\usepackage{listings}
\usepackage{bm}
\usepackage{tikz}
\usepackage{placeins}
\usepackage{lineno}

\setcounter{topnumber}{2}
\setcounter{totalnumber}{3}
\usetikzlibrary{arrows.meta,positioning}

\graphicspath{{figures/}}
\newcommand{\nTraceMaps}{2{,}000}


\newcommand{\DeclareTableAsset}[2]{%
  \expandafter\newcommand\csname tableasset@#1\endcsname[1]{#2}%
}
\newcommand{\tableasset}[2][!htbp]{%
  \ifcsname tableasset@#2\endcsname
    \csname tableasset@#2\endcsname{#1}%
  \else
    \PackageError{tables}{Unknown table asset: #2}{Check the key in tables.tex.}%
  \fi
}

\DeclareTableAsset{hm_networks}{%
\begin{table}[#1]\centering\footnotesize\setlength{\tabcolsep}{3pt}
\caption{\textbf{Permeability reconstruction and 10-year forecast errors.} Values are means $\pm$ sample standard deviations across 24 reservoirs. RMSE compares ensemble means or MAP estimates with true log-permeability and FE responses. Near-well errors use grid points within 6~m of the producer (temperature) or injector (pressure). The conditioned prior incorporates only local permeability measurements at 17 locations. MAP, ES-MDA and NUTS also use temperature and pressure histories through 4.02 years. Bold indicates the lowest mean error in each column. Supplementary Tables~\ref{tab:inverse_well_scores} and~\ref{tab:hm_metrics} give well-response interval widths and additional spatial error metrics, respectively.}
\label{tab:hm_networks}
\begin{tabular*}{\textwidth}{@{\extracolsep{\fill}}lrrrrr@{}}\toprule
 & \multicolumn{3}{c}{Field RMSE} & \multicolumn{2}{c}{Near-well RMSE} \\
\cmidrule(lr){2-4}\cmidrule(l){5-6}
Estimate & $\log_{10}k$ (dec) & $\Delta T$ (K) & $\Delta p$ (MPa) & $T_{\rm prod}$ (K) & $p_{\rm inj}$ (MPa) \\ \midrule
Prior & $1.013\,\pm\,0.162$ & $12.675\,\pm\,3.028$ & $15.772\,\pm\,11.171$ & $6.770\,\pm\,6.191$ & $17.140\,\pm\,11.733$ \\
\textcolor{black}{Conditioned prior} & $0.766\,\pm\,0.179$ & $9.360\,\pm\,2.781$ & $3.124\,\pm\,4.714$ & $5.033\,\pm\,4.584$ & $3.166\,\pm\,4.986$ \\
MAP & $0.706\,\pm\,0.207$ & $7.664\,\pm\,2.497$ & $0.476\,\pm\,0.350$ & $\mathbf{1.615\,\pm\,1.210}$ & $0.349\,\pm\,0.320$ \\
ES-MDA & $0.713\,\pm\,0.237$ & $6.909\,\pm\,1.988$ & $0.519\,\pm\,0.310$ & $1.919\,\pm\,1.477$ & $0.416\,\pm\,0.319$ \\
NUTS & $\mathbf{0.679\,\pm\,0.218}$ & $\mathbf{6.719\,\pm\,2.342}$ & $\mathbf{0.450\,\pm\,0.281}$ & $1.798\,\pm\,1.309$ & $\mathbf{0.341\,\pm\,0.263}$ \\
\bottomrule\end{tabular*}\end{table}%
}

\DeclareTableAsset{uniform_training_runs}{%
\begin{table}[#1]
\centering\setlength{\medmuskip}{1mu}\fontsize{6.6}{8}\selectfont\setlength{\tabcolsep}{0.5pt}
\caption{\textbf{Whole-field and near-well prediction over the full forecast trajectory.} Paired RMSE is averaged equally over 618 test scenarios and 11 forecast times. Near-well RMSE uses grid points within 6~m of the producer (temperature) or injector (pressure). Relative $L_2$ is the error norm divided by the norm of FE cooling or pressure change, averaged across scenarios. Both norms span all realizations, reservoir cells and times within each scenario. Values are means $\pm$ sample standard deviations across 3 independent training runs per model. Bold indicates the lowest mean in each column.}
\label{tab:uniform_training_runs}
\begin{tabular*}{\textwidth}{@{\extracolsep{\fill}}lrrrrrr@{}}\toprule
Model & \multicolumn{2}{c}{Whole-field RMSE} & \multicolumn{2}{c}{Relative $L_2$} & \multicolumn{2}{c}{Near-well RMSE} \\
\cmidrule(lr){2-3}\cmidrule(lr){4-5}\cmidrule(l){6-7}
 & $T$ (K) & $p$ (MPa) & $T$ & $p$ & $T_{\rm prod}$ (K) & $p_{\rm inj}$ (MPa) \\
\midrule
FNO & $1.241\pm0.026$ & $0.939\pm0.042$ & $0.1252\pm0.0027$ & $0.1731\pm0.0088$ & $1.813\pm0.034$ & $0.970\pm0.047$ \\
U-FNO & $0.528\pm0.023$ & $0.536\pm0.008$ & $0.0511\pm0.0024$ & $0.0977\pm0.0032$ & $1.265\pm0.067$ & $0.543\pm0.008$ \\
U-Net & $0.547\pm0.005$ & $0.456\pm0.021$ & $0.0537\pm0.0007$ & $0.0840\pm0.0040$ & $1.208\pm0.010$ & $0.463\pm0.021$ \\
DeepONet & $1.726\pm0.008$ & $0.621\pm0.001$ & $0.1725\pm0.0008$ & $0.1136\pm0.0006$ & $2.264\pm0.018$ & $0.619\pm0.005$ \\
POD-DeepONet & $1.727\pm0.014$ & $0.754\pm0.007$ & $0.1719\pm0.0009$ & $0.1405\pm0.0007$ & $2.114\pm0.029$ & $0.767\pm0.005$ \\
MIONet & $1.327\pm0.034$ & $0.538\pm0.006$ & $0.1342\pm0.0033$ & $0.0983\pm0.0015$ & $2.152\pm0.013$ & $0.533\pm0.007$ \\
MIONet-FNN & $0.942\pm0.006$ & $0.500\pm0.004$ & $0.0950\pm0.0005$ & $0.0919\pm0.0010$ & $2.035\pm0.049$ & $0.505\pm0.003$ \\
GeoUNO & $\mathbf{0.336}\pm0.004$ & $\mathbf{0.432}\pm0.003$ & $\mathbf{0.0317}\pm0.0004$ & $\mathbf{0.0780}\pm0.0006$ & $\mathbf{1.081}\pm0.008$ & $\mathbf{0.430}\pm0.003$ \\
\bottomrule\end{tabular*}\end{table}%
}

\DeclareTableAsset{operating_controls}{%
\begin{table}[#1]\centering\small\setlength{\tabcolsep}{4pt}
\caption{\textbf{Operating settings and 10-year FE results for permeability ensembles A and B.} \textcolor{black}{Both ensembles have the same producer location $(0,180)$~m and reservoir depth of 3.06~km. Within each ensemble, all 9 settings share 4 permeability realizations. Output thermal power $W_h$ and absolute injector pressure $p_{\rm inj}^{\rm abs}$ use 6-m block averages. Absolute pressure includes the initial hydrostatic pressure. To maximize median $W_h$ under the illustrative 50~MPa limit on P90 absolute injector pressure, FE and GeoUNO both select setting 2 in A and setting 5 in B (bold).}}
\label{tab:operating_controls}
\begin{tabular}{@{}crrrrrrr@{}}\toprule
 & \multicolumn{3}{c}{Operating controls} & \multicolumn{2}{c}{Ensemble A} & \multicolumn{2}{c}{Ensemble B} \\
\cmidrule(lr){2-4}\cmidrule(lr){5-6}\cmidrule(l){7-8}
Setting & $q$ & $T_{\rm inj}$ & $p_{\rm bhp}$ & Median $W_h$ & P90 $p_{\rm inj}^{\rm abs}$ & Median $W_h$ & P90 $p_{\rm inj}^{\rm abs}$ \\
 & kg\,s$^{-1}$ & K & MPa & kW & MPa & kW & MPa \\ \midrule
1 & 1.0 & 293 & 22.23 & 254.6 & 51.51 & 253.4 & 41.02 \\
2 & 1.0 & 293 & 16.23 & \textbf{254.6} & \textbf{45.68} & 253.4 & 35.13 \\
3 & 1.0 & 313 & 22.23 & 171.0 & 51.37 & 169.9 & 39.98 \\
4 & 1.0 & 313 & 16.23 & 171.0 & 45.53 & 169.9 & 34.07 \\
5 & 1.4 & 293 & 22.23 & 359.1 & 61.46 & \textbf{357.7} & \textbf{47.39} \\
6 & 1.4 & 293 & 16.23 & 359.0 & 55.70 & 357.5 & 41.56 \\
7 & 1.4 & 313 & 22.23 & 242.4 & 61.12 & 241.1 & 45.63 \\
8 & 1.4 & 313 & 16.23 & 242.2 & 55.35 & 241.0 & 39.77 \\
9 & 1.2 & 303 & 19.23 & 259.1 & 53.37 & 256.4 & 40.43 \\
\bottomrule\end{tabular}\end{table}%
}

\DeclareTableAsset{monitoring_noise}{%
\begin{table}[#1]\centering\footnotesize\setlength{\tabcolsep}{3pt}
\caption{\textbf{10-year forecast sensitivity to temperature-observation noise.} Entries are equal-reservoir means for the fixed first 6 reservoirs, 9 guided multiwell locations and histories through 4.02 years. Temperature noise $\sigma_T$ varies; pressure and permeability noise remain fixed, and the $p+k$ reference uses no temperature readings, so its temperature-noise entry is not applicable. Forecasts are ensemble-mean fields evaluated against FE truth. Whole-field RMSE and MAE use the reservoir grid; near-well temperature errors use the 6-m producer region. Producer-block P5--P95 width is in K; relative $L_2$ is dimensionless. Supplementary Fig.~\ref{fig:monitoring_noise} shows RMSE and width for each reservoir.}
\label{tab:monitoring_noise}
\begin{tabular}{@{}llrrrrrrrrr@{}}\toprule
 & & \multicolumn{3}{c}{$T$ field (K)} & \multicolumn{3}{c}{$p$ field (MPa)} & \multicolumn{2}{c}{Near-well $T$ (K)} & \\ \cmidrule(lr){3-5}\cmidrule(lr){6-8}\cmidrule(lr){9-10}
Data & $\sigma_T$ (K) & RMSE & MAE & Rel. $L_2$ & RMSE & MAE & Rel. $L_2$ & RMSE & MAE & Width (K) \\ \midrule
$T+k$ & 0.1 & 12.441 & 6.730 & 0.551 & 11.299 & 11.196 & 0.763 & 4.075 & 3.954 & 5.923 \\
$T+p+k$ & 0.1 & 10.416 & 5.291 & 0.459 & 1.461 & 1.347 & 0.112 & 2.293 & 2.193 & 4.290 \\
$T+k$ & 0.5 & 11.089 & 5.827 & 0.491 & 5.841 & 5.746 & 0.483 & 2.426 & 2.258 & 6.322 \\
$T+p+k$ & 0.5 & 10.454 & 5.349 & 0.464 & 0.741 & 0.582 & 0.088 & 1.856 & 1.742 & 4.354 \\
$T+k$ & 1.0 & 10.566 & 5.638 & 0.467 & 5.563 & 5.479 & 0.423 & 2.392 & 2.204 & 7.065 \\
$T+p+k$ & 1.0 & 9.763 & 5.059 & 0.434 & 0.612 & 0.475 & 0.074 & 1.610 & 1.470 & 4.950 \\
$p+k$ & --- & 11.088 & 6.041 & 0.489 & 0.670 & 0.576 & 0.078 & 2.099 & 1.920 & 7.031 \\
\bottomrule\end{tabular}\end{table}%
}

\DeclareTableAsset{temporal_fields}{%
\begin{table}[#1]
\centering\fontsize{6.6}{8}\selectfont\setlength{\tabcolsep}{1pt}
\caption{\textcolor{black}{\textbf{Paired and ensemble-mean field errors over the full trajectory and at 10 years.}} \textcolor{black}{Paired errors compare predictions with FE fields for matching permeability realizations. The mean-field columns compare ensemble means at each grid point. For the full trajectory, RMSE is averaged over 11 times and relative $L_2$ uses all 11 times in each norm. Both metrics are averaged over 618 scenarios. Units apply only to RMSE. Values are means $\pm$ sample standard deviations across 3 independent runs. Bold indicates the lowest mean for each metric.}}
\label{tab:temporal_fields}
\begin{tabular*}{\textwidth}{@{\extracolsep{\fill}}llrrrr@{}}\toprule
Predictor & Metric & Paired $T$ (K) & Paired $p$ (MPa) & Mean $T$ (K) & Mean $p$ (MPa) \\
\midrule
\multicolumn{6}{l}{\textit{All 11 times}} \\
FNO & RMSE & $1.241\,\pm\,0.026$ & $0.939\,\pm\,0.042$ & $1.028\,\pm\,0.021$ & $0.772\,\pm\,0.035$ \\
 & Rel. $L_2$ & $0.1252\,\pm\,0.0027$ & $0.1731\,\pm\,0.0088$ & $0.1042\,\pm\,0.0022$ & $0.2326\,\pm\,0.0103$ \\
U-FNO & RMSE & $0.528\,\pm\,0.023$ & $0.536\,\pm\,0.008$ & $0.430\,\pm\,0.021$ & $0.448\,\pm\,0.006$ \\
 & Rel. $L_2$ & $0.0511\,\pm\,0.0024$ & $0.0977\,\pm\,0.0032$ & $0.0414\,\pm\,0.0021$ & $0.1392\,\pm\,0.0062$ \\
U-Net & RMSE & $0.547\,\pm\,0.005$ & $0.456\,\pm\,0.021$ & $0.442\,\pm\,0.004$ & $0.376\,\pm\,0.015$ \\
 & Rel. $L_2$ & $0.0537\,\pm\,0.0007$ & $0.0840\,\pm\,0.0040$ & $0.0432\,\pm\,0.0006$ & $0.1174\,\pm\,0.0056$ \\
\textcolor{black}{DeepONet} & \textcolor{black}{RMSE} & \textcolor{black}{$1.726\,\pm\,0.008$} & \textcolor{black}{$0.621\,\pm\,0.001$} & \textcolor{black}{$1.481\,\pm\,0.008$} & \textcolor{black}{$0.515\,\pm\,0.005$} \\
 & \textcolor{black}{Rel. $L_2$} & \textcolor{black}{$0.1725\,\pm\,0.0008$} & \textcolor{black}{$0.1136\,\pm\,0.0006$} & \textcolor{black}{$0.1488\,\pm\,0.0008$} & \textcolor{black}{$0.1576\,\pm\,0.0014$} \\
POD-DeepONet & RMSE & $1.727\,\pm\,0.014$ & $0.754\,\pm\,0.007$ & $1.427\,\pm\,0.015$ & $0.614\,\pm\,0.009$ \\
 & Rel. $L_2$ & $0.1719\,\pm\,0.0009$ & $0.1405\,\pm\,0.0007$ & $0.1434\,\pm\,0.0011$ & $0.1846\,\pm\,0.0035$ \\
MIONet & RMSE & $1.327\,\pm\,0.034$ & $0.538\,\pm\,0.006$ & $1.137\,\pm\,0.031$ & $0.443\,\pm\,0.006$ \\
 & Rel. $L_2$ & $0.1342\,\pm\,0.0033$ & $0.0983\,\pm\,0.0015$ & $0.1157\,\pm\,0.0031$ & $0.1326\,\pm\,0.0022$ \\
MIONet-FNN & RMSE & $0.942\,\pm\,0.006$ & $0.500\,\pm\,0.004$ & $0.799\,\pm\,0.005$ & $0.410\,\pm\,0.004$ \\
 & Rel. $L_2$ & $0.0950\,\pm\,0.0005$ & $0.0919\,\pm\,0.0010$ & $0.0809\,\pm\,0.0005$ & $0.1253\,\pm\,0.0034$ \\
GeoUNO & RMSE & $\mathbf{0.336\,\pm\,0.004}$ & $\mathbf{0.432\,\pm\,0.003}$ & $\mathbf{0.280\,\pm\,0.004}$ & $\mathbf{0.358\,\pm\,0.004}$ \\
 & Rel. $L_2$ & $\mathbf{0.0317\,\pm\,0.0004}$ & $\mathbf{0.0780\,\pm\,0.0006}$ & $\mathbf{0.0261\,\pm\,0.0004}$ & $\mathbf{0.1101\,\pm\,0.0019}$ \\
\midrule
\multicolumn{6}{l}{\textit{10 years}} \\
FNO & RMSE & $2.988\,\pm\,0.063$ & $1.332\,\pm\,0.064$ & $2.397\,\pm\,0.052$ & $1.094\,\pm\,0.053$ \\
 & Rel. $L_2$ & $0.1369\,\pm\,0.0030$ & $0.1863\,\pm\,0.0107$ & $0.1118\,\pm\,0.0025$ & $0.2838\,\pm\,0.0147$ \\
U-FNO & RMSE & $1.200\,\pm\,0.061$ & $0.750\,\pm\,0.008$ & $0.915\,\pm\,0.053$ & $0.620\,\pm\,0.007$ \\
 & Rel. $L_2$ & $0.0550\,\pm\,0.0027$ & $0.1011\,\pm\,0.0031$ & $0.0427\,\pm\,0.0023$ & $0.1675\,\pm\,0.0068$ \\
U-Net & RMSE & $1.314\,\pm\,0.017$ & $0.652\,\pm\,0.039$ & $1.004\,\pm\,0.015$ & $0.533\,\pm\,0.032$ \\
 & Rel. $L_2$ & $0.0600\,\pm\,0.0008$ & $0.0882\,\pm\,0.0060$ & $0.0467\,\pm\,0.0007$ & $0.1414\,\pm\,0.0133$ \\
\textcolor{black}{DeepONet} & \textcolor{black}{RMSE} & \textcolor{black}{$4.131\,\pm\,0.015$} & \textcolor{black}{$0.872\,\pm\,0.005$} & \textcolor{black}{$3.444\,\pm\,0.015$} & \textcolor{black}{$0.716\,\pm\,0.008$} \\
 & \textcolor{black}{Rel. $L_2$} & \textcolor{black}{$0.1892\,\pm\,0.0006$} & \textcolor{black}{$0.1197\,\pm\,0.0011$} & \textcolor{black}{$0.1606\,\pm\,0.0007$} & \textcolor{black}{$0.1827\,\pm\,0.0040$} \\
POD-DeepONet & RMSE & $4.153\,\pm\,0.005$ & $1.085\,\pm\,0.005$ & $3.378\,\pm\,0.011$ & $0.876\,\pm\,0.013$ \\
 & Rel. $L_2$ & $0.1904\,\pm\,0.0003$ & $0.1516\,\pm\,0.0013$ & $0.1576\,\pm\,0.0006$ & $0.2183\,\pm\,0.0077$ \\
MIONet & RMSE & $3.222\,\pm\,0.075$ & $0.749\,\pm\,0.011$ & $2.680\,\pm\,0.068$ & $0.607\,\pm\,0.012$ \\
 & Rel. $L_2$ & $0.1477\,\pm\,0.0035$ & $0.1019\,\pm\,0.0026$ & $0.1252\,\pm\,0.0032$ & $0.1534\,\pm\,0.0103$ \\
MIONet-FNN & RMSE & $2.297\,\pm\,0.004$ & $0.710\,\pm\,0.007$ & $1.887\,\pm\,0.006$ & $0.574\,\pm\,0.011$ \\
 & Rel. $L_2$ & $0.1052\,\pm\,0.0001$ & $0.0967\,\pm\,0.0009$ & $0.0880\,\pm\,0.0002$ & $0.1437\,\pm\,0.0056$ \\
GeoUNO & RMSE & $\mathbf{0.744\,\pm\,0.008}$ & $\mathbf{0.601\,\pm\,0.007}$ & $\mathbf{0.572\,\pm\,0.009}$ & $\mathbf{0.491\,\pm\,0.008}$ \\
 & Rel. $L_2$ & $\mathbf{0.0340\,\pm\,0.0004}$ & $\mathbf{0.0796\,\pm\,0.0008}$ & $\mathbf{0.0267\,\pm\,0.0004}$ & $\mathbf{0.1234\,\pm\,0.0039}$ \\
\bottomrule\end{tabular*}\end{table}%
}

\DeclareTableAsset{forward_wasserstein}{%
\begin{table}[#1]
\centering\small\setlength{\tabcolsep}{3pt}
\caption{\textcolor{black}{\textbf{Agreement between GeoUNO and FE distributions of field and well responses.}} \textcolor{black}{Results use a single GeoUNO model and 532 scenarios with at least 4 realizations. Spatial $W_1$ is the mean Wasserstein-1 distance across reservoir cells and scenarios. Well-block $W_1$ is the median across scenarios for producer cooling and injector pressure change averaged within 6~m of the respective wells. For each well response, we compute the predicted and FE 90th percentiles across realizations within each scenario, then calculate the RMSE between these percentiles across scenarios. Trajectory averages weight all 11 times equally. Supplementary Table~\ref{tab:temporal_pressure} compares pressure quantile errors across models.}}
\label{tab:forward_wasserstein}
\begin{tabular*}{\textwidth}{@{\extracolsep{\fill}}lrr@{}}\toprule
Comparison & Temperature (K) & Pressure (MPa) \\
\midrule
Spatial $W_1$, 11 times & 0.156 & 0.371 \\
Spatial $W_1$, 10 years & 0.375 & 0.518 \\
Well block $W_1$, 10 years & 0.876 & 0.329 \\
Well P90 RMSE, 11 times & 0.805 & 0.830 \\
\bottomrule\end{tabular*}\end{table}%
}

\DeclareTableAsset{temporal_pressure}{%
\begin{table}[#1]
\centering\small\setlength{\tabcolsep}{3pt}
\caption{\textcolor{black}{\textbf{High-pressure field errors and well-pressure quantile errors.}} \textcolor{black}{High-pressure RMSE uses the 960 realizations with peak absolute FE injector pressure of at least 49.946~MPa, the 90th percentile of training maxima. The 229 contributing scenarios receive equal weight. At each well, we compute the predicted and FE 90th percentiles of block-averaged pressure change across realizations within each scenario. P90 RMSE compares these percentiles across 532 scenarios with at least 4 realizations. Trajectory values average 11 time-specific RMSEs. Values are means $\pm$ sample standard deviations across 3 independent runs. Bold indicates the lowest mean in each column.}}
\label{tab:temporal_pressure}
\begin{tabular*}{\textwidth}{@{\extracolsep{\fill}}lrrr@{}}\toprule
Predictor & \shortstack{High-$p$ RMSE\\(MPa)} & \shortstack{Injector P90 RMSE\\(MPa)} & \shortstack{Producer P90 RMSE\\(MPa)} \\
\midrule
\multicolumn{4}{l}{\textit{All 11 times}} \\
FNO & $1.730\,\pm\,0.061$ & $1.756\,\pm\,0.100$ & $1.930\,\pm\,0.038$ \\
U-FNO & $1.118\,\pm\,0.013$ & $1.040\,\pm\,0.028$ & $1.386\,\pm\,0.025$ \\
U-Net & $0.986\,\pm\,0.065$ & $0.908\,\pm\,0.067$ & $\mathbf{1.162\,\pm\,0.066}$ \\
\textcolor{black}{DeepONet} & \textcolor{black}{$1.208\,\pm\,0.007$} & \textcolor{black}{$1.162\,\pm\,0.019$} & \textcolor{black}{$4.112\,\pm\,0.035$} \\
POD-DeepONet & $1.372\,\pm\,0.033$ & $1.308\,\pm\,0.030$ & $2.640\,\pm\,0.060$ \\
MIONet & $1.067\,\pm\,0.020$ & $0.967\,\pm\,0.023$ & $3.890\,\pm\,0.032$ \\
MIONet-FNN & $1.010\,\pm\,0.047$ & $0.921\,\pm\,0.019$ & $1.397\,\pm\,0.091$ \\
GeoUNO & $\mathbf{0.939\,\pm\,0.008}$ & $\mathbf{0.837\,\pm\,0.012}$ & $1.513\,\pm\,0.031$ \\
\midrule
\multicolumn{4}{l}{\textit{10 years}} \\
FNO & $2.680\,\pm\,0.134$ & $2.524\,\pm\,0.160$ & $2.504\,\pm\,0.072$ \\
U-FNO & $1.658\,\pm\,0.046$ & $1.466\,\pm\,0.045$ & $1.771\,\pm\,0.016$ \\
U-Net & $1.493\,\pm\,0.112$ & $1.308\,\pm\,0.108$ & $\mathbf{1.608\,\pm\,0.092}$ \\
\textcolor{black}{DeepONet} & \textcolor{black}{$1.844\,\pm\,0.021$} & \textcolor{black}{$1.651\,\pm\,0.039$} & \textcolor{black}{$4.745\,\pm\,0.083$} \\
POD-DeepONet & $2.205\,\pm\,0.036$ & $1.928\,\pm\,0.037$ & $2.967\,\pm\,0.091$ \\
MIONet & $1.647\,\pm\,0.046$ & $1.388\,\pm\,0.028$ & $4.404\,\pm\,0.037$ \\
MIONet-FNN & $1.563\,\pm\,0.056$ & $1.344\,\pm\,0.010$ & $1.709\,\pm\,0.064$ \\
GeoUNO & $\mathbf{1.401\,\pm\,0.019}$ & $\mathbf{1.190\,\pm\,0.016}$ & $1.836\,\pm\,0.022$ \\
\bottomrule\end{tabular*}\end{table}%
}

\DeclareTableAsset{forward_speed}{%
\begin{table}[#1]
\centering\small\setlength{\tabcolsep}{3pt}
\caption{\textcolor{black}{\textbf{Wall times for 10-year FE and GeoUNO forecasts.}} \textcolor{black}{Each of 108 matched realizations yields both fields at 11 times on a $160\times128$ grid. FE times are wall times for coupled simulations. GeoUNO times average 5 runs after warm-up on an NVIDIA RTX PRO 6000 Blackwell GPU, including input preparation and data transfers. The first row gives the mean $\pm$ sample standard deviation across realizations. The ratio uses total wall times.}}
\label{tab:forward_speed}
\begin{tabular*}{\textwidth}{@{\extracolsep{\fill}}lrr@{}}\toprule
Quantity & FE & GeoUNO \\
\midrule
Time per realization (s) & $380.2\,\pm\,47.2$ & $0.01246\,\pm\,0.00014$ \\
Median time (s) & 386.4 & 0.01242 \\
Total for 108 realizations (s) & 41,063.3 & 1.345 \\
Allocation & 8 CPU MPI ranks & 1 GPU \\
Aggregate time ratio & \multicolumn{2}{c}{30,521-fold} \\
\bottomrule\end{tabular*}\end{table}%
}

\DeclareTableAsset{inference_cost}{%
\begin{table}[#1]\centering\footnotesize
\caption{\textbf{Forward evaluation times and GeoUNO-based inference costs.} \textcolor{black}{The forward comparison uses the 102 realizations in Supplementary Table~\ref{tab:forward_speed} with complete FE solver timings through 4.02 years. FE times are summed over 21 solver steps. GeoUNO predicts both fields at all 7 observation times in one batch per realization. Its timings include input preparation and are averaged over 5 runs after warm-up. Estimated forward times equal the per-realization means multiplied by 2,048. The lower panel reports inference costs across 24 reservoirs, excluding loading and subsequent forecasts. Counts refer to objective and gradient evaluations over 3 starts for MAP, forward evaluations over 8 updates for ES-MDA and potential and gradient evaluations for NUTS. NUTS totals include warm-up and sampling across 4 chains. Values are means $\pm$ sample standard deviations.}}
\label{tab:inference_cost}
\begin{tabular*}{\textwidth}{@{\extracolsep{\fill}}llrr@{}}\toprule
Forward model & Execution & Time per realization (s) & Estimated time for 2,048 runs \\ \midrule
FE & 8 MPI ranks & $194.24\,\pm\,20.41$ & $110.5$ h \\
GeoUNO & 8 CPU threads & $0.2529\,\pm\,0.0080$ & $8.6$ min \\
\bottomrule\end{tabular*}\par\medskip
\begin{tabular*}{\textwidth}{@{\extracolsep{\fill}}llrrr@{}}\toprule
Method & Execution & Reservoirs & Time (s) & Evaluations \\ \midrule
MAP & CPU, 4 threads & 24 & $604\,\pm\,161$ & $793\,\pm\,202$ \\
ES-MDA & CPU, 4 threads & 24 & $997\,\pm\,627$ & $2048\,\pm\,0$ \\
NUTS & CPU, 16 threads/chain & 24 & $457545\,\pm\,16289$ & $771961\,\pm\,9675$ \\
\bottomrule\end{tabular*}\end{table}%
}

\DeclareTableAsset{inverse_well_scores}{%
\begin{table}[#1]\centering\footnotesize\setlength{\tabcolsep}{4pt}
\caption{\textbf{Uncertainty in 10-year block-averaged well responses.} \textcolor{black}{For each realization, producer temperature and injector pressure are averaged within 6~m of the corresponding well. We compute P5--P95 interval widths across realizations and report their means $\pm$ sample standard deviations across 24 reservoirs. MAP gives a point estimate. Observation settings follow Table~\ref{tab:hm_networks}.}}
\label{tab:inverse_well_scores}
\begin{tabular*}{\textwidth}{@{\extracolsep{\fill}}lrr@{}}\toprule
Method & $T_{\rm prod}$ width (K) & $p_{\rm inj}$ width (MPa) \\ \midrule
Prior & $19.227\,\pm\,12.490$ & $71.263\,\pm\,28.433$ \\
\textcolor{black}{Conditioned prior} & $11.464\,\pm\,8.084$ & $11.755\,\pm\,7.110$ \\
MAP & --- & --- \\
ES-MDA & $4.865\,\pm\,3.330$ & $1.569\,\pm\,0.906$ \\
NUTS & $5.193\,\pm\,3.522$ & $1.421\,\pm\,0.773$ \\
\bottomrule\end{tabular*}\end{table}%
}

\DeclareTableAsset{hm_metrics}{%
\begin{table}[#1]\centering\footnotesize\setlength{\tabcolsep}{3pt}
\caption{\textcolor{black}{\textbf{Spatial errors in reconstructed permeability and 10-year forecasts.}} \textcolor{black}{Values are means $\pm$ sample standard deviations across the 24 reservoirs in Table~\ref{tab:hm_networks}. RMSE and mean absolute error (MAE) use the units in the column headings. Relative $L_2$ normalizes each error norm by the reference norm for true log-permeability, FE cooling or FE pressure change in the same region. Near-well regions extend 6~m from the producer or injector. Bold indicates the lowest mean for each metric.}}
\label{tab:hm_metrics}
\setlength{\tabcolsep}{2pt}\begin{tabular*}{\textwidth}{@{\extracolsep{\fill}}llrrrrr@{}}\toprule
 & & \multicolumn{3}{c}{Field} & \multicolumn{2}{c}{Near-well} \\
\cmidrule(lr){3-5}\cmidrule(l){6-7}
Estimate & Metric & $\log_{10}k$ (dec) & $\Delta T$ (K) & $\Delta p$ (MPa) & $\Delta T_{\rm prod}$ (K) & $\Delta p_{\rm inj}$ (MPa) \\ \midrule
Prior & RMSE & $1.013\,\pm\,0.162$ & $12.675\,\pm\,3.028$ & $15.772\,\pm\,11.171$ & $6.770\,\pm\,6.191$ & $17.140\,\pm\,11.733$ \\
 & MAE & $0.831\,\pm\,0.142$ & $7.498\,\pm\,2.043$ & $15.712\,\pm\,11.177$ & $6.486\,\pm\,6.191$ & $17.140\,\pm\,11.733$ \\
 & Rel. $L_2$ & $0.075\,\pm\,0.012$ & $0.593\,\pm\,0.092$ & $6.078\,\pm\,17.316$ & $2.022\,\pm\,5.486$ & $57.428\,\pm\,218.695$ \\
\addlinespace[1pt]
\textcolor{black}{Conditioned} & RMSE & $0.766\,\pm\,0.179$ & $9.360\,\pm\,2.781$ & $3.124\,\pm\,4.714$ & $5.033\,\pm\,4.584$ & $3.166\,\pm\,4.986$ \\
\textcolor{black}{prior} & MAE & $0.581\,\pm\,0.138$ & $4.912\,\pm\,1.718$ & $3.022\,\pm\,4.720$ & $4.868\,\pm\,4.511$ & $3.166\,\pm\,4.986$ \\
 & Rel. $L_2$ & $0.057\,\pm\,0.014$ & $0.440\,\pm\,0.109$ & $0.568\,\pm\,0.916$ & $1.680\,\pm\,5.303$ & $2.491\,\pm\,7.297$ \\
\addlinespace[1pt]
MAP & RMSE & $0.706\,\pm\,0.207$ & $7.664\,\pm\,2.497$ & $0.476\,\pm\,0.350$ & $\mathbf{1.615\,\pm\,1.210}$ & $0.349\,\pm\,0.320$ \\
 & MAE & $0.513\,\pm\,0.152$ & $3.309\,\pm\,1.255$ & $0.419\,\pm\,0.341$ & $\mathbf{1.448\,\pm\,1.129}$ & $0.348\,\pm\,0.320$ \\
 & Rel. $L_2$ & $0.053\,\pm\,0.015$ & $0.365\,\pm\,0.118$ & $0.089\,\pm\,0.089$ & $\mathbf{0.355\,\pm\,0.463}$ & $\mathbf{0.196\,\pm\,0.611}$ \\
\addlinespace[1pt]
ES-MDA & RMSE & $0.713\,\pm\,0.237$ & $6.909\,\pm\,1.988$ & $0.519\,\pm\,0.310$ & $1.919\,\pm\,1.477$ & $0.416\,\pm\,0.319$ \\
 & MAE & $0.526\,\pm\,0.169$ & $3.173\,\pm\,0.998$ & $0.469\,\pm\,0.311$ & $1.733\,\pm\,1.391$ & $0.416\,\pm\,0.319$ \\
 & Rel. $L_2$ & $0.053\,\pm\,0.018$ & $0.330\,\pm\,0.098$ & $0.098\,\pm\,0.092$ & $0.582\,\pm\,1.487$ & $0.300\,\pm\,0.873$ \\
\addlinespace[1pt]
NUTS & RMSE & $\mathbf{0.679\,\pm\,0.218}$ & $\mathbf{6.719\,\pm\,2.342}$ & $\mathbf{0.450\,\pm\,0.281}$ & $1.798\,\pm\,1.309$ & $\mathbf{0.341\,\pm\,0.263}$ \\
 & MAE & $\mathbf{0.495\,\pm\,0.160}$ & $\mathbf{3.105\,\pm\,1.170}$ & $\mathbf{0.405\,\pm\,0.271}$ & $1.651\,\pm\,1.273$ & $\mathbf{0.340\,\pm\,0.263}$ \\
 & Rel. $L_2$ & $\mathbf{0.051\,\pm\,0.016}$ & $\mathbf{0.321\,\pm\,0.112}$ & $\mathbf{0.088\,\pm\,0.095}$ & $0.487\,\pm\,0.874$ & $0.266\,\pm\,0.713$ \\
\bottomrule\end{tabular*}\end{table}%
}

\DeclareTableAsset{monitoring_budget}{%
\begin{table}[#1]\centering\footnotesize\setlength{\tabcolsep}{3pt}
\caption{\textcolor{black}{\textbf{Forecast errors and uncertainty by monitoring geometry and number of locations.}} \textcolor{black}{Values are means across 24 reservoirs at 10 years. The number of locations $N$ includes both operating wells. All arrays use guided placement except the 17-location space-filling array. All monitored arrays combine local permeability measurements with temperature and pressure histories through 4.02 years. Errors compare ensemble means with FE fields. Near-well errors use grid points within 6~m of each well. Width is the difference between the 95th and 5th percentiles of the block-averaged response. Relative $L_2$ is dimensionless.}}
\label{tab:monitoring_budget}
\begin{tabular}{@{}llrrrrrr@{}}\toprule
 & & \multicolumn{3}{c}{Field} & \multicolumn{2}{c}{Near-well} & \\ \cmidrule(lr){3-5}\cmidrule(lr){6-7}
Access & $N$ & RMSE & MAE & Rel. $L_2$ & RMSE & MAE & Width \\ \midrule
\multicolumn{8}{l}{\textit{Temperature (K): whole field, producer near-well, producer-block width}} \\[2pt]
Prior & --- & 12.675 & 7.498 & 0.593 & 6.770 & 6.486 & 19.227 \\
Unrestricted multiwell & 5 & 9.963 & 5.176 & 0.473 & 3.075 & 2.863 & 8.069 \\
Unrestricted multiwell & 17 & 6.909 & 3.173 & 0.330 & 1.919 & 1.733 & 4.865 \\
Unrestricted multiwell (space-filling) & 17 & 7.582 & 3.623 & 0.361 & 2.894 & 2.687 & 5.953 \\
Unrestricted multiwell & 33 & 4.754 & 2.152 & 0.227 & 1.700 & 1.476 & 3.138 \\
Vertical monitoring well & 5 & 11.256 & 5.991 & 0.532 & 4.207 & 3.909 & 10.106 \\
Vertical monitoring well & 17 & 10.974 & 5.709 & 0.520 & 4.026 & 3.727 & 9.896 \\
Vertical monitoring well & 33 & 11.004 & 5.675 & 0.521 & 4.071 & 3.759 & 9.419 \\
Inclined monitoring well & 5 & 9.843 & 5.089 & 0.467 & 3.333 & 3.016 & 8.247 \\
Inclined monitoring well & 17 & 7.726 & 3.653 & 0.368 & 2.748 & 2.538 & 5.473 \\
Inclined monitoring well & 33 & 7.440 & 3.448 & 0.356 & 2.356 & 2.102 & 4.532 \\
\multicolumn{8}{l}{\textit{Pressure (MPa): whole field, injector near-well, injector-block width}} \\[2pt]
Prior & --- & 15.772 & 15.712 & 6.078 & 17.140 & 17.140 & 71.263 \\
Unrestricted multiwell & 5 & 0.784 & 0.668 & 0.148 & 0.569 & 0.569 & 2.252 \\
Unrestricted multiwell & 17 & 0.519 & 0.469 & 0.098 & 0.416 & 0.416 & 1.569 \\
Unrestricted multiwell (space-filling) & 17 & 0.643 & 0.592 & 0.123 & 0.538 & 0.538 & 1.806 \\
Unrestricted multiwell & 33 & 0.396 & 0.354 & 0.086 & 0.320 & 0.320 & 1.243 \\
Vertical monitoring well & 5 & 0.924 & 0.805 & 0.200 & 0.713 & 0.712 & 2.645 \\
Vertical monitoring well & 17 & 0.858 & 0.738 & 0.158 & 0.679 & 0.679 & 2.412 \\
Vertical monitoring well & 33 & 0.916 & 0.785 & 0.181 & 0.657 & 0.657 & 2.357 \\
Inclined monitoring well & 5 & 0.958 & 0.834 & 0.176 & 0.665 & 0.665 & 2.396 \\
Inclined monitoring well & 17 & 0.825 & 0.720 & 0.153 & 0.624 & 0.624 & 1.815 \\
Inclined monitoring well & 33 & 0.733 & 0.625 & 0.147 & 0.543 & 0.543 & 1.628 \\
\bottomrule\end{tabular}\end{table}%
}

\DeclareTableAsset{monitoring_paired}{%
\begin{table}[#1]\centering\footnotesize\setlength{\tabcolsep}{3pt}
\caption{\textbf{Changes from smaller guided arrays to 33 locations.} Each entry is the mean paired difference (33 locations minus the smaller array) across the 24 reservoirs for 10-year temperature forecasts within the stated access family. Whole-field RMSE and MAE use the reservoir grid; near-well RMSE and MAE use the 6-m producer region. Well width is the difference between the 95th and 5th percentiles of producer-block temperature. Error and width changes are in K; changes in relative $L_2$ are dimensionless. Negative entries indicate smaller error or narrower intervals.}
\label{tab:monitoring_paired}
\begin{tabular}{@{}lrrrrrr@{}}\toprule
 & \multicolumn{3}{c}{Field} & & \multicolumn{2}{c}{Near-well} \\ \cmidrule(lr){2-4}\cmidrule(lr){6-7}
Locations & RMSE & MAE & Rel. $L_2$ & Well width & RMSE & MAE \\ \midrule
\multicolumn{7}{l}{\textit{Unrestricted multiwell}} \\[2pt]
5$\rightarrow$33 & -5.21 & -3.02 & -0.25 & -4.93 & -1.38 & -1.39 \\
9$\rightarrow$33 & -3.64 & -1.95 & -0.17 & -3.73 & -0.81 & -0.87 \\
17$\rightarrow$33 & -2.15 & -1.02 & -0.10 & -1.73 & -0.22 & -0.26 \\
\multicolumn{7}{l}{\textit{Vertical monitoring well}} \\[2pt]
5$\rightarrow$33 & -0.25 & -0.32 & -0.01 & -0.69 & -0.14 & -0.15 \\
9$\rightarrow$33 & -0.09 & -0.16 & -0.00 & -0.55 & -0.14 & -0.17 \\
17$\rightarrow$33 & +0.03 & -0.03 & +0.00 & -0.48 & +0.04 & +0.03 \\
\multicolumn{7}{l}{\textit{Inclined monitoring well}} \\[2pt]
5$\rightarrow$33 & -2.40 & -1.64 & -0.11 & -3.72 & -0.98 & -0.91 \\
9$\rightarrow$33 & -0.97 & -0.65 & -0.05 & -2.24 & -0.73 & -0.74 \\
17$\rightarrow$33 & -0.29 & -0.20 & -0.01 & -0.94 & -0.39 & -0.44 \\
\bottomrule\end{tabular}\end{table}%
}

\DeclareTableAsset{monitoring_channels}{%
\begin{table}[#1]\centering\footnotesize\setlength{\tabcolsep}{1.5pt}
\caption{\textbf{Forecast accuracy and response uncertainty by observation type and access geometry.} \textcolor{black}{Each geometry uses 9 guided locations. $T$ and $p$ denote temperature and pressure histories through 4.02 years, and $k$ denotes local permeability measurements. Permeability-only conditioning is analytic. All combinations with dynamic data use ES-MDA. Values are means across 24 reservoirs at 10 years. Errors compare ensemble means with FE fields or true log-permeability. Near-well errors use grid points within 6~m of each well. Width is the difference between the 95th and 5th percentiles of the block-averaged response.}}
\label{tab:monitoring_channels}
\begin{tabular*}{\textwidth}{@{\extracolsep{\fill}}lrrrrrrrrr@{}}\toprule
 & \multicolumn{4}{c}{Temperature (K)} & \multicolumn{4}{c}{Pressure (MPa)} & $\log_{10} k$ \\ \cmidrule(lr){2-5}\cmidrule(lr){6-9}\cmidrule(lr){10-10}
 & Field & \multicolumn{2}{c}{Producer near-well} & Producer & Field & \multicolumn{2}{c}{Injector near-well} & Injector & (dec) \\
Observations & RMSE & RMSE & MAE & width & RMSE & RMSE & MAE & width & RMSE \\ \midrule
Prior & 12.675 & 6.770 & 6.486 & 19.227 & 15.772 & 17.140 & 17.140 & 71.263 & 1.013 \\
\addlinespace[2pt]\multicolumn{10}{l}{\textit{Unrestricted multiwell, 9 locations}} \\[1pt]
$T$ & 9.713 & 3.295 & 3.077 & 9.783 & 13.226 & 13.463 & 13.463 & 37.914 & 0.956 \\
$p$ & 11.161 & 4.301 & 4.027 & 10.523 & 0.721 & 0.588 & 0.588 & 2.427 & 0.857 \\
$k$ & 10.499 & 5.866 & 5.609 & 14.518 & 3.350 & 3.614 & 3.614 & 12.704 & 0.841 \\
$T+p$ & 9.347 & 2.769 & 2.573 & 7.068 & 0.723 & 0.566 & 0.566 & 1.986 & 0.850 \\
$T+k$ & 8.818 & 2.999 & 2.817 & 8.448 & 4.525 & 4.631 & 4.631 & 11.875 & 0.869 \\
$p+k$ & 9.541 & 3.839 & 3.587 & 10.179 & 0.775 & 0.635 & 0.635 & 2.311 & 0.789 \\
$T+p+k$ & 8.398 & 2.514 & 2.347 & 6.865 & 0.684 & 0.491 & 0.491 & 1.932 & 0.817 \\
\addlinespace[2pt]\multicolumn{10}{l}{\textit{Vertical monitoring well, 9 locations}} \\[1pt]
$T$ & 11.509 & 4.799 & 4.476 & 12.889 & 11.385 & 11.453 & 11.453 & 43.325 & 0.988 \\
$p$ & 11.894 & 4.783 & 4.467 & 12.134 & 0.805 & 0.738 & 0.738 & 2.765 & 0.879 \\
$k$ & 11.926 & 6.857 & 6.568 & 16.469 & 3.727 & 3.656 & 3.655 & 14.847 & 0.867 \\
$T+p$ & 11.507 & 4.289 & 3.991 & 10.135 & 0.956 & 0.782 & 0.782 & 2.541 & 0.908 \\
$T+k$ & 11.445 & 5.056 & 4.752 & 12.066 & 4.544 & 4.458 & 4.458 & 12.397 & 0.905 \\
$p+k$ & 11.277 & 4.932 & 4.629 & 11.950 & 0.850 & 0.792 & 0.792 & 2.693 & 0.826 \\
$T+p+k$ & 11.098 & 4.212 & 3.930 & 9.966 & 0.904 & 0.664 & 0.664 & 2.469 & 0.880 \\
\addlinespace[2pt]\multicolumn{10}{l}{\textit{Inclined monitoring well, 9 locations}} \\[1pt]
$T$ & 9.204 & 3.152 & 2.887 & 8.217 & 10.068 & 10.269 & 10.269 & 37.391 & 0.954 \\
$p$ & 11.261 & 4.368 & 4.120 & 11.470 & 0.839 & 0.709 & 0.709 & 2.695 & 0.878 \\
$k$ & 9.605 & 4.302 & 4.007 & 13.239 & 3.738 & 3.906 & 3.906 & 14.220 & 0.827 \\
$T+p$ & 8.803 & 3.171 & 2.914 & 6.673 & 0.930 & 0.698 & 0.698 & 2.084 & 0.893 \\
$T+k$ & 8.559 & 2.956 & 2.723 & 8.021 & 5.411 & 5.532 & 5.532 & 11.564 & 0.858 \\
$p+k$ & 9.280 & 3.502 & 3.205 & 9.036 & 0.787 & 0.579 & 0.579 & 2.413 & 0.793 \\
$T+p+k$ & 8.413 & 3.083 & 2.839 & 6.771 & 0.874 & 0.641 & 0.641 & 1.996 & 0.820 \\
\bottomrule\end{tabular*}\end{table}%
}

\DeclareTableAsset{monitoring_horizon}{%
\begin{table}[#1]\centering\footnotesize\setlength{\tabcolsep}{3pt}
\caption{\textcolor{black}{\textbf{Effect of observation duration on 10-year forecasts.}} \textcolor{black}{Window length is the time of the last observation. All windows use the same 17 guided multiwell locations, permeability measurements and readings at shared times. Values are means across 24 reservoirs. Errors compare ensemble means with FE fields. Near-well errors use grid points within 6~m of each well. Width is the difference between the 95th and 5th percentiles of the block-averaged response. Relative $L_2$ is dimensionless.}}
\label{tab:monitoring_horizon}
\begin{tabular}{@{}lrrrrrr@{}}\toprule
 & \multicolumn{3}{c}{Field} & \multicolumn{2}{c}{Near-well} & \\ \cmidrule(lr){2-4}\cmidrule(lr){5-6}
Window (y) & RMSE & MAE & Rel. $L_2$ & RMSE & MAE & Width \\ \midrule
\multicolumn{7}{l}{\textit{Temperature (K): whole field, producer near-well, producer-block width}} \\[2pt]
Prior & 12.675 & 7.498 & 0.593 & 6.770 & 6.486 & 19.227 \\
1.02 & 8.133 & 3.935 & 0.385 & 2.712 & 2.482 & 7.139 \\
2.52 & 7.390 & 3.474 & 0.353 & 2.288 & 2.099 & 5.853 \\
4.02 & 6.909 & 3.173 & 0.330 & 1.919 & 1.733 & 4.865 \\
\multicolumn{7}{l}{\textit{Pressure (MPa): whole field, injector near-well, injector-block width}} \\[2pt]
Prior & 15.772 & 15.712 & 6.078 & 17.140 & 17.140 & 71.263 \\
1.02 & 0.678 & 0.629 & 0.123 & 0.609 & 0.609 & 2.075 \\
2.52 & 0.553 & 0.504 & 0.108 & 0.455 & 0.454 & 1.804 \\
4.02 & 0.519 & 0.469 & 0.098 & 0.416 & 0.416 & 1.569 \\
\bottomrule\end{tabular}\end{table}%
}

\DeclareTableAsset{architecture}{%
\begin{table}[#1]
\centering\small\setlength{\tabcolsep}{3pt}
\caption{\textbf{Tensor dimensions in the joint GeoUNO network.} Shapes describe one realization at one forecast time, with channels before spatial dimensions. The full reference grid includes cap and bed and has $N_{\rm grid}=160\times128=20{,}480$ cells; $N_q$ is the number of output query points. \textcolor{black}{Projection uses a fixed $512\times20{,}480$ basis matrix for each field. Reconstruction uses the modes and mean shape evaluated at $N_q$ query points.} Supplementary Sections~\ref{app:architecture} and~\ref{app:pod_basis} define the symbols; Supplementary Fig.~\ref{fig:arch} shows the connections.}
\label{tab:architecture}
\begin{tabular}{@{}p{0.23\textwidth}p{0.31\textwidth}p{0.40\textwidth}@{}}\toprule
Component & Symbol and shape & Operation or meaning \\
\midrule
Field inputs & $\textcolor{black}{\bm X}$: $6\times160\times128$ & Shifted log-permeability, reservoir mask, coordinates and distances to producer and injector \\
Scalar inputs & $\bm s$: $5$; embedding: $128$ & Rate, injection temperature, producer bottom-hole pressure, log time and depth \\
Encoder skips & $\textcolor{black}{\bm S_1}$: $32\times160\times128$; $\textcolor{black}{\bm S_2}$: $64\times80\times64$; $\textcolor{black}{\bm S_3}$: $128\times40\times32$ & 3 arrays retained in $\mathscr S$ \\
Coarse encoder array & $192\times20\times16$ & Fourth encoder level before attention \\
Global attention & $320\times192$; $\textcolor{black}{\bm H}$: $192\times20\times16$ & 2 layers; 6 heads of width 32 \\
Each decoder & $128\times40\times32$; $64\times80\times64$; $32\times160\times128$ & Bilinear upsampling, skip concatenation and residual blocks \\
Coefficient-feature maps & $\textcolor{black}{\bm H_\ell}$: $32\times160\times128$ & Final decoder features \\
Spatial and well summaries & $\operatorname{avg}\textcolor{black}{\bm H}$, $\operatorname{max}\textcolor{black}{\bm H}$: $192$ each; $\bm P_\theta(\textcolor{black}{\bm H})$: $256$; $\bm q_{\rm well}$: $12$ & Global pooling, $16\times4\times4$ pooled grid and 12 near-well summaries \\
Pressure-level inputs & $657$ & $192+192+5+256+12$ features \\
Pressure-level head & $\mathcal B_\theta$: $657\to256\to128\to1$ & Dimensionless output scaled to $b_p$ in MPa \\
Mode features & $\textcolor{black}{\bm Z_\ell=(z_{\ell rk})}$: $512\times32$ & Inner products of centered decoder features with each POD mode \\
Coefficients & $\bm a_\ell$: $512$; $\textcolor{black}{\bm W_\ell}$: $512\times32$; $\bm\beta_\ell$: $512$ & A learned weighted sum over feature channels for each mode \\
Basis and mean shape & $\textcolor{black}{\bm \Psi_\ell}$: $512\times N_q$; $\bm\mu_{\ell,q}=(\mu_\ell(\xv_j))_{j=1}^{N_q}$: $N_q$ & 512 fixed POD basis functions per field and a separate fixed mean shape; bilinear interpolation at query coordinates \\
Physical outputs & $2\times N_q$, or $2\times160\times128$ & Coefficient--basis contraction, mean shape, scales and scalar levels; cooling (K) and pressure change (MPa) \\
Well responses & 2 scalars per query time & Full-grid readouts within 6~m of the producer (cooling) and injector (pressure change) \\
\bottomrule\end{tabular}\end{table}%
}

\DeclareTableAsset{ufno_benchmark}{%
\begin{table}[#1]
\centering\setlength{\medmuskip}{2mu}\footnotesize\setlength{\tabcolsep}{2pt}
\caption{\textbf{Public CO$_2$-storage benchmark (U-FNO dataset).} \textcolor{black}{Scores are averaged over 500 test cases, each with 24 time steps (Supplementary Section~\ref{app:co2_benchmark}). MPE and $R^2_{\mathrm{plume}}$ assess gas saturation in the plume. MRE and $R^2_p$ assess pressure build-up across the reservoir. Both $R^2$ scores are squared Pearson correlations within each case. U-FNO results use the pretrained saturation and pressure models. Other entries are means $\pm$ sample standard deviations across 3 independent training runs. Parentheses give the number of POD modes. Bold indicates the best mean in each column.}}
\label{tab:ufno_benchmark}
\begin{tabular*}{\textwidth}{@{\extracolsep{\fill}}lrrrr@{}}\toprule
\multicolumn{5}{l}{Metrics (dimensionless)}\\
Model & MPE $\downarrow$ & MRE $\downarrow$ & $R^2_{\mathrm{plume}}\uparrow$ & $R^2_p\uparrow$\\
\midrule
FNO & $0.01587\pm0.00478$ & $0.01119\pm0.00051$ & $0.97216\pm0.00547$ & $0.98308\pm0.00215$ \\
U-FNO & $0.01633$ & $0.00679$ & $0.98161$ & $0.99159$ \\
U-Net & $0.01292\pm0.00042$ & $0.00638\pm0.00062$ & $0.98285\pm0.00070$ & $0.99397\pm0.00064$ \\
POD-DeepONet (512) & $0.02165\pm0.00038$ & $0.03583\pm0.00148$ & $0.94981\pm0.00075$ & $0.87469\pm0.01801$ \\
MIONet & $0.02821\pm0.00122$ & $0.01391\pm0.00065$ & $0.94588\pm0.00098$ & $0.97618\pm0.00133$ \\
GeoUNO (512 POD) & $0.01146\pm0.00006$ & $\mathbf{0.00560\pm0.00031}$ & $0.98902\pm0.00029$ & $\mathbf{0.99624\pm0.00013}$ \\
GeoUNO (1,024 POD) & $\mathbf{0.00919\pm0.00008}$ & $0.00580\pm0.00028$ & $\mathbf{0.99157\pm0.00027}$ & $0.99579\pm0.00079$ \\
\bottomrule\end{tabular*}\end{table}%
}

\DeclareTableAsset{training_epochs}{%
\begin{table}[#1]
\centering\small\setlength{\tabcolsep}{3pt}
\caption{\textcolor{black}{\textbf{GeoUNO field errors after 99 and 198 training epochs.}} \textcolor{black}{Each of the 3 runs continues from its own 99-epoch checkpoint (Supplementary Section~\ref{app:baselines}). Paired field RMSE is averaged equally over scenarios and, for the full trajectory, over 11 forecast times. Summary rows give the mean and sample standard deviation across runs.}}
\label{tab:training_epochs}
\begin{tabular*}{\textwidth}{@{\extracolsep{\fill}}lrrrr@{}}\toprule
Seed & \multicolumn{2}{c}{All times} & \multicolumn{2}{c}{10 years} \\
 & $T$ (K) & $p$ (MPa) & $T$ (K) & $p$ (MPa) \\
\midrule
\multicolumn{5}{l}{\textit{Test after 99 epochs}} \\[2pt]
20260915 & $0.372$ & $0.435$ & $0.839$ & $0.612$ \\
20260916 & $0.373$ & $0.439$ & $0.845$ & $0.612$ \\
20260917 & $0.375$ & $0.436$ & $0.834$ & $0.617$ \\
Mean $\pm$ SD & $0.374\,\pm\,0.002$ & $0.437\,\pm\,0.002$ & $0.839\,\pm\,0.006$ & $0.614\,\pm\,0.003$ \\
\midrule
\multicolumn{5}{l}{\textit{Validation after continuation to 198 epochs}} \\[2pt]
20260915 & $0.334$ & $0.406$ & $0.738$ & $0.568$ \\
20260916 & $0.332$ & $0.401$ & $0.731$ & $0.569$ \\
20260917 & $0.327$ & $0.403$ & $0.720$ & $0.566$ \\
Mean $\pm$ SD & $0.331\,\pm\,0.003$ & $0.403\,\pm\,0.002$ & $0.729\,\pm\,0.009$ & $0.568\,\pm\,0.002$ \\
\midrule
\multicolumn{5}{l}{\textit{Test after continuation to 198 epochs}} \\[2pt]
20260915 & $0.339$ & $0.433$ & $0.750$ & $0.606$ \\
20260916 & $0.338$ & $0.429$ & $0.745$ & $0.593$ \\
20260917 & $0.332$ & $0.435$ & $0.735$ & $0.605$ \\
Mean $\pm$ SD & $0.336\,\pm\,0.004$ & $0.432\,\pm\,0.003$ & $0.744\,\pm\,0.008$ & $0.601\,\pm\,0.007$ \\
\bottomrule\end{tabular*}\end{table}%
}

\DeclareTableAsset{uniform_training_horizons}{%
\begin{table}[#1]
\centering\setlength{\medmuskip}{2mu}\fontsize{6.6}{8}\selectfont\setlength{\tabcolsep}{1pt}
\caption{\textcolor{black}{\textbf{Model size and forecast errors over the full trajectory and at 10 years.}} \textcolor{black}{Model size is measured in millions of trainable parameters. Paired RMSE and relative $L_2$ are calculated as in Table~\ref{tab:uniform_training_runs}, using all 11 forecast times or the 10-year endpoint alone. Units apply only to RMSE. Values are means $\pm$ sample standard deviations across 3 independent runs. Bold indicates the lowest mean for each metric.}}
\label{tab:uniform_training_horizons}
\begin{tabular*}{\textwidth}{@{\extracolsep{\fill}}lrlrrrr@{}}\toprule
Model & Params (M) & Metric & \multicolumn{2}{c}{All times} & \multicolumn{2}{c}{10 years} \\
 &  &  & $T$ (K) & $p$ (MPa) & $T$ (K) & $p$ (MPa) \\
\midrule
FNO & 3.15 & RMSE & $1.241\pm0.026$ & $0.939\pm0.042$ & $2.988\pm0.063$ & $1.332\pm0.064$ \\
 &  & Rel. $L_2$ & $0.1252\pm0.0027$ & $0.1731\pm0.0088$ & $0.1369\pm0.0030$ & $0.1863\pm0.0107$ \\
U-FNO & 3.94 & RMSE & $0.528\pm0.023$ & $0.536\pm0.008$ & $1.200\pm0.061$ & $0.750\pm0.008$ \\
 &  & Rel. $L_2$ & $0.0511\pm0.0024$ & $0.0977\pm0.0032$ & $0.0550\pm0.0027$ & $0.1011\pm0.0031$ \\
U-Net & 1.55 & RMSE & $0.547\pm0.005$ & $0.456\pm0.021$ & $1.314\pm0.017$ & $0.652\pm0.039$ \\
 &  & Rel. $L_2$ & $0.0537\pm0.0007$ & $0.0840\pm0.0040$ & $0.0600\pm0.0008$ & $0.0882\pm0.0060$ \\
\textcolor{black}{DeepONet} & \textcolor{black}{1.75} & \textcolor{black}{RMSE} & \textcolor{black}{$1.726\pm0.008$} & \textcolor{black}{$0.621\pm0.001$} & \textcolor{black}{$4.131\pm0.015$} & \textcolor{black}{$0.872\pm0.005$} \\
 &  & \textcolor{black}{Rel. $L_2$} & \textcolor{black}{$0.1725\pm0.0008$} & \textcolor{black}{$0.1136\pm0.0006$} & \textcolor{black}{$0.1892\pm0.0006$} & \textcolor{black}{$0.1197\pm0.0011$} \\
POD-DeepONet & 141.92 & RMSE & $1.727\pm0.014$ & $0.754\pm0.007$ & $4.153\pm0.005$ & $1.085\pm0.005$ \\
 &  & Rel. $L_2$ & $0.1719\pm0.0009$ & $0.1405\pm0.0007$ & $0.1904\pm0.0003$ & $0.1516\pm0.0013$ \\
MIONet & 30.81 & RMSE & $1.327\pm0.034$ & $0.538\pm0.006$ & $3.222\pm0.075$ & $0.749\pm0.011$ \\
 &  & Rel. $L_2$ & $0.1342\pm0.0033$ & $0.0983\pm0.0015$ & $0.1477\pm0.0035$ & $0.1019\pm0.0026$ \\
MIONet-FNN & 32.39 & RMSE & $0.942\pm0.006$ & $0.500\pm0.004$ & $2.297\pm0.004$ & $0.710\pm0.007$ \\
 &  & Rel. $L_2$ & $0.0950\pm0.0005$ & $0.0919\pm0.0010$ & $0.1052\pm0.0001$ & $0.0967\pm0.0009$ \\
GeoUNO & 3.47 & RMSE & $\mathbf{0.336\pm0.004}$ & $\mathbf{0.432\pm0.003}$ & $\mathbf{0.744\pm0.008}$ & $\mathbf{0.601\pm0.007}$ \\
 &  & Rel. $L_2$ & $\mathbf{0.0317\pm0.0004}$ & $\mathbf{0.0780\pm0.0006}$ & $\mathbf{0.0340\pm0.0004}$ & $\mathbf{0.0796\pm0.0008}$ \\
\bottomrule\end{tabular*}\end{table}%
}

\newcommand{\xv}{\bm{r}}
\newcommand{\mv}{\bm{m}}
\newcommand{\zv}{\bm{z}}

\newcommand{\dv}{\bm{d}}

\newcommand{\Ndist}{\mathcal{N}}
\newcommand{\decu}{\,\mathrm{dec}}

\newif\ifsubmission \submissionfalse
\newcommand{\placeholder}[1]{\ifsubmission
  \PackageError{main}{Unresolved placeholder: #1}{Remove every \string\placeholder\space before submission.}%
  \else{\footnotesize\color{red!55!black}[\textsc{todo}: #1]}\fi}

\theoremstyle{plain}

\raggedbottom

\begin{document}
\title[Joint neural operator for geothermal forecasting]{Joint neural operator for efficient geothermal forecasting and inference under uncertainty}

\author*[1]{\fnm{Yulong} \sur{Liu}}\email{yl3825@cornell.edu}
\author[2]{\fnm{Jonah} \sur{Botvinick-Greenhouse}}
\author[3]{\fnm{Yunan} \sur{Yang}}
\author[1]{\fnm{Chlo\'e} \sur{Arson}}

\affil*[1]{\orgdiv{Department of Earth and Atmospheric Sciences}, \orgname{Cornell University}, \orgaddress{\city{Ithaca}, \state{New York}, \country{USA}}}
\affil[2]{\orgdiv{Institute for Foundations of Data Science}, \orgname{Yale University}, \orgaddress{\city{New Haven}, \state{Connecticut}, \country{USA}}}
\affil[3]{\orgdiv{Department of Mathematics}, \orgname{Cornell University}, \orgaddress{\city{Ithaca}, \state{New York}, \country{USA}}}

\abstract{Reliable geothermal development requires forecasts of heat extraction and pressure buildup under uncertain permeability, but high-fidelity multiphysics simulations make ensemble analysis costly. Here we introduce GeoUNO, a neural operator for joint temperature--pressure forecasting, inference and design under uncertainty. \textcolor{black}{We evaluate GeoUNO on synthetic two-dimensional test scenarios representative of deep geothermal conditions in central New York State. Over the full 10-year trajectory, GeoUNO achieves average RMSEs of 0.336~K for temperature and 0.432~MPa for pressure. Both are the lowest among eight models trained under a common protocol. We then compare monitoring strategies in 24 reservoirs. Combining local permeability measurements with four years of temperature and pressure observations at 17 locations reduces the mean 10-year field RMSE by 97\% for pressure and 45\% for temperature relative to the geologic prior. Under fixed operating conditions, most of the improvement in pressure forecasts comes within the early stage of monitoring. Temperature forecasts continue to improve with longer records and depend on whether sensors sample the region cooled by injection. In a multiwell array, uncertainty-guided placement yields more accurate forecasts of cooling near the producer than space-filling placement, despite a less accurate permeability map overall.}}

\keywords{enhanced geothermal systems, operator learning, inverse problem, uncertainty quantification, history matching, reservoir characterization, thermo-hydro-mechanical simulation, optimal sensor design}

\maketitle

\section{Introduction}\label{sec:intro}

Deep geothermal energy provides low-carbon, continuous heat for district heating and other large-scale heating applications~\cite{tester2023geothermal}. In New York State and the northeastern United States, regional assessments identify opportunities for cost-effective geothermal resources beyond traditionally recognized high-temperature provinces~\cite{reber2014transformative,beckers2025socio}. Cornell's Earth Source Heat program has explored campus heating after assessing subsurface measurements from the Cornell University Borehole Observatory~\cite{arson2026cornell,tester2023geothermal,fulton2024subsurface}. A proposed development strategy uses horizontal injection and production wells with multiple hydraulic-stimulation stages to create permeable flow paths through the hot rock~\cite{beckers2025socio,niemz2024circulation, mindygaliyeva2024assessment}. However, the geothermal system long-term performance depends on heterogeneous reservoir permeability and fracture connectivity, which are only partially constrained by subsurface observations~\cite{fulton2024subsurface, hoteit2023uncertainty}.

Reservoir characterization constrains this uncertainty through complementary measurements: borehole images identify fractures at the well, while flow logs estimate the transmissivity of permeable intervals~\cite{fulcher2026improving,paillet1998flow}. Even with these observations, the inferred permeability field may remain non-unique, with multiple plausible reservoir realizations consistent with the measurements~\cite{vogt2012estimating}. Forecasts across these realizations must capture both hydraulic and thermal performance. At a prescribed circulation rate, the injection--production pressure difference determines pumping energy, while produced working-fluid temperature and flow rate determine useful heat output over time~\cite{zhou2021thermo}. Accordingly, this study aims to quantify how geological uncertainty propagates into pressure and temperature forecasts across the reservoir ensemble.

Ensemble forecasts support engineering design under uncertainty and inference from new observations~\cite{vogt2012estimating,wu2021thermal}. Their predictive value depends on observation type, duration and location. In aquifer thermal storage, for example, Bayesian monitoring-design experiments show that temperature-field prediction depends on observation-well position relative to the evolving thermal plume~\cite{thibaut2022comparing}. This motivates our systematic comparison of temperature, pressure, and local permeability observations across monitoring layouts, observation counts, and history durations.

Evaluating design and monitoring choices requires repeated simulations across large reservoir ensembles for parameter estimation, history matching and posterior forecasting. Coupled thermo--hydro--mechanical (THM) models represent fluid flow, heat transport and rock deformation of the reservoir~\cite{zhou2021thermo}, but ensemble updating requires many reservoir simulations and can therefore be computationally expensive~\cite{vogt2012estimating}. Neural operators offer a way to accelerate these coupled simulations by learning mappings between input and solution function spaces~\cite{li2020fourier,lu2021learning,liu2026operator,xue2026robust}, with demonstrated applications to subsurface multiphase flow~\cite{wen2022u}. Other machine-learning approaches have also been applied to geothermal reservoir modeling for production forecasting, parameter estimation and history matching, and optimization of operating strategies~\cite{jiang2022recurrent,suzuki2024automated,yan2024physics, ullah2024optimizing}. In this study, we develop the Geothermal Uncertainty Neural Operator (GeoUNO) to rapidly predict transient temperature and pressure fields for different permeability realizations and operating conditions. This efficiency allows repeated evaluation of large geological ensembles for history matching using monitoring data, design comparisons, and uncertainty quantification in thermal and hydraulic forecasts.

We apply the framework to synthetic two-dimensional reservoir sections representing stimulated stages of a horizontal injection--production doublet, with finite-element (FE) simulations as physical ground truth. We propagate geological ensembles to quantify forecast uncertainty and evaluate well-placement and operating decisions, including injection rate, injection temperature and producer bottom-hole pressure. We test how permeability, temperature, and pressure observations constrain uncertainty across 24 test reservoirs. We vary observation type, monitoring duration, and the number and spatial arrangement of observation locations, and evaluate 10-year temperature and pressure forecasts at both field and well-response levels.

\section{Results}\label{sec:results}

\subsection{From reservoir characterization to ensemble forecasts}\label{sec:overview}

\begin{figure}[!htbp]
\centering
\includegraphics[width=\textwidth]{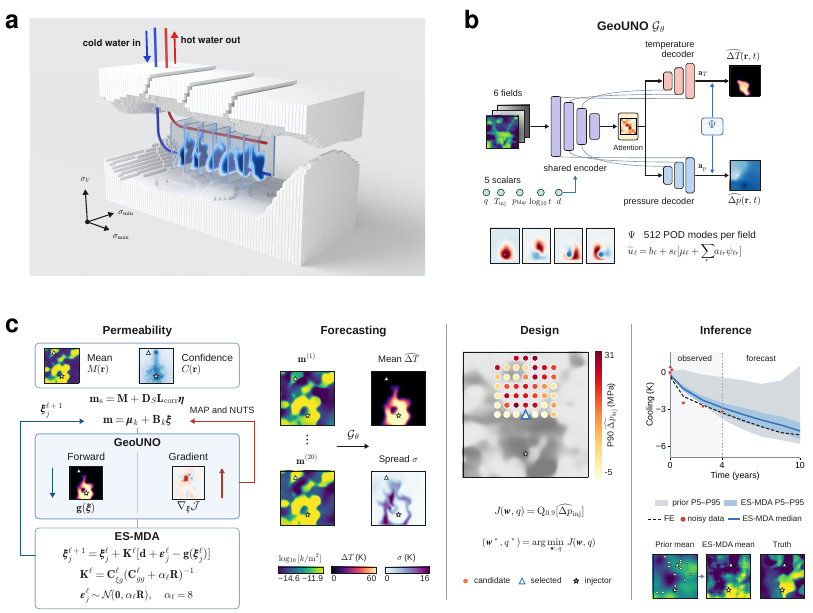}
 \caption{\textbf{GeoUNO for forecasting, design and inference.} \textbf{a}, Multistage geothermal doublet design, with 10-year FE temperature fields shown on 6 stimulation stages (20--100~$^\circ$C). \textcolor{black}{With tension positive, the laterals follow the least compressive horizontal direction, $\sigma_{\max}$, normal to the $\sigma_{\min}$--$\sigma_V$ stage sections.} \textbf{b}, \textcolor{black}{For each output field, GeoUNO uses six spatial input channels and five scalar inputs to predict the coefficients of 512 fixed POD basis functions and a scalar level. Insets show the first four cooling POD modes derived from the training data.} \textbf{c}, \textcolor{black}{Workflow linking reservoir characterization to forecasting, design and history matching. Fields $M$ and $C$ define forward permeability ensembles; 2 of 20 realizations are shown alongside the predicted 10-year cooling mean and standard deviation. The design map shows 45 location--rate candidates colored by predicted P90 injector pressure change. Stars and triangles denote injectors and producers. ES-MDA starts from a separate Gaussian prior conditioned on local permeability measurements. Cooling curves show the FE reference and ES-MDA median, with P5--P95 bands for the geologic prior and ES-MDA posterior. Lower maps show the geologic prior mean, ES-MDA mean and true log-permeability field.} Ensemble forecasts and architecture details appear in Supplementary Figs.~\ref{fig:workflow} and~\ref{fig:arch}.}
\label{fig:concept}
\end{figure}

We assume that an initial reservoir characterization is available prior to sustained production, based on geological information, well logs and hydraulic tests~\cite{fulcher2026improving,hole2008completion}. Its outcome is $(M,C)$: an estimated mean log-permeability field $M$ and spatial confidence field $C$ (Fig.~\ref{fig:concept}c). We use synthetic $(M,C)$ fields to quantify how geological uncertainty affects temperature and pressure forecasts. A Gaussian random field model uses these fields and a scenario-specific uncertainty amplitude to sample spatially correlated log-permeability realizations, with higher confidence corresponding to smaller deviations from $M$. GeoUNO jointly predicts temperature and pressure from each realization, well locations, operating conditions and forecast time. For fixed permeability and operating inputs, GeoUNO is deterministic, and each realization produces a paired thermal and hydraulic trajectory. The resulting ensemble defines forecast distributions over a 10-year horizon (Supplementary Fig.~\ref{fig:workflow}).

Fig.~\ref{fig:concept}a illustrates the conceptual design of a multistage geothermal doublet. GeoUNO combines a shared encoder with temperature and pressure branches that reconstruct the 2 fields using fixed proper orthogonal decomposition (POD) basis functions with mode-dependent feature aggregation (Fig.~\ref{fig:concept}b). The workflow in Fig.~\ref{fig:concept}c links ensemble forecasting, design and history matching. History matching uses a Gaussian log-permeability prior fitted to training fields. Local permeability measurements, when available, condition this prior, and temperature and pressure histories update reservoir estimates. Automatic differentiation provides gradients for maximum a posteriori (MAP) estimation and sampling with the no-U-turn sampler (NUTS). The ensemble smoother with multiple data assimilation (ES-MDA) updates permeability using ensemble covariances between permeability parameters and predicted observations.

The synthetic reservoirs represent deep geothermal conditions in central New York State~\cite{tester2023geothermal}. Regional outcrop and borehole observations guide the fracture size and orientation distributions~\cite{forstner2026,fulcher2026improving}. Three-dimensional discrete fracture networks are sliced into fracture-trace maps, from which we construct plausible post-stimulation permeability fields for the continuum model (Supplementary Figs.~\ref{fig:dfn} and~\ref{fig:mconstruction}). A coupled THM finite-element model simulates each realization over 10 years within one stimulation stage, providing reference temperature and pressure fields (Supplementary Fig.~\ref{fig:workflow}c).

The simulation database contains 4,936 reservoir characterizations, each specified by mean log-permeability $M$ and confidence $C$. A scenario combines a characterization with a producer location, operating controls, reservoir depth and uncertainty amplitude. Here, 7,814 scenarios include multiple operating configurations for some characterizations. Within each scenario, permeability uncertainty is represented by an ensemble of realizations. FE simulations provide the corresponding temperature and pressure fields at $11$ stored times from approximately 2 hours to 10 years. Training and held-out evaluation use 88,283 permeability realizations across 7,811 scenarios, including 72,939 realizations in 6,582 training scenarios. Each $(M,C)$ pair belongs to one data split.

\subsection{Forward accuracy and forecast distributions}\label{sec:forward_accuracy}

We assess GeoUNO's temperature- and pressure-field accuracy over 10 years. We evaluate 3 independently initialized GeoUNO models after 198 epochs of training, on all $11$ stored times for 618 test scenarios containing 8,621 permeability realizations. Each predicted field is paired with the target FE response to the same permeability and operating conditions. Mean temperature and pressure RMSEs are $0.336\,\pm\,0.004$~K and $0.432\,\pm\,0.003$~MPa (mean $\pm$ sample standard deviation; Supplementary Table~\ref{tab:temporal_fields}). Ensemble-mean field errors are $0.280\,\pm\,0.004$~K and $0.358\,\pm\,0.004$~MPa (Supplementary Table~\ref{tab:temporal_fields}).

Near-well prediction accuracy connects the predicted fields to engineering outcomes. On the same 618-scenario cohort, paired near-well RMSEs across the 3 GeoUNO training runs are $1.081\,\pm\,0.008$~K for temperature around the producer and $0.430\,\pm\,0.003$~MPa for pressure around the injector. Producer-block temperature represents the thermal response of the extracted fluid, while injector-block pressure indicates the pressure required to sustain circulation. We also assess whether GeoUNO captures less favorable outcomes under geological uncertainty by comparing the 90th percentiles (P90) of producer-block cooling and injector-block pressure rise across permeability realizations for each scenario and time. Using identical 6-m averaging regions, the RMSEs between GeoUNO and FE P90 values are 0.805~K for cooling and 0.830~MPa for pressure rise, computed across the 532 scenarios with at least 4 realizations at each time and then averaged over all $11$ times (Supplementary Table~\ref{tab:forward_wasserstein}). Figs.~\ref{fig:temperature_forecasts}b--d and~\ref{fig:pressure_forecasts}b--d show the evolving temperature and pressure fields, the corresponding well responses, and prediction errors over time. Fig.~\ref{fig:temperature_forecasts}c shows how permeability uncertainty propagates through producer-temperature histories to output thermal power forecasts, comparing GeoUNO predictions with the FE ensemble.

GeoUNO also reproduces the marginal temperature and pressure distributions of their FE counterparts. Across the 532 scenarios with at least 4 realizations, the time-averaged, spatially averaged Wasserstein-1 distances are 0.156~K for temperature and 0.371~MPa for pressure. These distribution errors retain the physical units of each response (Supplementary Table~\ref{tab:forward_wasserstein}). Complementary comparisons of reservoir-mean cooling and pressure change, together with ensemble-mean well responses, show close agreement between GeoUNO and FE across scenarios and forecast times (Supplementary Fig.~\ref{fig:regress}).

Under a common 198-epoch training protocol, GeoUNO achieves the lowest mean RMSE and relative $L_2$ for both fields over the full horizon and at 10 years among the 8 model configurations (Table~\ref{tab:uniform_training_runs}; Supplementary Table~\ref{tab:uniform_training_horizons}). Its full-horizon RMSEs are 0.336~K and 0.432~MPa, with 10-year RMSEs of 0.744~K and 0.601~MPa. \textcolor{black}{On the public U-FNO CO$_2$-storage benchmark~\cite{wen2022u}, GeoUNO with 512 POD basis functions gives the lowest mean pressure MRE (mean relative error; 0.00560) and highest mean casewise $R^2_p$ (0.99624) among the evaluated models. GeoUNO with 1,024 POD functions gives the lowest mean saturation MPE (plume mean absolute error) and highest $R^2_{\mathrm{plume}}$ (Supplementary Table~\ref{tab:ufno_benchmark}; Supplementary Section~\ref{app:co2_benchmark}).} The GeoUNO model used in the application analyses predicts both fields at all $11$ times in an average of 0.0125~s per realization across 108 matched test realizations, compared with 380.2~s for FE simulation. With GeoUNO running on a single GPU and FE on 8 CPU ranks, the ratio of aggregate FE to GeoUNO wall times is approximately 30,521, (see Supplementary Table~\ref{tab:forward_speed}). This reduction enables repeated propagation of reservoir ensembles during well placement design, history matching and monitoring design.

\tableasset[!htbp]{uniform_training_runs}

\subsection{Endpoint field and well-response predictions}\label{sec:endpoint_predictions}

\begin{figure}[!htbp]
\centering
\includegraphics[width=0.94\textwidth]{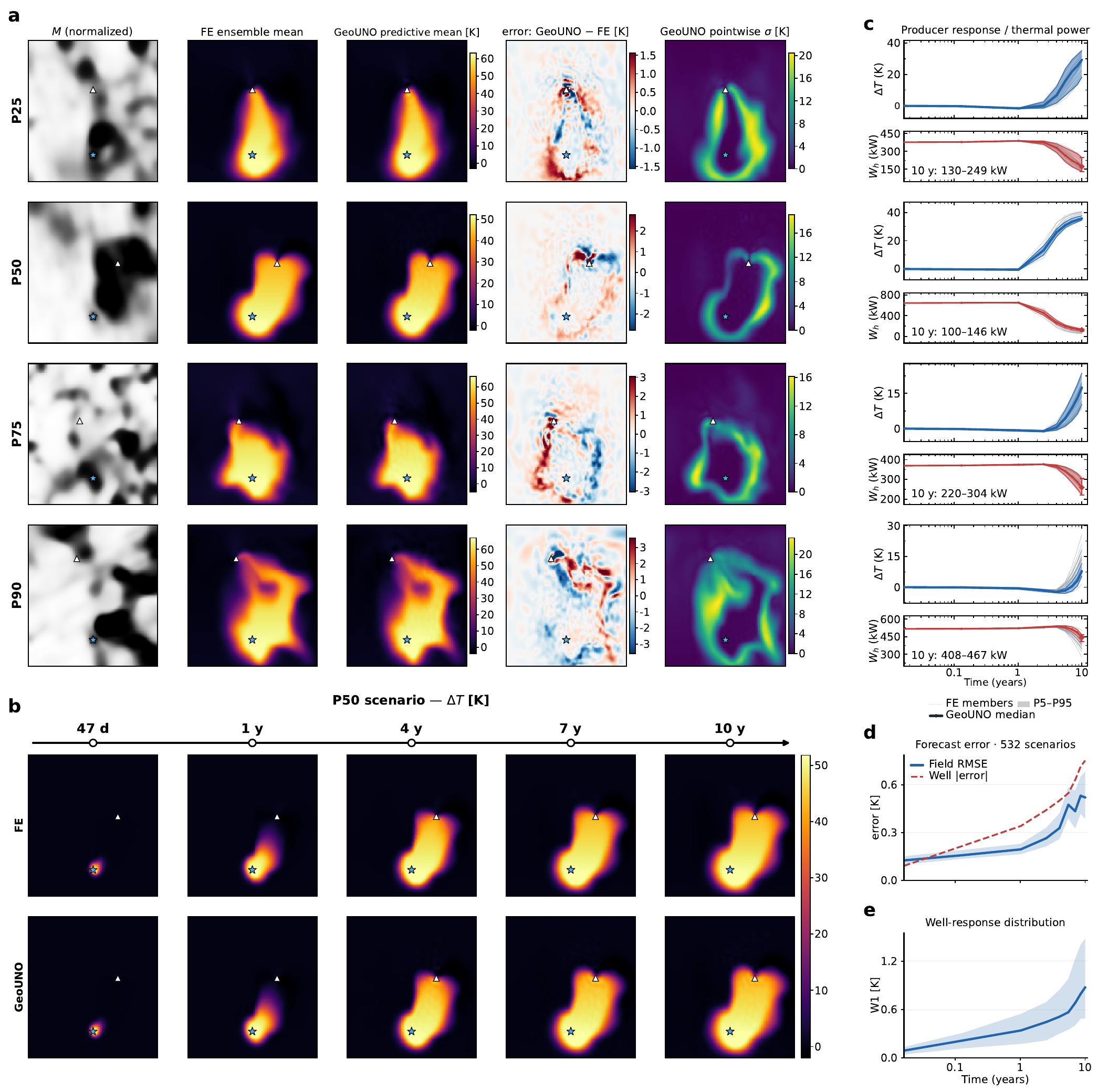}
\caption{\textbf{GeoUNO forecasts of reservoir cooling and thermal power.} \textcolor{black}{\textbf{a}, Rows show scenarios near P25, P50, P75 and P90 of the 10-year ensemble-mean field RMSE among 532 scenarios with at least 4 FE realizations. FE and GeoUNO means share a color scale within each row. Error maps show GeoUNO minus FE. Stars mark injectors and triangles mark producers. \textbf{b}, Evolution of cooling in the P50 scenario. \textbf{c}, Producer-block cooling and thermal power $W_h$ (Supplementary Section~\ref{app:well_outputs}). Gray curves show FE realizations. Colored curves and bands show GeoUNO medians and P5--P95 intervals, with diamonds and bars marking 10-year power estimates.  \textbf{d}, RMSE of the ensemble-mean cooling field (solid) and absolute error in mean producer cooling (dashed). \textbf{e}, Wasserstein-1 distance for producer-block cooling. Lines show medians across all 532 scenarios, and shading
indicates interquartile ranges.}}
\label{fig:temperature_forecasts}
\end{figure}

\begin{figure}[!htbp]
\centering
\includegraphics[width=0.96\textwidth]{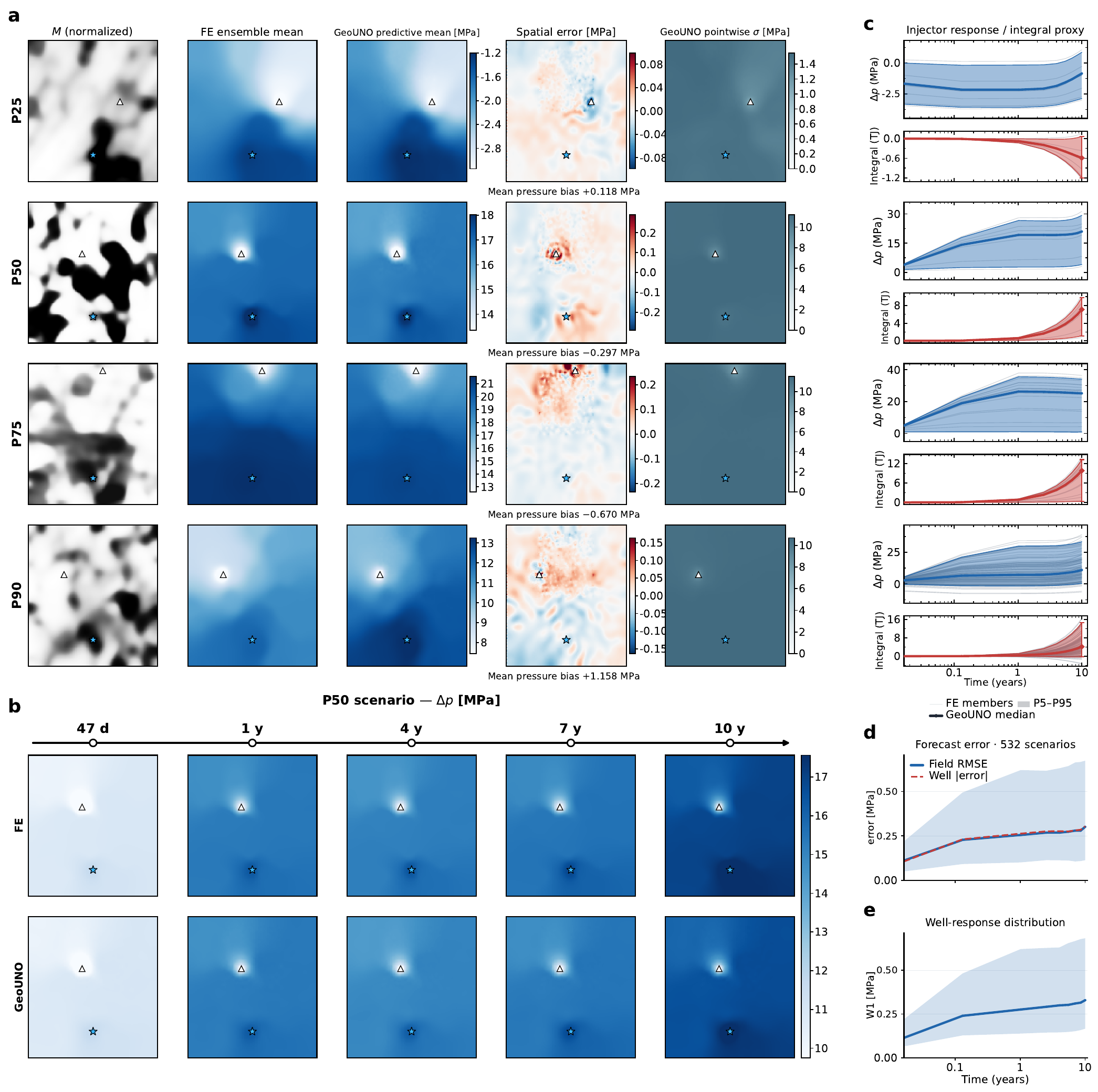}
\caption{\textbf{GeoUNO forecasts of reservoir pressure change and the cumulative pressure proxy.} \textcolor{black}{\textbf{a}, Rows show scenarios near P25, P50, P75 and P90 of the 10-year ensemble-mean field RMSE among 532 scenarios with at least 4 FE realizations. FE and GeoUNO means share a color scale within each row. Error maps show GeoUNO minus FE with the spatial mean removed. Stars mark injectors and triangles mark producers. \textbf{b}, Evolution of pressure change in the P50 scenario. \textbf{c}, Injector-block pressure change and cumulative pressure proxy $E_p$ (Supplementary Section~\ref{app:well_outputs}). Gray curves show FE realizations. Colored curves and bands show GeoUNO medians and P5--P95 intervals, with diamonds and bars marking 10-year estimates of $E_p$. \textbf{d}, RMSE of the ensemble-mean pressure-change field (solid) and absolute error in mean injector pressure change (dashed). \textbf{e}, Wasserstein-1 distance for injector-block pressure change. Lines show medians across all 532 scenarios, and shading
indicates interquartile ranges.}}
\label{fig:pressure_forecasts}
\end{figure}

Long-term design depends on the endpoint reservoir state. At 10 years, paired field RMSE across the 3 independent GeoUNO runs is $0.744\,\pm\,0.008$~K for temperature and $0.601\,\pm\,0.007$~MPa for pressure. The corresponding ensemble-mean errors are $0.572\,\pm\,0.009$~K and $0.491\,\pm\,0.008$~MPa (Supplementary Table~\ref{tab:temporal_fields}). Rows in Fig.~\ref{fig:temperature_forecasts}a and Fig.~\ref{fig:pressure_forecasts}a illustrate scenarios near the P25, P50, P75 and P90 percentiles of 10-year ensemble-mean error, separately for temperature and pressure.

The temperature maps reproduce the location and extent of reservoir cooling, including the spatial variation in ensemble spread (Fig.~\ref{fig:temperature_forecasts}a).

At 10 years, spatially averaged Wasserstein-1 distances are 0.375~K for temperature and 0.518~MPa for pressure (Supplementary Table~\ref{tab:forward_wasserstein}). For each of the 532 eligible test scenarios, GeoUNO propagates its stored permeability ensemble, and Wasserstein-1 compares the predicted and FE well-response distributions. The median scenario-level distances are 0.876~K for producer temperature and 0.329~MPa for injector pressure (Figs.~\ref{fig:temperature_forecasts}e and~\ref{fig:pressure_forecasts}e). These well-response distributions provide the cooling and pressure quantiles used in design comparisons.

\subsection{Well placement and operating choices under uncertainty}\label{sec:well_design}

Well placement and injection rate affect both heat recovery and the pressure required to sustain circulation~\cite{forge2024wellplacement}. Geothermal systems are designed to optimize thermal performance while minimizing pumping and drilling costs~\cite{sun2024qualitative}. Here we use ensemble forecasts to rank candidate producer locations and operating settings under permeability uncertainty, and test whether GeoUNO selects the same optimal configurations as FE simulations.

The well placement comparison includes 164 candidate combinations of producer location and injection rate across 6 permeability ensembles. Five ensembles include multiple rates, and one uses a single rate. GeoUNO and FE evaluate all candidates within each ensemble using the same permeability realizations. Candidates are ranked by 3 objectives evaluated at the end of the forecast period, each minimized separately: median producer cooling, median injector pressure increase, and P90 injector pressure increase.

\begin{figure}[!htbp]
\centering
\includegraphics[width=0.96\textwidth]{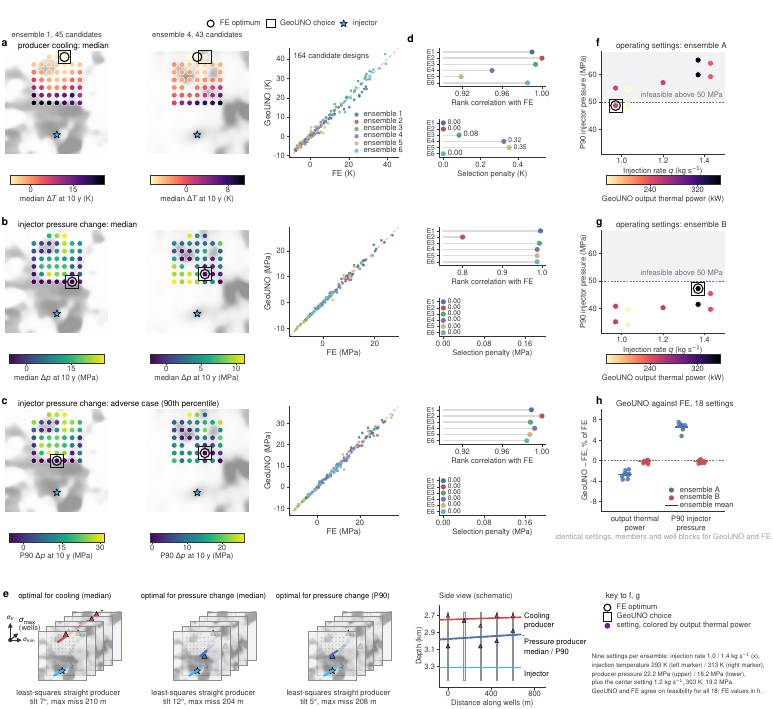}
\caption{\textbf{Well placement and operating choices under permeability uncertainty.} \textbf{a--c}, Ten-year objectives minimized separately for each ensemble. Maps show GeoUNO predictions of median producer cooling (\textbf{a}), median injector pressure change (\textbf{b}) and P90 injector pressure change (\textbf{c}) for the two largest candidate sets. Scatter plots compare GeoUNO and FE for all 164 location--rate combinations across 6 ensembles. \textbf{d}, Spearman rank correlations and FE selection penalties. For each ensemble and metric in \textbf{a--c}, the penalty is the increase in FE-simulated cooling or pressure change from the FE-optimal design to the GeoUNO-selected design. \textbf{e}, Straight production wells fitted by least squares to the selected locations in ensembles 1--5, treated as stages 150~m apart. Maximum miss is the largest in-plane distance from a selected location to the fitted well. \textbf{f,g}, Median thermal power and P90 absolute injector pressure for ensembles A and B. Within each ensemble, 9 settings share 4 permeability realizations (Supplementary Table~\ref{tab:operating_controls}). Shading marks pressures above 50~MPa. Open circles and squares mark FE optima and GeoUNO choices, respectively. \textbf{h}, Percentage differences, $100(\mathrm{GeoUNO}-\mathrm{FE})/\mathrm{FE}$, for median output thermal power and P90 absolute
injector pressure. Dots show individual settings and bars show ensemble means.}
\label{fig:design}
\end{figure}

Across the 6 ensembles, the median correlations between GeoUNO and FE candidate rankings are 0.9877, 0.9878, and 0.9888 for the 3 objectives, respectively. GeoUNO selects an FE-optimal candidate in 3 of the 6 ensembles for median producer cooling and in all 6 for each pressure objective. When evaluated with FE, the candidates selected by GeoUNO have a maximum selection penalty of $0.354~\mathrm{K}$ for producer cooling and zero for both pressure objectives. Fig.~\ref{fig:design} shows all 164 configurations.

A separate experiment evaluates operating choices using 2 test permeability ensembles, A and B, at the same fixed producer location and reservoir depth. The objective is to maximize median output thermal power, $W_h=q\,c_w(T_{\rm prod}-T_{\rm inj})$, subject to an illustrative 50~MPa limit on P90 absolute injector pressure (Supplementary Table~\ref{tab:operating_controls}).

GeoUNO selects the FE-optimal operating setting in both ensembles (Fig.~\ref{fig:design}f--h). The rankings of median output thermal power have correlations of 0.9833 and 0.9667 in ensembles A and B, respectively, and both models agree on which of the $18$ settings satisfy the pressure limit. GeoUNO can therefore support geothermal design under permeability uncertainty.

\subsection{Permeability inference through history matching}\label{sec:history_matching}

\textcolor{black}{Forward comparisons between GeoUNO and FE assume known permeability, whereas in practice permeability remains uncertain even with local measurements and monitoring histories. We use GeoUNO for history matching in 24 synthetic reservoirs, inferring permeability from local measurements and temperature and pressure histories. Then evaluate the reductions in 10-year forecast errors for temperature and pressure.}

\begin{figure}[!htbp]\centering
\includegraphics[width=\textwidth]{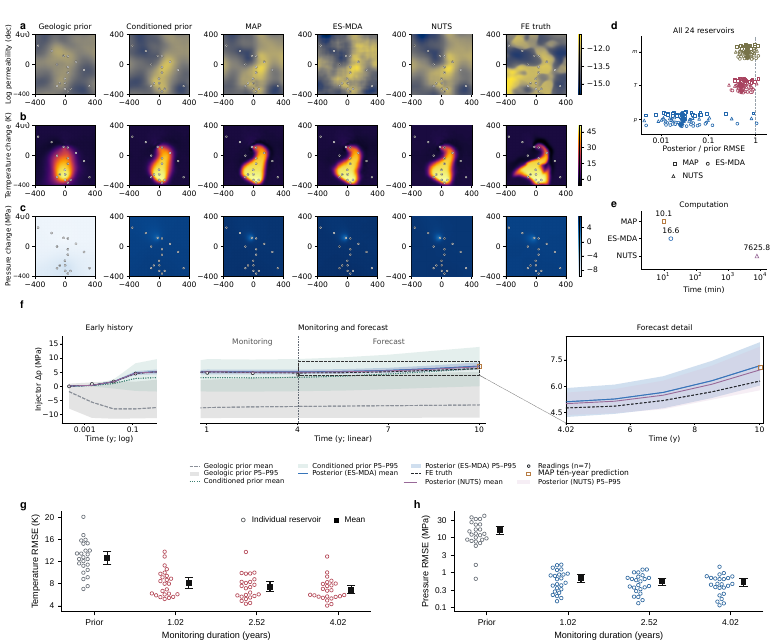}
\caption{\textbf{Permeability inference and 10-year forecasts.} \textbf{a--c}, Log-permeability, cooling and pressure change for one test reservoir. Columns distinguish the geologic prior, conditioned prior, MAP, ES-MDA, NUTS and FE truth. Circles mark the 17 monitoring locations. \textbf{d}, RMSE relative to the geologic prior for each reservoir. Diamonds mark medians. \textbf{e}, Mean inference times across reservoirs (Supplementary Table~\ref{tab:inference_cost}). \textbf{f}, Injector-block pressure history during monitoring and forecasting. Lines show ensemble means and the FE reference, with shading for P5--P95 intervals. Circles mark 7 observations used for history matching. \textbf{g,h}, Ten-year field RMSE for temperature (\textbf{g}) and pressure (\textbf{h}) under the geologic prior and after ES-MDA using 1.02, 2.52 or 4.02 years of observations at the same 17 locations. Open circles represent individual reservoirs. Black squares mark the mean across 24 reservoirs, and whiskers show its 95\% bootstrap confidence interval.}
\label{fig:inversion}\end{figure}

\textcolor{black}{The geological prior distribution of log-permeability is Gaussian. Its spatial statistics are estimated from the training fields, and a mean field is sampled separately for each reservoir. Conditioning this prior on one $\log_{10}k$ measurement at each of 17 locations gives the conditioned prior distribution (Fig.~\ref{fig:inversion}a). These measurements alone reduce the mean 10-year field RMSE from 12.675 to 9.360~K for temperature and from 15.772 to 3.124~MPa for pressure (Table~\ref{tab:hm_networks}).}

\textcolor{black}{History matching then incorporates the temperature and pressure histories at the same locations, updating the conditioned prior to a posterior distribution for permeability. MAP maximizes the posterior density to obtain a single estimate, ES-MDA approximates the posterior with an ensemble, and NUTS samples from it.}

For MAP and ES-MDA, the mean 10-year field RMSEs are 7.664 and 6.909~K for temperature and 0.476 and 0.519~MPa for pressure, respectively. Relative to forecasts from the geological prior distribution, ES-MDA reduces mean pressure and temperature errors by 96.7\% and 45.5\%, respectively. MAP yields lower mean permeability and pressure-field errors, whereas ES-MDA yields a lower mean temperature-field error (Table~\ref{tab:hm_networks}). Both methods improve forecasts, with larger proportional gains for pressure.

Across the same 24 reservoirs, NUTS yields mean log-permeability, temperature-field and pressure-field RMSEs of 0.679~dec, 6.719~K and 0.450~MPa, respectively, the lowest among the three methods (Table~\ref{tab:hm_networks}).

Near-well forecasts provide a complementary assessment across all 24 reservoirs. Mean near-producer temperature RMSEs are 1.615 and 1.919~K for MAP and ES-MDA, respectively; near-injector pressure RMSEs are 0.349 and 0.416~MPa (Table~\ref{tab:hm_networks}). MAP gives lower mean near-well errors for both quantities than ES-MDA. ES-MDA provides ensemble uncertainty, with mean P5--P95 widths of 4.865~K for producer temperature and 1.569~MPa for injector pressure (Supplementary Table~\ref{tab:inverse_well_scores}). For NUTS, the corresponding near-well RMSEs are 1.798~K and 0.341~MPa, and the mean interval widths are 5.193~K and 1.421~MPa.

Eight ES-MDA updates with 256 realizations require 2,048 forward evaluations through 4.02 years. For this workload, we estimate a 768-fold reduction in forward time, from 110.5~h with FE on 8 MPI ranks to 8.6~min with GeoUNO on 8 CPU threads (Supplementary Table~\ref{tab:inference_cost}). On 4 CPU threads, GeoUNO-based ES-MDA takes an average of 16.6~min across 24 reservoirs, including ensemble updates. Three-start MAP averages 10.1~min and 793 objective-and-gradient evaluations on 4 CPU threads. NUTS averages 127.1~h summed over 4 chains and 771,961 potential-and-gradient evaluations per reservoir, using 16 CPU threads per chain. We use ES-MDA in the subsequent monitoring experiments to assess how monitoring choices affect both forecast accuracy and uncertainty.

\tableasset[!htbp]{hm_networks}

\subsection{Monitoring duration and long-term forecast accuracy}

We use the same 17 monitoring locations and permeability measurements as in Section~\ref{sec:history_matching} and vary only the length of the temperature and pressure histories. For histories ending at 1.02, 2.52 and 4.02 years, ES-MDA yields mean 10-year field RMSEs of 8.133, 7.390 and 6.909~K for temperature and 0.678, 0.553 and 0.519~MPa for pressure (Fig.~\ref{fig:inversion}g,h).

Extending the history from 1.02 to 4.02 years reduces mean temperature-field RMSE by 1.22~K and pressure-field RMSE by 0.16~MPa. Mean near-producer temperature RMSE decreases from 2.712 to 2.288 and 1.919~K. Pressure forecasts under constant operating conditions are therefore constrained largely within the first year, when the mean pressure-field RMSE falls from 3.124~MPa for the conditioned prior to 0.678~MPa, whereas thermal forecasts continue to improve with longer monitoring (Table~\ref{tab:hm_networks}; Supplementary Table~\ref{tab:monitoring_horizon}).

\subsection{Spatial monitoring design and forecast accuracy}\label{sec:monitoring_design}

\textcolor{black}{The monitoring layout in Section~\ref{sec:history_matching} assumes access to locations distributed across the reservoir. Such access is often expensive and impractical in the field, where measurements are largely confined to boreholes. A single monitoring well can instead provide measurements along its trajectory, for example through distributed temperature sensing with fiber-optic cable~\cite{read2013fractured,bense2016downhole}. We therefore consider this more practical arrangement and assess how the monitoring-well trajectory, sensor count, and placement strategy affect 10-year forecast accuracy relative to a distributed layout.}

\begin{figure}[!htbp]\centering
\includegraphics[width=\textwidth]{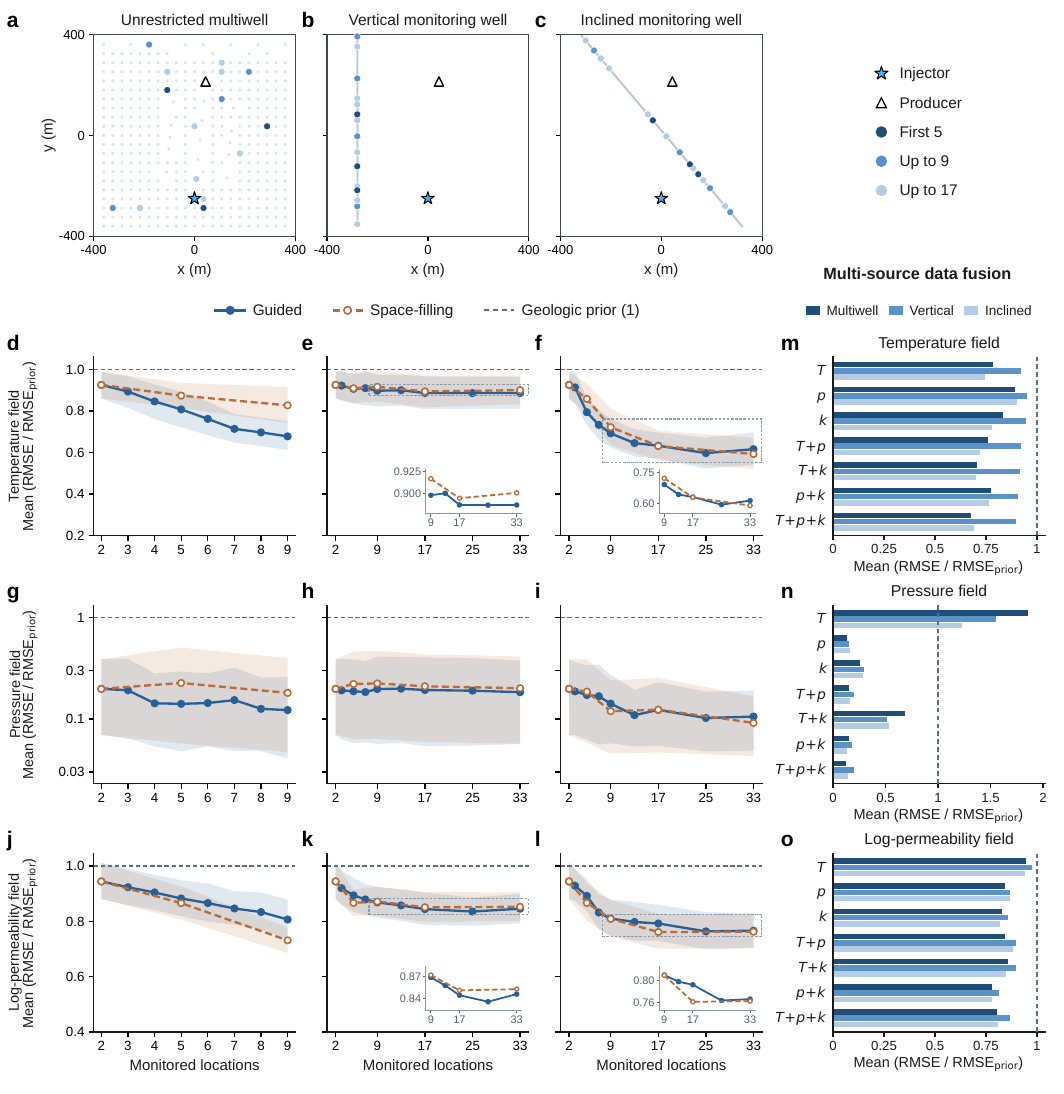}
\color{black}
\caption{\textbf{Monitoring access and forecast accuracy.} \textbf{a--c}, Nested guided arrays of 5, 9 and 17 locations (dark to pale blue), including both operating wells. \textbf{d--l}, Guided and space-filling placement for 10-year temperature (\textbf{d--f}) and pressure (\textbf{g--i}) forecasts and log-permeability reconstruction (\textbf{j--l}). Curves span 2--9 locations for multiwell access and 2--33 for the Vertical and Inclined wells. Bands show 95\% bootstrap confidence intervals across reservoirs. \textbf{m--o}, Bars illustrate the effects of multi-source data fusion by comparing seven combinations of temperature histories ($T$), pressure histories ($p$) and local permeability measurements ($k$). Histories extend to 4.02 years. In \textbf{d--o}, we divide each field RMSE by the corresponding geologic prior RMSE before averaging across 24 reservoirs. The vertical axes in \textbf{g--i} show this ratio on a logarithmic scale. Grey dashed lines mark a ratio of 1.}
\label{fig:monitoring}\end{figure}

\textcolor{black}{Three monitoring configurations are studied: Unrestricted multiwell, with locations distributed across the reservoir and assumed accessible through multiple wells; Vertical monitoring well; and Inclined monitoring well (Fig.~\ref{fig:monitoring}a--c). All layouts include the injector and producer.}

Within each configuration, we compare uncertainty-guided placement with space-filling placement. Uncertainty-guided placement selects locations to reduce future well-response variance estimated from validation responses~\cite{attia2018goal}, while space-filling placement uses geometric distances alone to improve spatial coverage (Supplementary Fig.~\ref{fig:monitoring_layouts}). Both strategies begin with the injector and producer and add locations sequentially to form nested layouts, allowing comparisons at equal location counts (Fig.~\ref{fig:monitoring}d--l).

For Unrestricted multiwell access, we evaluate guided arrays at every count from 2 to 9 locations and space-filling arrays at 2, 5 and 9 locations. At 9 locations, guided placement reduces mean temperature-field RMSE from 10.051 to 8.398~K and near-producer temperature RMSE from 4.143 to 2.514~K relative to space-filling placement (Fig.~\ref{fig:monitoring}d; Supplementary Fig.~\ref{fig:temperature_by_layout}a,b). Mean pressure-field RMSE also decreases, from 0.769 to 0.684~MPa (Fig.~\ref{fig:monitoring}g; Source Data). \textcolor{black}{Guided placement nevertheless gives a higher mean log-permeability RMSE ratio than space-filling placement at the same count (Fig.~\ref{fig:monitoring}j). It resolves permeability better within 100~m of the line connecting the injector and producer (0.573 versus 0.708~dec) but worse in the rest of the reservoir (0.860 versus 0.749~dec, Source Data), concentrating information on the permeability that controls the well responses.}

Expanding the guided multiwell array from 2 to 9 locations reduces mean 10-year temperature-field RMSE from 11.536 to 8.398~K and pressure-field RMSE from 1.102 to 0.684~MPa (Fig.~\ref{fig:monitoring}d,g; Supplementary Fig.~\ref{fig:monitoring_size}a,b; Source Data). Increasing the number of locations from 6 to 7 reduces mean temperature-field RMSE from 9.421 to 8.846~K, illustrating the value of an individual addition within a sparse monitoring array.

Well trajectory also matters when monitoring access is restricted to one borehole. At 9 locations, mean temperature-field RMSE is 11.098~K for the Vertical monitoring well and 8.413~K for the Inclined monitoring well; near-producer temperature RMSE is 4.212 and 3.083~K, respectively (Fig.~\ref{fig:monitoring}e,f; Supplementary Table~\ref{tab:monitoring_channels}). The tested inclined trajectory yields lower mean thermal errors at the same observation count.

Sparse multiwell expansion improves local accuracy and narrows forecast intervals. From 2 to 9 locations, mean near-producer temperature RMSE decreases from 4.366 to 2.514~K and mean producer-temperature P5--P95 width from 11.019 to 6.865~K (Supplementary Fig.~\ref{fig:monitoring_size}d,e; Source Data). These endpoint improvements show the value of expanded monitoring access. We also evaluate larger multiwell arrays with up to 33 locations (Supplementary Figs.~\ref{fig:temperature_by_layout}a--c and~\ref{fig:monitoring_size}; Supplementary Tables~\ref{tab:monitoring_budget} and~\ref{tab:monitoring_paired}).

\subsection{Multi-source observations and forecast accuracy}\label{sec:observation_types}

Across 24 reservoirs, we compare all seven combinations of temperature histories, pressure histories and local permeability measurements. Both histories extend to 4.02 years. Within each geometry, we use the same nine guided locations, including both operating wells, with matched random draws and observation noise. The prior forecast is the GeoUNO ensemble mean under the geologic prior, without local observations. For the 10-year forecasts and log-permeability estimates in Fig.~\ref{fig:monitoring}m--o, we divide each reservoir's field RMSE by its prior RMSE before averaging.

With Unrestricted multiwell access, adding temperature histories to pressure histories reduces the mean temperature-field RMSE ratio from 0.894 to 0.761, while the mean pressure-field ratio rises from 0.132 to 0.147 (Fig.~\ref{fig:monitoring}m,n). Temperature histories alone yield mean ratios of 0.784 for temperature and 1.857 for pressure. Although the mean pressure-field ratio exceeds 1, pressure-field RMSE falls below the prior value in 13 of 24 reservoirs. With all three observation types, this number rises to 23 of 24 (Supplementary Fig.~\ref{fig:reservoir_errors}b). \textcolor{black}{Matching temperature therefore improves thermal forecasts at some cost to pressure forecasts, a trade-off that is most severe when pressure is not observed.}

\textcolor{black}{For temperature-only monitoring, the mean temperature-field RMSE ratio is lower for the Inclined well than for the Vertical well (0.748 versus 0.920, Fig.~\ref{fig:monitoring}m). Adding pressure histories reduces mean near-injector pressure RMSE from 13.463 to 0.566~MPa for multiwell access, from 11.453 to 0.782~MPa for the Vertical well and from 10.269 to 0.698~MPa for the Inclined well (Supplementary Fig.~\ref{fig:well_forecasts}c). For the two single-well layouts, the Inclined well therefore gives the more accurate thermal forecasts, because its sensors are more likely to reach the cooled region.}

\textcolor{black}{Adding local permeability measurements to both histories improves near-well forecasts in all three geometries. For multiwell access, mean near-producer temperature RMSE decreases from 2.769 to 2.514~K and mean near-injector pressure RMSE from 0.566 to 0.491~MPa (Supplementary Fig.~\ref{fig:well_forecasts}a,c). Compared with permeability measurements alone, the combination of all three observation types reduces the mean log-permeability RMSE ratio from 0.828 to 0.807 for multiwell access and from 0.817 to 0.810 for the Inclined well. For the Vertical well, the ratio increases from 0.858 to 0.868 (Fig.~\ref{fig:monitoring}o). Permeability measurements therefore sharpen near-well forecasts, whereas the histories leave the accuracy of the permeability estimate almost unchanged.}

\textcolor{black}{With temperature and permeability observations fixed, adding pressure histories reduces the mean pressure-field RMSE ratio from 0.684 to 0.122 for multiwell access, from 0.517 to 0.198 for the Vertical well and from 0.533 to 0.142 for the Inclined well. The mean temperature-field ratio decreases by only 0.031, 0.022 and 0.011, respectively (Fig.~\ref{fig:monitoring}m,n). Near the producer, mean temperature RMSE decreases for multiwell access and the Vertical well but increases from 2.956 to 3.083~K for the Inclined well (Supplementary Fig.~\ref{fig:well_forecasts}a; Supplementary Table~\ref{tab:monitoring_channels}). Pressure histories therefore benefit mainly pressure forecasts, and their thermal benefit is small and not guaranteed near the producer.}

\section{Discussion}\label{sec:discussion}

GeoUNO provides accurate joint forecasts of reservoir temperature and pressure at a computational cost that permits repeated evaluation of large permeability ensembles. Across 618 test scenarios, GeoUNO achieves the lowest mean RMSE and relative $L_2$ error for both fields among the eight models evaluated over the full 10-year trajectory and at its endpoint (Table~\ref{tab:uniform_training_runs} and Supplementary Table~\ref{tab:uniform_training_horizons}). Predicting both fields at all 11 forecast times takes an average of 0.0125~s per permeability realization on one GPU (Supplementary Table~\ref{tab:forward_speed}). On the public CO$_2$-storage benchmark, GeoUNO also achieves the best mean scores for pressure with 512 POD basis functions and for saturation with 1,024 (Supplementary Table~\ref{tab:ufno_benchmark}).

Rapid ensemble propagation and automatic differentiation extend the use of GeoUNO to permeability inference and posterior forecasting. We first condition the geologic prior on local permeability measurements and then use ES-MDA to match temperature and pressure histories. Across 24 synthetic reservoirs, these two steps reduce mean 10-year field RMSE by 96.7\% for pressure and 45.5\% for temperature relative to the geologic prior (Table~\ref{tab:hm_networks}). MAP provides accurate near-well point forecasts, while ES-MDA retains an ensemble representation of forecast uncertainty~\cite{emerick2013}.

The value of monitoring depends on both the forecast target and the observation period. Relative to the conditioned prior, the first year of joint monitoring accounts for 94\% of the reduction in mean pressure-field RMSE achieved over four years, compared with 50\% for temperature (Table~\ref{tab:hm_networks} and Supplementary Table~\ref{tab:monitoring_horizon}). This difference is consistent with the rapid hydraulic response to pumping and the slower advance of cooling through the reservoir. Under fixed operating conditions, longer monitoring therefore offers greater additional value for thermal forecasts.

\textcolor{black}{Thermal forecasts are particularly sensitive to monitoring geometry. At nine guided locations, the inclined well nearly matches the multiwell array in mean temperature-field RMSE, although the multiwell array gives more accurate forecasts near the producer (Supplementary Table~\ref{tab:monitoring_channels}). The inclined well also outperforms the vertical well with permeability measurements alone, suggesting that its advantage partly reflects where it samples the permeability field. Within the nine-location multiwell array, uncertainty-guided placement reduces mean near-producer temperature RMSE by 39\% relative to space-filling placement, despite a higher reservoir-wide permeability error (Fig.~\ref{fig:monitoring}j and Supplementary Fig.~\ref{fig:temperature_by_layout}b). These results highlight the importance of resolving permeability between the operating wells when the objective is to forecast heat production.}

\textcolor{black}{Joint thermal and hydraulic forecasts also support engineering decisions under geological uncertainty. GeoUNO selects an FE-optimal configuration for both injector-pressure objectives across all six permeability ensembles. For median producer cooling, differences in the selected configurations incur a maximum FE penalty of 0.354~K. In the separate operating-control experiment, GeoUNO and FE agree on feasibility across all 18 settings and select the same configuration for maximizing median thermal power in each ensemble (Fig.~\ref{fig:design}).}

Future work will use additional observations from the Cornell University Borehole Observatory (CUBO) to calibrate the FE model and extend the simulations to three dimensions. Incorporating time-varying boundary conditions and operating histories into GeoUNO would allow forecasts to evolve with changing boundary conditions. Combined with sequential updating using monitoring data, this extension would support geothermal digital twins and adaptive operational control.

\section{Conclusion}\label{sec:conclusion}

GeoUNO links permeability inference to joint forecasts of pressure and temperature, enabling rapid comparison of monitoring designs for enhanced geothermal systems. In forward tests, GeoUNO achieves the lowest mean temperature and pressure RMSEs among eight models, both across the reservoir and near the operating wells.

\textcolor{black}{Across 24 synthetic reservoirs, monitoring yields larger relative gains in forecast accuracy for pressure than for temperature. Under fixed operating conditions, one year of joint monitoring captures most of the improvement in 10-year pressure forecasts obtained over four years. Adding temperature histories to local permeability measurements lowers mean temperature error but raises mean pressure error. Including pressure histories sharply reduces pressure error with little further thermal benefit.}

\textcolor{black}{Longer history and sensor locations that detect cooling region between the wells help anticipate declines in heat output. With 9 guided locations, the inclined well outperforms the vertical well and nearly matches the multiwell array in mean temperature-field RMSE. In the multiwell array, uncertainty-guided placement improves forecasts of cooling near the producer. It resolves permeability more accurately between the wells but less accurately across the reservoir as a whole.}

\section{Methods}\label{sec:method}
\subsection{Geothermal reservoir model and simulation database}\label{meth:model}
Motivated by deep geothermal district heating in New York State~\cite{reber2014transformative,beckers2025socio}, the model represents one stimulation stage of a multistage hydraulically fractured horizontal doublet. The regional geological setting is informed by Cornell University's Earth Source Heat (ESH) initiative and observations from the approximately 3-km-deep Cornell University Borehole Observatory (CUBO) in central New York~\cite{tester2023geothermal,pinilla2023preliminary,fulton2024subsurface}. The idealized reservoir comprises an $800\times800$~m section with an effective thickness of 5~m, flanked by low-permeability cap and bed layers. Reservoir depth ranges from 2.4 to 3.6~km. Regional fracture statistics inform heterogeneous equivalent-permeability fields that represent hydraulic connectivity within the hydraulically stimulated reservoir zone in the continuum thermo--hydro--mechanical (THM) model (see further details in Supplementary Sections~\ref{app:dfn} and~\ref{app:permeability}).

The section lies in the plane spanned by the \textcolor{black}{minimum initial principal stress direction, $\sigma_{\min}$, and the vertical direction, $\sigma_V$, where here, stress is counted positive in tension.} Its effective thickness provides an upscaled representation of the principal flow structures and surrounding fractured rock. Injector and producer locations correspond to intersections of \textcolor{black}{horizontal well laterals parallel to $\sigma_{\max}$ (least horizontal compression)} with this stage section, and the stage injection rate is divided by the effective thickness for the two-dimensional calculation. Additional unrestricted monitoring locations represent intersections with separate laterals parallel to the operating wells; constrained locations lie along an independent vertical or inclined monitoring borehole near the section. The dedicated vertical monitoring well at Cape Modern Geothermal Field~\cite{cape} provides a field example of borehole monitoring access.

The coupled finite-element (FE) model uses MOOSE PorousFlow to solve quasi-static momentum, energy and water-mass balances with Biot effective stress, 
\textcolor{black}{thermodynamic water properties evaluated using the International Association for the Properties of Water and Steam Industrial Formulation 1997 (IAPWS-IF97)} \cite{wagner2000iapws}, thermo-poroelastic porosity evolution and Kozeny--Carman permeability scaling~\cite{permann2020moose,wilkins2020porousflow,coussy2004}. Outer boundaries are impermeable and adiabatic. A point-source injector supplies the prescribed flow rate and temperature, while a Peaceman well model imposes scenario-specific producer bottom-hole pressure~\cite{peaceman1983}. Newton iteration with MUMPS and adaptive time stepping advances the simulation over 10 years. Constitutive relations, parameters, boundary conditions and the mesh are detailed in Supplementary Section~\ref{app:thm} (see also Supplementary Fig.~\ref{fig:thmsetup}).

Each successful realization stores cooling $\Delta T=T_{\rm init}-T$ and pressure change $\Delta p=p_w-p_{w,\rm init}$ on a $160\times128$ grid at $11$ times. The central 128 rows represent the reservoir. The database contains 95,966 simulation records across 7,814 scenarios derived from 4,936 distinct geological characterizations $(M,C)$, i.e., mean log-permeability field and spatial confidence field. Training and held-out evaluation use 88,283 permeability realizations across 7,811 scenarios, generated by the Gaussian sampling in Eq.~\eqref{eq:permeability_prior}. The model weights used in subsequent design, inference and monitoring are learned from 72,939 realizations in 6,582 scenarios. Validation, standard test and the separate extreme-pressure holdout contain 6,275, 8,621 and 448 realizations. Field accuracy is evaluated on all 618 standard-test scenarios. Distribution comparisons use 532 scenarios with at least 4 realizations.

Data are split by initial characterization, with all scenarios sharing the same $(M,C)$ pair assigned together to training, validation or a held-out split. Storage times are listed in Supplementary Section~\ref{app:data_split}.

\subsection{Probabilistic permeability representation}\label{meth:prior}
The pair $(M,C)$ summarizes pre-production reservoir geological characterization, with $M$ denoting the mean log-permeability field and $C\in[0,1]$ expressing spatial confidence in this estimate. Information from completion tests~\cite{hole2008completion}, borehole logs and stimulation monitoring is represented through prescribed synthetic fields (see Supplementary Section~\ref{app:permeability}). Supplementary Fig.~\ref{fig:mconstruction} illustrates the construction of $M$. Bold symbols denote finite-dimensional tensors (including vectors and matrices), whereas scalar-valued spatial functions are written in ordinary italics. With $m=\log_{10}k$ and permeability $k$ in m$^2$, log-permeability realizations are first generated on a sampling grid, using $M$ and $C$ evaluated at the same grid points:
\begin{equation}
\mv_{\rm s}=\textcolor{black}{\bm M}+\bm D_S\bm L_{\rm corr}\bm\eta,\qquad
\bm L_{\rm corr}\bm L_{\rm corr}^{\mathsf T}=\bm R_\ell,\qquad
\bm\eta\sim\Ndist(\bm0,\bm I),
\label{eq:permeability_prior}
\end{equation}
\textcolor{black}{Here, $\bm M$ contains the values of $M$ on the sampling grid, $\mv_{\rm s}$ is a realization of the log-permeability field on that grid, and $\bm\eta$ is a vector of independent standard normal random variables. The symbols $\bm I$ and $\mathsf T$ denote the identity matrix and matrix transpose, respectively. The matrix $\bm L_{\rm corr}$ is the Cholesky factor of the squared-exponential correlation matrix $\bm R_\ell$, whose entries are $[\bm R_\ell]_{ij}=\exp[-\|\bm r_i-\bm r_j\|^2/(2\ell^2)]$, where $\bm r_i$ and $\bm r_j$ are sampling-grid coordinates and $\ell=120~\mathrm{m}$ is the correlation length scale. The points $\bm r_i$ form a $64\times64$ grid over the $800\times800$~m section, with 12.7~m between adjacent points.}

The diagonal matrix $\bm D_S$ scales the local perturbations using standard deviations $S=S_{\min}+(1-C)(S_{\max}-S_{\min})$. The lower bound is $S_{\min}=0.05$~dec, and the scenario-specific upper bound $S_{\max}\in[0.15,0.5]$~dec is held fixed across realizations within each scenario. One dec denotes one base-ten logarithmic unit. In this synthetic characterization model, $S_{\min}$ represents residual measurement and model uncertainty, while $S_{\max}$ reflects variation in overall characterization quality. Higher confidence therefore produces smaller deviations from $M$, while lower confidence allows greater variability.

The perturbation $\bm D_S\bm L_{\rm corr}\bm\eta$ in Eq.~\eqref{eq:permeability_prior} is then interpolated to the grid on which permeability is specified for the FE model and added to $M$ evaluated on that grid. The resulting log-permeability field is converted to permeability and clipped to the prescribed simulation bounds (Supplementary Section~\ref{app:permeability}).

Let $\bm v=(\bm w,q,T_{\rm inj},p_{\rm bhp},d)$ collect the producer location $\bm w$, injection rate $q$, injection temperature $T_{\rm inj}$, absolute producer bottom-hole pressure $p_{\rm bhp}$ and reservoir depth $d$, with forecast time $t$ supplied separately.
\textcolor{black}{Each stored realization $\mv^{(k)}\in\mathbb R^{16384}$ on the $128\times128$ reservoir grid maps to a predicted response $\hat{\bm u}^{(k)}=(\widehat{\Delta T}^{(k)},\widehat{\Delta p}^{(k)})=\mathcal{G}_\theta(\mv^{(k)};\bm v,t)$. Hats denote predictions of cooling, $\Delta T=T_{\rm init}-T$, and pressure change, $\Delta p=p_w-p_{w,\rm init}$.}
For fixed scenario conditions $\bm v$ and time $t$, the distribution of responses predicted by GeoUNO $\mathcal{G}_\theta$ is the pushforward of the empirical distribution of realized log-permeability fields:
\begin{equation}
\hat{\mathbb P}_{\textcolor{black}{\hat{\bm u}}\mid \bm v,t}
=
\bigl(\mathcal{G}_\theta(\,\cdot\,;\bm v,t)\bigr)_{\#}
\hat{\mathbb P}_{\mv}.
\label{eq:operator}
\end{equation}
Here $\theta$ denotes the trained network parameters. The symbol $\#$ denotes the pushforward, and $\hat{\mathbb P}_{\mv}$ denotes the empirical distribution of the log-permeability realizations.

\subsection{GeoUNO architecture and training}\label{meth:network}
\textcolor{black}{We develop the Geothermal Uncertainty Neural Operator (GeoUNO) to jointly predict reservoir temperature and pressure from reservoir permeability, well configuration and operating conditions. The operator $\mathcal G_\theta$ takes a 6-component spatial field $\bm X=(m,\chi_{\rm res},x,y,d_{\rm pro},d_{\rm inj})\in\mathbb R^{6\times160\times128}$ and a scalar vector $\bm s=(q,T_{\rm inj},p_{\rm bhp},\log_{10}t,d)\in\mathbb R^{5}$ as inputs. Here $\bm r=(x,y)$ denotes spatial coordinates, $\chi_{\rm res}$ is the reservoir indicator function, and $d_{\rm inj}$ and $d_{\rm pro}$ are the distance functions to the injector and producer, respectively.}

The shared encoder and attention layers extract features \textcolor{black}{$\bm H\in\mathbb R^{192\times20\times16}$} of permeability, well geometry and the scalar inputs. Field-specific decoders produce feature arrays $\bm H_\ell\in\mathbb R^{32\times160\times128}$, with 32 channels for each field. \textcolor{black}{Each feature map is projected onto the POD basis, followed by a learnable mode-dependent linear transformation across the 32 channels to obtain the expansion coefficients.} Following the POD-DeepONet coefficient--basis representation~\cite{lu2022fair}, each field uses 512 fixed POD basis functions constructed from training responses. \textcolor{black}{The coefficients are}
{\color{black}
\begin{equation}
a_{\ell r}=\beta_{\ell r}+\sum_{k=1}^{32}W_{\ell rk}
\langle H_{\ell k}-\bar H_{\ell k},\psi_{\ell r}\rangle.
\label{eq:pod_coefficients}
\end{equation}
}
\textcolor{black}{Here $H_{\ell k}(\xv)$ is the scalar value of channel $k$ at position $\xv$, and $\bar H_{\ell k}\in\mathbb R$ is its spatial mean, for field $\ell\in\{T,p\}$; $a_{\ell r}$ is the scalar coefficient of POD basis function $\psi_{\ell r}$ ($r=1,\ldots,512$). The grid samples of $H_{\ell k}$ and $\psi_{\ell r}$ form the arrays $\bm H_{\ell k},\bm\psi_{\ell r}\in\mathbb R^{160\times128}$. For each input realization and forecast time, the inner products form a $512\times32$ array. The trainable parameters are the weight matrix $\bm W_\ell=(W_{\ell rk})\in\mathbb R^{512\times32}$ and bias vector $\bm\beta_\ell=(\beta_{\ell r})\in\mathbb R^{512}$; the resulting coefficient vector is $\bm a_\ell=(a_{\ell r})\in\mathbb R^{512}$.} At position $\bm r$ and time $t$, cooling and pressure change are predicted as
\begin{equation}
\begin{aligned}
\hat u_\ell(\xv,t;\mv,\bm v)
&=b_\ell(\mv,\bm v,t)+s_\ell\left[\mu_\ell(\xv)+\sum_{r=1}^{512}a_{\ell r}(\mv,\bm v,t)\psi_{\ell r}(\xv)\right],
\qquad \ell\in\{T,p\}.
\end{aligned}
\label{eq:field_reconstruction}
\end{equation}
Here $\xv\in\mathbb R^2$ is a spatial coordinate in the computational domain, $\mv$ is the realized log-permeability vector on the reservoir grid, and $\hat u_T=\widehat{\Delta T}$ and $\hat u_p=\widehat{\Delta p}$ are predicted cooling in K and pressure change in MPa. The dimensionless coefficient $a_{\ell r}$ weights basis function $\psi_{\ell r}$, with $r=1,\ldots,512$ indexing the POD basis functions for field $\ell$. The dimensionless mean shape $\mu_\ell$ is computed from training responses. The mean shape and basis functions are centered on the full $160\times128$ reference grid, so $b_\ell$ represents the predicted mean over that grid in physical units. The fixed scale $s_\ell$ restores those units; $s_T$ is the training cooling standard deviation and $s_p$ the standard deviation of spatially centered training pressure fields.

The coefficients $a_{\ell r}$ and means $b_\ell$ in Eq.~\eqref{eq:field_reconstruction} depend on permeability, scenario conditions and time, while $\mu_\ell$ and $\psi_{\ell r}$ depend on spatial coordinates. The POD basis functions are extended to other query coordinates by bilinear interpolation. Supplementary Sections~\ref{app:architecture} and~\ref{app:pod_basis} detail the coefficient and basis-function paths, their normalization and POD construction; Supplementary Fig.~\ref{fig:arch} visualizes the full architecture.

The objective function combines standardized paired RMSE terms for temperature, reservoir-mean pressure, centered pressure and cap/bed responses with empirical squared maximum mean discrepancy (MMD)~\cite{gretton2012mmd}. \textcolor{black}{For a fixed scenario and forecast time $t$, the same $N$ log-permeability realizations $\{\mv^{(i)}\}_{i=1}^{N}$ generated using Eq.~\eqref{eq:permeability_prior} yield paired FE fields $(u_{Ti},u_{pi})$ and GeoUNO predictions $(\hat u_{Ti},\hat u_{pi})=\mathcal G_\theta(\mv^{(i)};\bm v,t)$. For MMD, the normalized response vectors $\tilde{\bm u}_i,\widehat{\tilde{\bm u}}_i\in\mathbb R^{2n_R}$ concatenate the corresponding cooling values divided by $s_T$ and pressure-change values divided by $s_{p,\mathrm{mean}}$, evaluated at the same $n_R$ reservoir grid points. Here $s_{p,\mathrm{mean}}$ is the training pressure-field standard deviation.} 

\textcolor{black}{The ensembles $\mathcal U=\{\tilde{\bm u}_i\}_{i=1}^{N}$ and $\hat{\mathcal U}=\{\widehat{\tilde{\bm u}}_i\}_{i=1}^{N}$ define empirical response distributions with equal weight $1/N$ for each realization. These two distributions are pushforwards of the same empirical input distribution $\hat{\mathbb P}_{\mv}$ in Eq.~\eqref{eq:operator} through the deterministic FE and GeoUNO maps followed by the same response normalization, respectively.} The training objective is
\begin{equation}
\mathcal L=\mathcal L_T+\mathcal L_{p,\mathrm{mean}}
+\mathcal L_{p,\mathrm{shape}}+0.1\mathcal L_{\mathrm{cap/bed}}
+\textcolor{black}{\lambda\,\mathcal L_{\mathrm{MMD}}},
\label{eq:training_loss}
\end{equation}
with $\lambda=0.2$. The paired terms constrain temperature, overall reservoir pressure, spatial pressure variations and cap/bed layer responses; MMD additionally constrains the joint temperature--pressure distribution. \textcolor{black}{The objective is evaluated separately for each scenario and forecast time, then averaged equally across the scenarios in each training batch.}

\textcolor{black}{Let $e_{\ell i}=\hat u_{\ell i}-u_{\ell i}$, $\Omega_R$ be the reservoir cells, and $\Omega_O$ the cap and bed cells. Write $\bar e_{pi}=\langle e_{pi}\rangle_{\Omega_R}$. Here $\langle\cdot\rangle_\Omega$ denotes a domain average over the grid cells in $\Omega$, and $\langle\cdot\rangle_i$ an ensemble average over the $N$ realizations; combined subscripts indicate both. With the fixed training scales defined above, the paired terms for one scenario and time are}
{\color{black}
\begin{equation}
\begin{alignedat}{2}
\mathcal L_T&=\left\langle\frac{e_{Ti}^{2}}{s_T^{2}}\right\rangle_{i,\Omega_R}^{1/2},
&\quad \mathcal L_{p,\mathrm{mean}}&=\left\langle\frac{\bar e_{pi}^{2}}{s_{p,\mathrm{mean}}^{2}}\right\rangle_i^{1/2},\\[1ex]
\mathcal L_{p,\mathrm{shape}}&=\left\langle\frac{(e_{pi}-\bar e_{pi})^{2}}{s_p^{2}}\right\rangle_{i,\Omega_R}^{1/2},
&\quad \mathcal L_{\mathrm{cap/bed}}&=\left[\tfrac12\left\langle\frac{e_{Ti}^{2}}{s_T^{2}}+\frac{e_{pi}^{2}}{s_{p,\mathrm{mean}}^{2}}\right\rangle_{i,\Omega_O}\right]^{1/2}.
\end{alignedat}
\label{eq:paired_training_terms}
\end{equation}
}

\textcolor{black}{The empirical squared MMD of the 2 response ensembles is}
{\color{black}
\begin{equation}
\mathcal L_{\mathrm{MMD}}=\operatorname{MMD}^{2}(\hat{\mathcal U},\mathcal U)
=\frac{1}{N^2}\sum_{i,j=1}^{N}
\left[\kappa(\widehat{\tilde{\bm u}}_i,\widehat{\tilde{\bm u}}_j)+\kappa(\tilde{\bm u}_i,\tilde{\bm u}_j)-2\kappa(\widehat{\tilde{\bm u}}_i,\tilde{\bm u}_j)\right].
\label{eq:mmd}
\end{equation}
}
\textcolor{black}{The Gaussian kernel $\kappa$ and its bandwidth are defined in Supplementary Section~\ref{app:architecture}.}

GeoUNO is trained with AdamW~\cite{loshchilov2019decoupled} for 198 epochs under the schedule specified in Supplementary Section~\ref{app:baselines}. Models are selected by validation error and evaluated at all 11 stored times. Three independent initializations provide the reported means and sample standard deviations; field visualizations, design, inference and monitoring use one fixed run. Supplementary Table~\ref{tab:training_epochs} reports the individual GeoUNO results.

For the architecture comparison in Table~\ref{tab:uniform_training_runs}, we train GeoUNO and 7 baselines (DeepONet, POD-DeepONet, MIONet, MIONet-FNN, FNO, U-FNO and U-Net) for 198 epochs under a common training protocol, with 3 independent initializations per model. GeoUNO and POD-DeepONet share 512 fixed POD basis functions per field, with coefficients obtained by mode-specific aggregation of spatial features and a convolutional branch, respectively. \textcolor{black}{DeepONet learns 512 spatial basis functions through a coordinate trunk and combines them with field-specific coefficients from a convolutional branch.} MIONet and MIONet-FNN use learned 512-dimensional branch and trunk features, combined by a dot product or a pointwise fully connected network, respectively. FNO uses Fourier layers, U-FNO augments them with U-Net paths, and U-Net uses a convolutional encoder--decoder. All models use the same training data, paired RMSE and MMD objective, and training budget. Parameter counts differ and are reported in Supplementary Table~\ref{tab:uniform_training_horizons}. All comparisons use the same test scenarios and forecast times, with identical scenario--time averaging. Baseline implementations and optimization details are given in Supplementary Section~\ref{app:baselines}. Forecast evaluation metrics are defined in Supplementary Section~\ref{app:forecast_metrics}.

\subsection{Bayesian formulation of reservoir history matching}\label{meth:inference}

History matching aims to infer the spatial distribution of reservoir permeability from observed temperature, pressure, and local permeability data. Directly inferring permeability at every reservoir grid cell leads to a high-dimensional inverse problem. \textcolor{black}{To reduce the number of unknown parameters, we represent the log-permeability field on the $128\times128$ reservoir grid using a Gaussian latent vector $\zv\in\mathbb R^{4096}$ associated with a coarser $64\times64$ grid~\cite{wu2021thermal}.}

We represent the prior log-permeability field as $\mv(\zv)=\textcolor{black}{\bm M_0}+\mathcal I\bm L_*\zv$,
\textcolor{black}{where $\zv\sim\Ndist(\bm0,\bm I)$ has independent standard normal coordinates, $\bm L_*\in\mathbb R^{4096\times4096}$ introduces spatial correlations, and $\mathcal I\in\mathbb R^{16384\times4096}$ interpolates onto the reservoir grid. The column vectors $\mv,\bm M_0\in\mathbb R^{16384}$ collect the grid values of the log-permeability field and its reservoir-specific prior mean, respectively (see Supplementary Section~\ref{app:prior_likelihood}).}

Local log-permeability measurements are incorporated using the linear Gaussian formulation~\cite{murphy2012machine,rasmussen2006,stuart2010inverse}. Let $\bm x=\zv$ denote the latent coordinates and $\bm y=\dv_k$ the local log-permeability measurements. The prior and likelihood distributions are
\begin{equation}
\begin{aligned}
p(\bm x)
&=\mathcal N(\bm x\mid\bm\mu_x,\bm\Sigma_x),\\
p(\bm y\mid\bm x)
&=\mathcal N(\bm y\mid\bm A\bm x+\bm b,\bm\Sigma_y),
\end{aligned}
\end{equation}
where $\bm\mu_x=\bm0$, $\bm\Sigma_x=\bm I$,
$\bm A=\bm A_k\mathcal I\bm L_*$,
$\bm b=\bm A_k\textcolor{black}{\bm M_0}$, and
$\bm\Sigma_y=\sigma_k^2\bm I$.
Here $\bm A_k$ averages the log-permeability field within each measurement block, and $\sigma_k=0.1$~dec is the predefined measurement-error standard deviation. For $n_k$ local measurements, $\bm A_k\in\mathbb R^{n_k\times16384}$, $\bm A\in\mathbb R^{n_k\times4096}$, $\bm y,\bm b\in\mathbb R^{n_k}$, and $\bm\Sigma_y\in\mathbb R^{n_k\times n_k}$.

The conditional distribution of the latent coordinates is given by~\cite{murphy2012machine}
\begin{equation}
\begin{aligned}
p(\bm x\mid\bm y)
&=\mathcal N(\bm x\mid\bm\mu_{x\mid y},
                         \bm\Sigma_{x\mid y}),\\
\bm\Sigma_{x\mid y}^{-1}
&=\bm\Sigma_x^{-1}
+\bm A^{\mathsf T}\bm\Sigma_y^{-1}\bm A,\\
\bm\mu_{x\mid y}
&=\bm\Sigma_{x\mid y}
\left[
\bm A^{\mathsf T}\bm\Sigma_y^{-1}(\bm y-\bm b)
+\bm\Sigma_x^{-1}\bm\mu_x
\right].
\end{aligned}
\label{eq:conditioning}
\end{equation}
\textcolor{black}{For subsequent inference, we denote the conditioned latent coordinates by $\tilde{\bm x}\sim\mathcal N(\bm\mu_{x\mid y},\bm\Sigma_{x\mid y})$ and reparameterize them as}
$\tilde{\bm x}=\bm\mu_{x\mid y}+\bm S_k\bm\xi_0$,
\textcolor{black}{where $\bm\xi_0=(\xi_{0,1},\ldots,\xi_{0,4096})^{\mathsf T}\in\mathbb R^{4096}$ follows $\mathcal N(\bm0,\bm I)$ under the conditioned prior, before incorporating the temperature and pressure histories. The subscript $k$ marks quantities tied to the local log-permeability measurements, either describing the measurements ($\dv_k$, $n_k$, $\bm A_k$, $\sigma_k$) or resulting from conditioning on them ($\bm S_k$, $\bm\mu_k$, $\bm B_k$). The matrix $\bm S_k\in\mathbb R^{4096\times4096}$ satisfies $\bm S_k\bm S_k^{\mathsf T}=\bm\Sigma_{x\mid y}$.}
Under the conditioned prior, the log-permeability field is $\mv=\textcolor{black}{\bm\mu_k}+\bm B_k\bm\xi_0$, with
$\textcolor{black}{\bm\mu_k}=\textcolor{black}{\bm M_0}+\mathcal I\bm L_*\bm\mu_{x\mid y}$
and $\bm B_k=\mathcal I\bm L_*\bm S_k$.
In the absence of local log-permeability measurements, we set
$\bm\mu_{x\mid y}=\bm0$ and $\bm S_k=\bm I$ and identify
$\tilde{\bm x}=\bm x=\bm\xi_0$.

\textcolor{black}{The conditional mean $\bm\mu_k\in\mathbb R^{16384}$ and the mapping $\bm B_k\in\mathbb R^{16384\times4096}$ remain fixed during subsequent inference. We condition the distribution of $\bm\xi_0$ on the observed temperature and pressure histories and denote the latent coordinates under the resulting posterior by $\bm\xi$. The corresponding log-permeability field is $\mv=\bm\mu_k+\bm B_k\bm\xi$. MAP yields a point estimate of $\bm\xi$ by maximizing its posterior density, whereas ES-MDA approximates this posterior with an ensemble and NUTS draws samples from it.}

Let $\dv\in\mathbb R^{n_d}$ collect the $n_d$ dynamic temperature and pressure observations, and let $\bm g:\mathbb R^{4096}\to\mathbb R^{n_d}$ map the latent coordinates to the corresponding GeoUNO predictions at the observation locations and times. The fixed error covariance matrix $\bm R\in\mathbb R^{n_d\times n_d}$ accounts for observation uncertainty and surrogate approximation error. The resulting posterior is~\cite{stuart2010inverse,Evensen2022DataAF}
\begin{equation}
\begin{aligned}
\pi(\bm\xi\mid\dv)&\propto\exp[-\mathcal J(\bm\xi)],\\
\mathcal J(\bm\xi)&=\tfrac12\|\bm\xi\|^2+
\tfrac12[\bm g(\bm\xi)-\dv]^{\mathsf T}\bm R^{-1}[\bm g(\bm\xi)-\dv].
\end{aligned}
\label{eq:posterior}
\end{equation}
Here $\pi$ is the posterior density and $\mathcal J$ its negative log up to a constant. The first term is the standard-normal conditional prior penalty; the second weights dynamic observation mismatch by $\boldsymbol R^{-1}$. The prescribed measurement-error standard deviations for temperature and pressure are 0.5~K and 0.25~MPa, respectively. Surrogate covariance is estimated using 4 permeability realizations from each of 30 validation scenarios at every stored time. Temperature uses diagonal covariance; pressure adds a rank-one spatially shared component to local diagonal variation. Observation times are treated as independent. Shared readings have identical noise across layouts. Supplementary Section~\ref{app:prior_likelihood} details prior fitting and observation covariance.

Maximum a posteriori (MAP) estimation minimizes $\mathcal J$ in Eq.~\eqref{eq:posterior} with automatic-differentiation gradients and SciPy L-BFGS-B~\cite{byrd1995limited,virtanen2020scipy}. The three starting points are the origin and 2 independent realizations of $\bm\xi_0$. We retain the solution with the lowest objective. Each start permits 1,000 iterations, gradient tolerance $10^{-4}$ and relative objective tolerance $10^{-10}$. MAP is evaluated through its point-estimate reconstruction and forecasts.

\textcolor{black}{For the ensemble smoother with multiple data assimilation (ES-MDA), we draw $N_e=256$ independent realizations of $\bm\xi_0\sim\Ndist(\bm0,\bm I)$ to form the initial ensemble $\{\bm\xi_j^1\}_{j=1}^{N_e}$. At update step $\ell$, each member $\bm\xi_j^\ell\in\mathbb R^{4096}$ corresponds to the log-permeability field $\mv_j^\ell=\bm\mu_k+\bm B_k\bm\xi_j^\ell$ and is updated as~\cite{emerick2013}}
{\color{black}
\begin{equation}
\begin{aligned}
\bm\xi_j^{\ell+1}&=\bm\xi_j^\ell+\bm C_{\xi g}^{\ell}
 (\bm C_{gg}^{\ell}+\alpha_\ell\bm R)^{-1}
 [\dv+\boldsymbol\epsilon_j^\ell-\bm g(\bm\xi_j^\ell)],\\
\boldsymbol\epsilon_j^\ell&\sim\Ndist(\bm0,\alpha_\ell\bm R),\qquad
\sum_{\ell=1}^{N_a}\alpha_\ell^{-1}=1.
\end{aligned}
\label{eq:esmda}
\end{equation}
}
\textcolor{black}{Here $\ell=1,\ldots,N_a$ indexes the $N_a$ update steps. The matrix $\bm C_{\xi g}^{\ell}\in\mathbb R^{4096\times n_d}$ is the sample cross-covariance between the latent vectors $\bm\xi_j^\ell$ and their predicted observation vectors $\bm g(\bm\xi_j^\ell)\in\mathbb R^{n_d}$ across ensemble members, and $\bm C_{gg}^{\ell}\in\mathbb R^{n_d\times n_d}$ is the sample covariance of these predicted vectors. Both use deviations from the current ensemble means, with normalization $1/(N_e-1)$.}
\textcolor{black}{The vector $\dv$ contains the observed temperature and pressure data, and $\bm R$ is the combined measurement and surrogate-error covariance defined above. The Gaussian perturbations $\boldsymbol\epsilon_j^\ell\in\mathbb R^{n_d}$ are drawn independently across ensemble members and updates. The factors $\alpha_\ell>0$ inflate this covariance. We use $N_a=8$ updates with $\alpha_\ell=8$ at every step. The final ensemble $\{\bm\xi_j^{N_a+1}\}_{j=1}^{N_e}$ approximates the posterior distribution of $\bm\xi$ in Eq.~\eqref{eq:posterior}. ES-MDA is implemented using \texttt{iterative\_ensemble\_smoother} 1.1.0 from Equinor~\cite{equinor2026ies}.}

The no-U-turn sampler (NUTS) samples the same posterior using Pyro 1.9.1, with 4 chains per reservoir, 512 warm-up steps and 1,024 retained draws per chain~\cite{hoffman2014nuts,bingham2019pyro}. Forecasts use 256 draws balanced across chains. All 3 methods use the same 24 reservoirs.

\subsection{Monitoring design and observation protocols}\label{meth:monitoring}
Monitoring design minimizes the remaining variance of 10-year producer cooling and injector pressure, using goal-oriented A-optimal design~\cite{attia2018goal}. For a selected location set $\mathcal X$, the objective is
\begin{equation}
\mathcal J_{\rm des}(\mathcal X)=\frac{1}{2N_{\rm val}}
\sum_{r=1}^{N_{\rm val}}\sum_{\ell=1}^{2}
\frac{V_{r,\ell}(\mathcal X)}{V^{\rm prior}_{r,\ell}}.
\label{eq:monitoring_design}
\end{equation}
Here $N_{\rm val}=4$ is the number of validation reservoirs; $\ell=1,2$ denote cooling and pressure change. The conditional forecast variance for reservoir $r$ is $V_{r,\ell}$ and its prior value is $V^{\rm prior}_{r,\ell}$. The variances of producer cooling and injector pressure change are normalized by their respective prior variances. The objective gives equal weight to the normalized cooling variance and the normalized pressure variance. Starting with both operating wells, each greedy step adds the candidate that most reduces $\mathcal J_{\rm des}$ in Eq.~\eqref{eq:monitoring_design}. Covariances use 64 prior permeability realizations for each of 4 validation reservoirs and a linear-Gaussian approximation. The candidate sets contain 385 locations for Unrestricted multiwell access, 99 for Vertical monitoring well access and 99 for Inclined monitoring well access. The selected locations form the guided designs shown in Fig.~\ref{fig:monitoring}.

The monitoring comparisons examine the value of adding observation locations and whether uncertainty-guided placement improves forecasts beyond geometric coverage alone. Validation responses are used to construct nested arrays with 2, 3, 5, 7, 9, 13, 17, 25 and 33 locations, retaining existing locations as the array expands. Additional counts of 4, 6 and 8 are evaluated for Unrestricted multiwell access to resolve the effects of individual additions within sparse arrays. Within each geometry, guided designs are compared with space-filling arrays constructed by farthest-point sampling at matched location counts, with both strategies starting from the injector and producer. Near-producer temperature RMSE and block-response P5--P95 width assess local accuracy and response uncertainty, with field RMSE reported separately (Supplementary Table~\ref{tab:monitoring_paired}).

Temperature could be monitored along wells using distributed fiber-optic sensing~\cite{read2013fractured,bense2016downhole}, and pressure with transducers connected to isolated borehole intervals. Local permeability could be estimated from hydraulic tests, including slug, injection or withdrawal tests in isolated intervals~\cite{shapiro2007bat3,winston2007bat3}. In the synthetic experiments, observations are represented by averages over 6-m blocks around the monitoring locations.

To assess the effect of monitoring duration, we use temperature and pressure histories from the same $17$ locations (Fig.~\ref{fig:inversion}) ending at 1.02, 2.52 and 4.02 years. The 3 windows contain 5, 6 and 7 readings per variable at each location, giving 170, 204 and 238 dynamic observations, respectively. All 3 windows use the same $17$ static permeability measurements and the same initial latent ensemble for each reservoir. ES-MDA uses 256 ensemble members and 8 updates throughout. Forecasts for all 24 reservoirs are evaluated at 10.01 years (Fig.~\ref{fig:inversion}g,h; Supplementary Table~\ref{tab:monitoring_horizon}).

\subsection{Posterior prediction and computational cost}\label{meth:prediction}
To test whether history matching improves predictions beyond the observation window, GeoUNO forecasts temperature and pressure for each posterior permeability realization. At 10 years, ensemble-mean or MAP forecasts are compared with FE fields generated from the true permeability using field and near-well RMSE (Table~\ref{tab:hm_networks}). P5--P95 intervals of block-averaged responses quantify forecast uncertainty for ES-MDA and NUTS (Supplementary Table~\ref{tab:inverse_well_scores}). Both tables report mean $\pm$ sample standard deviation across equally weighted reservoirs.

Rapid forward prediction reduces the computational cost of comparing engineering designs under permeability uncertainty and of inferring reservoir permeability from temperature and pressure observations. To quantify the computational savings provided by GeoUNO, forward timings are compared with FE simulations for the same 108 permeability realizations, one per held-out scenario. Each GeoUNO evaluation returns both fields at $11$ stored times. GeoUNO timings are averaged over 5 repetitions per realization and include input preparation and CPU--GPU transfers (Supplementary Table~\ref{tab:forward_speed}).

Inference timings account for the full history-matching procedure, including all MAP starts, ES-MDA updates and NUTS warm-up and sampling, but excluding loading and subsequent forecasts. NUTS time is summed over 4 chains. Hardware and timing details are given in Supplementary Table~\ref{tab:inference_cost}.


\backmatter

\bmhead{Supplementary information}
Supplementary Information contains physical and observation models, computational details, extended results and diagnostics.

\bmhead{Acknowledgements}
This work was supported by the National Science Foundation (NSF) through the R2I2 project ``Enhancing Northeast climate resilience through innovations for deep geothermal heat direct use'' (RISE award no.~2517787; lead PI: C.~Arson), and by the Cornell Atkinson Center for Sustainability through the Academic Venture Fund project ``AI-aided drilling for deep geothermal development: Cornell site case study'' (lead PI: C.~Arson; co-PI: Y.~Yang). J.~Botvinick-Greenhouse was partially supported by the Institute for Foundations of Data Science at Yale University.

Computational resources were provided through ACCESS Discover allocation EES260150 for ``Learned Uncertainty-Propagation and World Models for Enhanced Geothermal Reservoirs'' (student lead: Y.~Liu; advisor: C.~Arson). We also gratefully acknowledge use of the research computing resources of the Empire AI Consortium, Inc \cite{Bloom2025EmpireAI}, with support from Empire State Development of the State of New York, the Simons Foundation, and the Secunda Family Foundation . The authors gratefully acknowledge the Fractory team (ITASCA Consultants SAS, CNRS, and the University of Rennes) for developing and making the DFN.lab software~\cite{legoc2019dfnlab} available for this study. The authors acknowledge the MOOSE development team at Idaho National Laboratory for developing and maintaining the open-source multiphysics simulation framework used in this study.

\bmhead{Author contributions}
Y.L.: Conceptualization, Methodology, Software, Investigation, Data curation, Formal analysis, Validation, Visualization, Writing -- original draft, Writing -- review \& editing. J.B.-G.: Conceptualization, Methodology, Investigation, Writing -- review \& editing. Y.Y. and C.A.: Conceptualization, Methodology, Funding acquisition, Resources, Supervision, \mbox{Writing -- review \& editing}.

\bmhead{Competing interests}
The authors declare no competing interests.

\bmhead{Data availability}
The simulation dataset (95,966 successful FE records) and source data underlying the figures and tables will be made publicly available through Zenodo upon publication. The checkpoint used for application experiments, inversion datasets, NUTS chains and experiment protocols are available with the code (see Code availability). The U-FNO CO$_2$-storage benchmark data~\cite{wen2022u} are obtained through the upstream README (\url{https://github.com/gegewen/ufno/blob/8315fd7b5bd75282b7efe42ee6b8de86543d13cc/README.md}); the original inputs and reference fields retain the provider's terms.

\bmhead{Code availability}
The GeoUNO code and the model checkpoint used in the application experiments are publicly available at \url{https://github.com/Yulongggggg/AVF_geothermal}. The repository includes finite-element reference fields for model evaluation, implementations of the operator, inference, monitoring design, and training procedures, commands for reproducing the inversion and monitoring experiments and regenerating the comparison tables, experiment configurations, and Source Data. The original GeoUNO code is distributed under the MIT License, and third-party components retain their respective licenses. A versioned release will be archived on Zenodo upon publication.

\bmhead{Use of large language models}
Claude Opus 5.5 (Anthropic) and GPT 6 Astra (OpenAI) assisted with discussions, code development, literature search (in a manner similar to Google Scholar). The authors verified all content and take full responsibility for this article.

\clearpage
\begin{appendices}
\setcounter{figure}{0}\setcounter{table}{0}\setcounter{equation}{0}
\renewcommand{\theHfigure}{S\arabic{figure}}
\renewcommand{\theHtable}{S\arabic{table}}
\renewcommand{\theHequation}{S\arabic{equation}}
\renewcommand{\thefigure}{\arabic{figure}}
\renewcommand{\thetable}{\arabic{table}}
\renewcommand{\theequation}{S\arabic{equation}}
\renewcommand{\figurename}{Supplementary Fig.}
\renewcommand{\tablename}{Supplementary Table}
\section*{Supplementary Information}
\setcounter{subsection}{0}
\renewcommand{\thesubsection}{S\arabic{subsection}}
\renewcommand{\theHsubsection}{supp.\arabic{subsection}}

\subsection{Fracture statistics used to construct permeability}\label{app:dfn}

To represent the natural fractures in the rock mass expected at approximately $3$~km depth in central New York State, including the crystalline basement and the overlying Potsdam formation targeted by ESH, we generate 20 stochastic DFN realizations in an $800\times800\times800$~m domain, each containing ${\sim}8\times10^4$ oriented penny-shaped fractures (see Supplementary Fig.~\ref{fig:dfn}). The following distributions define the synthetic geological ensemble used here.
\textbf{Size.} We prescribe a truncated power law for fracture diameters, $n(l)=A_l\,l^{-a}$, where $l$ is the fracture diameter and $A_l$ a normalization constant, with $a\approx0.9$ and $l\in[2,25]$~m. Multi-scale observations in Potsdam quartz arenite motivate the inclusion of a range of fracture sizes~\cite{forstner2026}, with the upper cutoff prescribed at 25~m.
\textbf{Orientation.} Four dominant subvertical fracture families were identified in sandstone sidewall cores from the Galway Formation and Potsdam Group~\cite{fulcher2026improving}: F1 $=$ NW--SE (mean strike $138.8^\circ$), F2 $=$ NE--SW ($29.4^\circ$), F3 $=$ N--S ($183.1^\circ$), and F4 $=$ broadly WSW--ENE, with reported mean strikes ranging from ${\sim}257^\circ$ (SEM-CL) to $275^\circ$ (MXCT); we adopt $275^\circ$ as the mean. A fifth, locally observed subhorizontal family F0 is included to represent bedding-parallel and low-dip fractures. Poles about each family mean are dispersed by a Fisher distribution, with concentration $K=10$ for all families~\cite{reeves2008transport,wellman2009effects}.
\textbf{Position.} Fracture centers follow a spatially correlated fractal point process~\cite{akara2021impact,darcel2003connectivity} with prescribed correlation dimension $D_c=2.8$ (weak clustering, near-uniform 3D).
Each 3D network is sliced by $100$ parallel planes normal to \textcolor{black}{the direction of least compression $\sigma_{\max}$} (azimuth ${\sim}146^\circ$ near the CUBO basement, so slices lie in the \textcolor{black}{$\sigma_{\min}$--$\sigma_V$ plane~\cite{pinilla2023preliminary}), yielding $20\times100=\nTraceMaps$ trace maps $F(\xv)$.}

\subsection{Mean permeability and spatial confidence}\label{app:permeability}

\subsubsection{The mean permeability field from fracture geometry} 
The mean log-permeability field $M(\xv)$ is constructed from the fracture-trace map and a separately sampled stimulated region. Fracture geometry sets the spatial pattern of permeability heterogeneity, while the sampled region determines the shape and extent of stimulation. Together, these inputs represent the hydraulic effect of stimulation through a continuous permeability field~\cite{oda1985,vogt2012estimating,zhou2021thermo}. Permeability is treated as an effective hydraulic property averaged over the 5-m thickness of the modeled stage. The spatial scales, weights and permeability bounds used to construct the field are prescribed for the synthetic ensemble.

\begin{figure}[!htbp]
\centering
\includegraphics[width=0.97\textwidth]{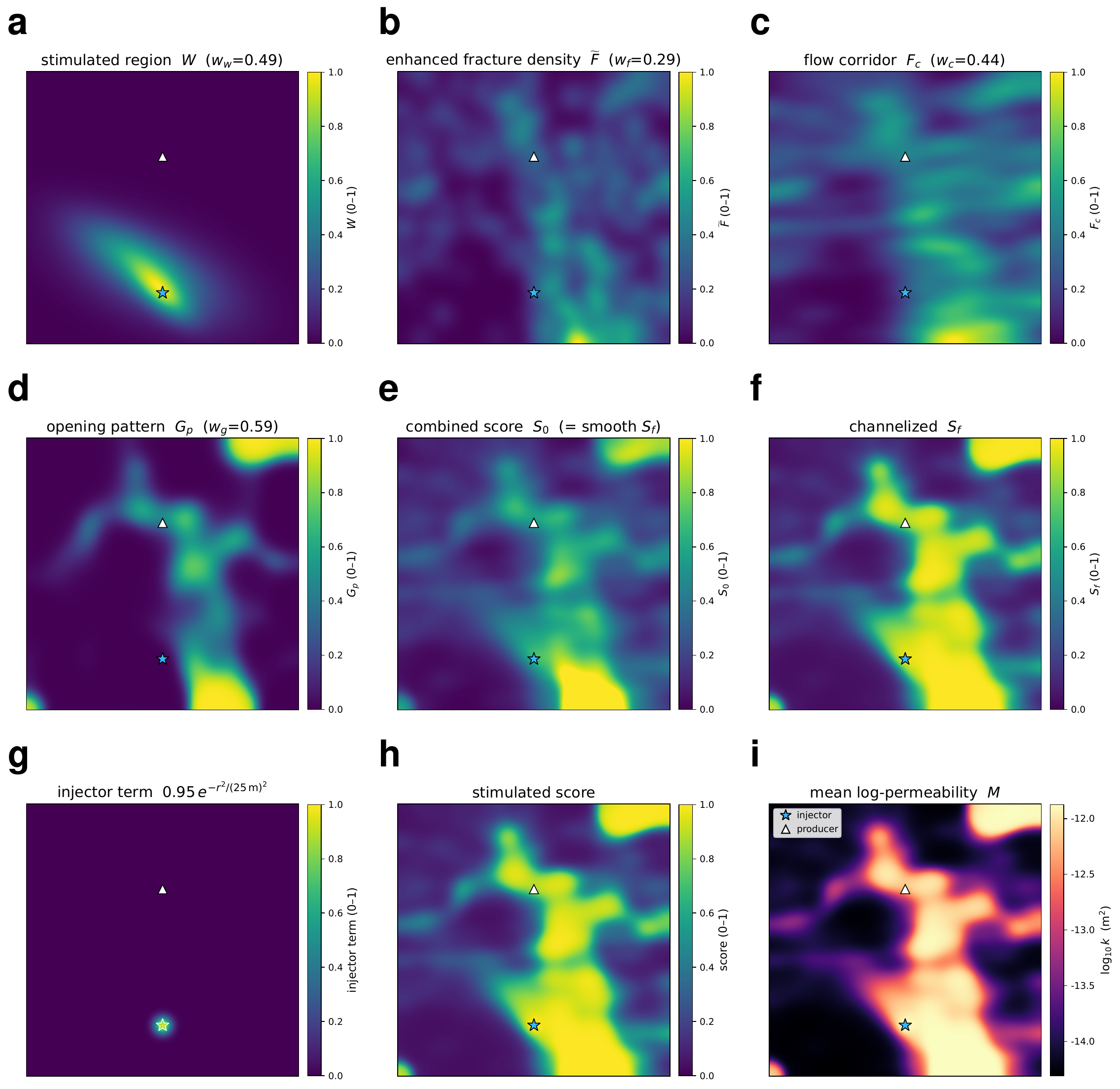}
\caption{\textbf{Construction of the mean log-permeability field.} \textbf{a}, Stimulated region $W$. \textbf{b}, Stimulation-enhanced fracture density $\widetilde F$. \textbf{c}, Flow corridor $F_c$. \textbf{d}, Fracture-opening pattern $G_p$. The fields in \textbf{a--d} lie in $[0,1]$; panel titles give the sampled weights. \textbf{e}, Clipped weighted sum $S_0$, which equals $S_f$ for smooth fields. \textbf{f}, Channelized $S_f$, used in this example. \textbf{g}, Injector term. \textbf{h}, Resulting score. \textbf{i}, Mean log-permeability $M$ ($\star$ injector, \textcolor{black}{$\triangle$ producer}). Construction parameters are specified in Supplementary Section~\ref{app:permeability}.}
\label{fig:mconstruction}
\end{figure}

The binary fracture-trace map $F$ is resolved at approximately $0.67$~m per pixel. We write $\mathcal S_{01}[A]=(A-\min A)/(\max A-\min A)$ for rescaling a spatial field to $[0,1]$, and $\ast$ for spatial convolution. The construction uses the spatial fields defined below (Supplementary Fig.~\ref{fig:mconstruction}):
\begin{itemize}
\item \textbf{Fracture density:} $E=\mathcal S_{01}[F\ast K_{\rm ell}]$. An elliptical Gaussian kernel $K_{\rm ell}$ averages the local concentration of fracture traces. This scalar density field supplies the fracture information used in the corridor, stimulation-enhanced density and opening pattern.
\item \textbf{Stimulated region:} $W$. A superposition of 1 to 3 rotated anisotropic Gaussian functions with random aspect ratios and orientations, defining the approximate spatial extent of the stimulated reservoir volume. One function is centered on the injection well, with a characteristic radius of $70$–$140$~m and unit weight, while up to 2 additional functions are placed $60$–$200$~m away. The combined field approximates the elliptical or irregular stimulated reservoir volume (SRV) inferred from a microseismic event cloud, with the stimulation intensity generally strongest near the well and decreasing outward.
\item \textbf{Flow corridor:} $F_c$. The fracture-density field $E$ smoothed with a strongly elongated anisotropic Gaussian kernel having a long axis of approximately $100$~m, a short axis of several tens of meters, and a random orientation.
\item \textbf{Stimulation-enhanced fracture density:} $\widetilde F$. This term combines the effects of fracture density and stimulation. The fracture density is therefore amplified inside the stimulated region through the formula $E\,(1+W)$, and the product is smoothed at a length scale of roughly $30$~m, turning the sharp fracture traces into a smooth, connected field concentrated in the stimulated, densely fractured rock.
\item \textbf{Fracture-opening pattern:} $G_p$. Localized fracture opening, where dilation increases fracture aperture and permeability; unlike $W$ and $\widetilde{F}$, $G_p$ is not tied to the stimulated region. A smooth Gaussian random field $G_n$ (Gaussian smoothing width $30$--$60$~m) is blended with the same-scale smoothed fracture density $E_s$ to form an intermediate field, $G=\mathcal S_{01}[(1-\beta)G_n+\beta E_s]$, with $\beta\in[0.4,0.8]$. A steep sigmoid is then applied to $G$ to obtain $G_p$, producing near-binary opened zones and additional paths for preferential fluid flow.
\end{itemize}
All these fields lie between 0 and 1. The density field $E$ is an intermediate quantity; the 4 terms combined in the permeability score are $W$, $\widetilde F$, $F_c$ and $G_p$:
\begin{equation}
\begin{aligned}
S_0(\xv)&=\Pi_{[0,1]}\!\big(w_wW+w_f\widetilde F+w_cF_c+w_gG_p\big),\\
S_f(\xv)&=\begin{cases}
S_0(\xv),&\text{smooth fields},\\
[1+\exp(-(S_0(\xv)-\tau_2)/\kappa_2)]^{-1},&\text{channelized fields},
\end{cases}\\
\text{score}(\xv)&=1-[1-S_f(\xv)]\left[1-0.95\exp\!\left(-\frac{\|\xv-\xv_{\rm inj}\|^2}{(25\,\mathrm m)^2}\right)\right].
\end{aligned}
\label{eq:score}
\end{equation}
\textcolor{black}{Here $\Pi_{[0,1]}(z)=\min\{1,z\}$ denotes pointwise projection onto $[0,1]$.} The weights are sampled independently and uniformly from $w_w\in[0.30,0.55]$, $w_f,w_c\in[0.20,0.45]$ and $w_g\in[0.45,0.75]$. Smooth and channelized fields have equal selection probability. For channelized fields, $\tau_2$ is the spatial quantile of $S_0$ at a uniformly sampled level in $[0.55,0.75]$, and $\kappa_2\in[0.08,0.20]$ controls the transition between low and high values. The final term represents a localized permeability enhancement around the injection well, with a decay radius of $25$~m.

The resulting score is then mapped to physical permeability on a logarithmic scale,
\begin{equation}
M(\xv)=\log_{10}k_{\min}+\text{score}(\xv)\big(\log_{10}k_{\max}-\log_{10}k_{\min}\big),
\label{eq:prior}
\end{equation}
where permeability is expressed in m$^2$ and $[k_{\min},k_{\max}]=[4.0\times10^{-15},\,1.35\times10^{-12}]$~m$^2$. The sampled construction parameters define one reservoir characterization and remain fixed when its operating conditions are varied.

\subsubsection{Spatial confidence and permeability uncertainty} The confidence field $C(\xv)\in[0,1]$ describes the assumed strength of local constraints on permeability. Higher values represent locations near informative observations; lower values represent regions where the estimate relies mainly on geological interpretation. The synthetic confidence maps represent possible monitoring configurations. Four contributions describe the spatial coverage of different observation sources:
\begin{itemize}
\item \textbf{Borehole logging and fiber-optic sensing:} These measurements provide local information on fractures and flow near wells~\cite{titov2025fiber,kneafsey2019egs}. We represent this coverage by $C_{{\rm well},j}=a_w\exp(-r_j^2/r_w^2)$, where $r_j$ is distance from well $j$, $a_w\in[0.80,0.95]$ and the decay radius $r_w\in[25,60]$~m. The injector is at $(0,-250)$~m. A second footprint, when present, surrounds a monitoring well at $(0,y_t)$, with $y_t\sim\mathcal U(50,350)$~m sampled independently of the future producer location. The well contributions combine as $C_{\rm well}=1-\prod_j(1-C_{{\rm well},j})$.

\item \textbf{Tracer and pressure-interference tests:}
These tests provide information on fluid transport and hydraulic connectivity between wells, rather than direct measurements of local properties~\cite{ren2023comprehensive,ren2021multiscale}. We represent their information coverage as $C_{\rm corr}=a_c\exp(-r_c^2/b_c^2)$, where $r_c$ is the distance to the line segment connecting the injector and monitoring well, $a_c\in[0.35,0.70]$ controls the maximum coverage weight, and $b_c\in[60,150]$~m controls the spatial extent of the information coverage around this line segment.

\item \textbf{Microseismic monitoring:} The contribution $C_{\rm seis}$ follows a Gaussian footprint around the injector, with decay radius $180$--$320$~m, weighted by $0.35+0.65E_c$, where $E_c\in[0,1]$ is smoothed local fracture density. This footprint is rescaled and multiplied by an amplitude in $[0.40,0.80]$.
\item \textbf{Regional geological information:} A uniform contribution $C_{\rm bg}\in[0.03,0.15]$ represents weak constraints from regional geological interpretation and nearby wells.
\end{itemize}
The combined confidence is
\begin{equation}
C=1-(1-C_{\rm bg})(1-C_{\rm well})(1-C_{\rm corr})(1-C_{\rm seis}).
\label{eq:cmap}
\end{equation}
Under this prescribed rule, overlapping observation coverage increases confidence. The regional background is always present. The other contributions occur in different combinations across characterizations, ranging from sparse monitoring to extensive, spatially overlapping coverage.

Confidence determines the local standard deviation of log-permeability,
\begin{equation}
\begin{aligned}
S(\xv)&=S_{\min}+\big(1-C(\xv)\big)(S_{\max}-S_{\min}),\\
S_{\min}&=0.05\decu,\qquad S_{\max}\sim\mathcal U(0.15,0.5)\decu.
\end{aligned}
\label{eq:samp_amp}
\end{equation}
One decade corresponds to a factor of 10 in permeability.

Spatially correlated realizations are drawn on the sampling grid as
\begin{equation}
\begin{aligned}
\mv_{\rm s}\mid M,C,S_{\max}&\sim\Ndist(\bm M,\bm\Sigma_M),\qquad \bm\Sigma_M=\bm D_S\bm R_\ell\bm D_S,\\
\mv_{\rm s}^{(j)}&=\bm M+\bm D_S\bm L_{\rm corr}\bm\eta^{(j)},\qquad \bm\eta^{(j)}\sim\Ndist(\bm0,\bm I),
\end{aligned}
\label{eq:sample}
\end{equation}
where $\bm M$ collects the values $M(\xv_i)$ at the sampling-grid points $\xv_i$, $\bm D_S$ is diagonal with $[\bm D_S]_{ii}=S(\xv_i)$, and $\bm L_{\rm corr}\bm L_{\rm corr}^{\mathsf T}=\bm R_\ell$. The squared-exponential correlation matrix has entries $[\bm R_\ell]_{ij}=\exp[-\|\xv_i-\xv_j\|^2/(2\ell^2)]$, with $\ell=120$~m. The perturbations are sampled on a $64\times64$ grid, interpolated to the $400\times400$ FE permeability grid and added to $M$ there. The resulting permeability is clipped to $[4.0\times10^{-16},\,4.3\times10^{-12}]$~m$^2$.

\subsection{Thermo--hydro--mechanical finite-element model}\label{app:thm}

\begin{figure}[!htbp]
\centering
\includegraphics[width=\textwidth]{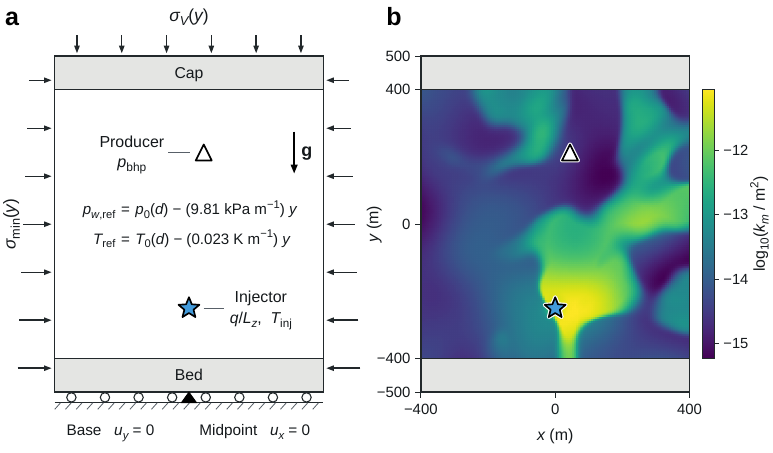}
\caption{\textbf{Illustration of the two-dimensional geothermal reservoir model.} \textbf{a}, Initial and boundary conditions. Vertical compression is uniform along the top boundary, and horizontal compression increases with depth along both sides. Gravitational acceleration is uniform and directed downward. The base is fixed vertically and its midpoint is also fixed horizontally. All outer boundaries are impermeable and adiabatic. The vertical coordinate $y$ increases upward from the reservoir center at depth $d$, where the initial pressure and temperature are $p_0(d)$ and $T_0(d)$. The injector (star) supplies water at temperature $T_{\rm inj}$ and mass rate $q/L_z$ per unit thickness. The producer (triangle) has a prescribed bottom-hole pressure $p_{\rm bhp}$. \textbf{b}, Reference permeability in the first test reservoir used for history matching, shown as $\log_{10}(k_m/\mathrm{m}^2)$. Grey bands mark the cap and bed.}
\label{fig:thmsetup}
\end{figure}

The forward problem is solved with a two-dimensional, quasi-static thermo--hydro--mechanical (THM) finite-element model implemented in MOOSE PorousFlow~\cite{permann2020moose,wilkins2020porousflow}. The domain contains an $800\times800$~m reservoir block and 2 $100$-m-thick layers above and below it (Supplementary Fig.~\ref{fig:thmsetup}). \textcolor{black}{The section lies in the $\sigma_{\min}$--$\sigma_V$ plane, normal to the direction of least compression stress $\sigma_{\max}$, which aligns with the laterals,} and represents a stage of effective thickness $L_z=5$~m. The mechanical model assumes plane strain: the out-of-plane total strain increment is 0, while the out-of-plane stress responds to deformation and temperature changes. Reference elastic and poroelastic properties use mean values derived from CUBO well-log measurements at depths of approximately $3$~km~\cite{fulton2024subsurface,beckers2024egs}.

\subsubsection{Governing equations}
The primary variables are solid displacement $\bm u_s$, pore pressure $p_w$ and temperature $T$. The pore space is fully saturated with single-phase water. \textcolor{black}{Throughout the equations and figures, the total and effective stress tensors follow the continuum-mechanics convention: normal stresses are positive in tension and negative in compression. A positive pore pressure $p_w$ tends to dilate the pores, which is equivalent to a tensile stress if the solid skeleton is unconstrained.} In the small-strain, solid-following Lagrangian formulation, the quasi-static momentum, energy and water-mass balances are~\cite{wilkins2020porousflow}
\begin{equation}
\begin{aligned}
\nabla\!\cdot\boldsymbol\sigma^{\rm eff}
-\alpha_B\nabla p_w+\bar\rho\,\bm g
&=\bm 0,\\
\frac{\partial\mathcal E}{\partial t}
+\mathcal E\nabla\!\cdot\dot{\bm u}_s
+\nabla\!\cdot\bm F_T-q_T
&=0,\\
\frac{\partial M_w}{\partial t}
+M_w\nabla\!\cdot\dot{\bm u}_s
+\nabla\!\cdot\bm F_w-q_w
&=0.
\end{aligned}
\label{eq:thm_governing}
\end{equation}
Here $\boldsymbol\sigma^{\rm eff}=\boldsymbol\sigma^{\rm tot}+\alpha_Bp_w\bm I$ is Biot effective stress, $\boldsymbol\sigma^{\rm tot}$ is total stress and $\bm I$ is the identity tensor. The effective bulk density $\bar\rho=2772.68$~kg\,m$^{-3}$ balances the prescribed vertical stress gradient. The single-phase closures are
\begin{equation}
\begin{gathered}
\mathcal E=(1-\phi)\rho_R C_R T+\phi\rho_w E_w,
\qquad
\bm F_T=-\lambda\nabla T+h_w\bm F_w,
\\[5pt]
M_w=\phi\rho_w,
\qquad
\bm F_w=\rho_w\bm v_w,
\qquad
\bm v_w=-\frac{\bm k}{\mu_w}(\nabla p_w-\rho_w\bm g).
\end{gathered}
\label{eq:thm_closures}
\end{equation}
\textcolor{black}{Here $t$ is time; $\partial/\partial t$ and the overdot denote time derivatives following the solid skeleton. The vector $\bm g$ is gravitational acceleration, $\phi$ is porosity and $\alpha_B$ is the Biot coefficient. The quantities $\mathcal E$ and $M_w$ are energy and water mass per current bulk volume; $\bm F_T$ and $\bm F_w$ are their fluxes, and $q_T$ and $q_w$ are the corresponding source densities. Rock-grain density and specific heat capacity are $\rho_R$ and $C_R$; $\lambda$ is isotropic thermal conductivity, $\bm k$ is the permeability tensor and $\bm v_w$ is Darcy velocity relative to the solid skeleton. Water density, viscosity, specific internal energy and specific enthalpy are $\rho_w$, $\mu_w$, $E_w$ and $h_w$, respectively.}

\subsubsection{Constitutive assumptions and material properties}
Water density, internal energy and enthalpy depend on pressure and temperature through IAPWS-IF97~\cite{wagner2000iapws}; viscosity follows the IAPWS 2008 formulation~\cite{iapws2008viscosity}. Rock-grain density, specific heat capacity and isotropic thermal conductivity are 2800~kg\,m$^{-3}$, 1000~J\,kg$^{-1}$\,K$^{-1}$ and 2.8~W\,m$^{-1}$\,K$^{-1}$ throughout the reservoir, cap and bed layers~\cite{beckers2024egs}.

The solid skeleton obeys small-strain isotropic linear elasticity,
\begin{equation}
\boldsymbol\sigma^{\rm eff}=\boldsymbol\sigma_0^{\rm eff}+\mathbb D_e:\big[\boldsymbol\varepsilon(\bm u_s)-\alpha_T(T-T_{\rm ref})\bm I\big],
\label{eq:thm_elasticity}
\end{equation}
\textcolor{black}{where $\boldsymbol\sigma_0^{\rm eff}$ is the initial effective stress, $\boldsymbol\varepsilon$ is the small-strain tensor, $T_{\rm ref}$ is the initial temperature and the colon denotes double contraction. The drained elastic tensor $\mathbb D_e$ is specified by Young's modulus $E=31$~GPa and Poisson's ratio $\nu=0.32$. The linear thermal-expansion coefficient is $\alpha_T=10^{-5}$~K$^{-1}$ and the Biot coefficient is $\alpha_B=0.58$. These properties are uniform across the reservoir, cap and bed.}

\subsubsection{Porosity and permeability evolution}
Let $\varepsilon_v=\operatorname{tr}\boldsymbol\varepsilon$, $\delta\varepsilon_v=\varepsilon_v-\varepsilon_{v,\rm ref}$, $\delta p_w=p_w-p_{w,\rm ref}$ and $\delta T=T-T_{\rm ref}$. The reference fields are the initial pressure and temperature, with $\varepsilon_{v,\rm ref}=0$. Porosity, defined as pore volume per current bulk volume, follows the linear thermo-poroelastic relation~\cite{detournay1993fundamentals,coussy2004}
\begin{equation}
\begin{aligned}
\phi&=\phi_{\rm ref}+A_P\delta p_w+A_T\delta T+A_\varepsilon\delta\varepsilon_v,\\
A_P&=\frac{\alpha_B-\phi_{\rm ref}}{K_s},\qquad
A_T=-3\alpha_T(\alpha_B-\phi_{\rm ref}),\qquad A_\varepsilon=\alpha_B.
\end{aligned}
\label{eq:porosity}
\end{equation}
The grain bulk modulus is $K_s=E/[3(1-2\nu)(1-\alpha_B)]=68.34$~GPa. For the reservoir, $\phi_{\rm ref}=0.039$, giving $A_P=7.916\times10^{-12}$~Pa$^{-1}$, $A_T=-1.623\times10^{-5}$~K$^{-1}$ and $A_\varepsilon=0.541$. The cap and bed use $\phi_{\rm ref}=10^{-3}$ and the corresponding coefficients from Eq.~\eqref{eq:porosity}. Porosity has a lower bound of 0.

The reservoir is an equivalent continuum with locally isotropic permeability, $\bm k=k\bm I$. Its reference permeability $k_m(\xv)=10^{m(\xv)}$ is a realization constructed from the fracture information and confidence model in Supplementary Sections~\ref{app:dfn}--\ref{app:permeability}. Changes in porosity alter reservoir permeability through Kozeny--Carman scaling,
\begin{equation}
k(\xv,t)=k_m(\xv)
\left(\frac{\phi(\xv,t)}{\phi_{\rm ref}}\right)^3
\left(\frac{1-\phi_{\rm ref}}{1-\phi(\xv,t)}\right)^2.
\label{eq:kc}
\end{equation}
This equivalent permeability accounts for the presence of fractures. Pressure, temperature and displacement are solved throughout the continuum. In the cap and bed, porosity evolves according to Eq.~\eqref{eq:porosity}, while permeability remains fixed at $10^{-18}$~m$^2$.

\subsubsection{Initial state and boundary conditions}
The vertical coordinate $y$ increases upward from the reservoir center. At the reference depth $d_{\rm ref}=3.06$~km, the initial center pressure is $30$~MPa and temperature is $354.15$~K. The initial pressure and temperature fields within each modeled domain are
\begin{equation}
\begin{aligned}
p_{w,\rm ref}(y;d)&=p_0(d)-(9.81~\mathrm{kPa\,m^{-1}})y,\\
T_{\rm ref}(y;d)&=T_0(d)-(0.023~\mathrm{K\,m^{-1}})y,\\
p_0(d)&=(30~\mathrm{MPa})\frac{d}{d_{\rm ref}},\\
T_0(d)&=354.15~\mathrm K+(25~\mathrm{K\,km^{-1}})(d-d_{\rm ref}).
\end{aligned}
\label{eq:thm_initial}
\end{equation}
For the variable-depth cases, $d \sim \mathcal{U}(2.4, 3.6)$~km, the stage-center reference pressure follows a near-hydrostatic depth trend of approximately 9.81~MPa~km$^{-1}$. The stage-center temperature is adjusted with depth using a representative geothermal gradient of 25~K~km$^{-1}$, consistent with estimates for central New York State~\cite{stutz2015geothermal}. Within each modeled section, the vertical temperature gradient is set to 23~K~km$^{-1}$ based on CUBO observations~\cite{beckers2024egs}.

\textcolor{black}{The centerline initial total principal stresses are $\sigma_{\min}=-103.4$~MPa, $\sigma_V=-78.6$~MPa and $\sigma_{\max}=-70.7$~MPa,} prescribed by extrapolating preliminary CUBO stress estimates to approximately 3~km depth~\cite{pinilla2023preliminary}. The reference stress profiles are held fixed across reservoir depths. Their upward gradients are \textcolor{black}{$+0.0488$, $+0.0272$ and $+0.0265$}~MPa\,m$^{-1}$, respectively. All 3 components are used to initialize the
corresponding Biot-effective stress within the domain. Tractions corresponding to \textcolor{black}{$\sigma_{\min}(y)$} and $\sigma_V(y)$ are imposed on the lateral and top boundaries, respectively. Vertical displacement is fixed along the base; horizontal displacement is fixed only at the base midpoint to remove rigid-body motion. All outer boundaries have zero fluid flux and zero heat flux, so the model excludes fluid exchange and thermal recharge from beyond the domain.

\subsubsection{Injection and production wells}
The injector at $(0,-250)$~m supplies the stage mass rate $q$ at temperature $T_{\rm inj}$. Its source strength in the two-dimensional equations is $q/L_z$, and the associated energy source uses water enthalpy at $T_{\rm inj}$ and the local pressure. The producer location and bottom-hole pressure vary between scenarios. The prescribed final pressure is $p_{\rm bhp}=p_{w,\rm ref}(\xv_{\rm prod})-\Delta p_{\rm draw}$, with drawdown $\Delta p_{\rm draw}$ sampled from $4$ to $14$~MPa. A linear ramp takes the well pressure from its local initial value to $p_{\rm bhp}$ over the first $2{,}000$~s.

Production is represented by a Peaceman well condition~\cite{peaceman1983}. The pressure difference between the well-containing element and the prescribed bottom-hole pressure determines the flow rate through a well index and the local fluid mobility. Produced heat is removed with the fluid enthalpy. Both wells use the same unit-thickness formulation; the production mass and energy rates are multiplied by $L_z$ to obtain the total mass and energy rates for the stage.

\subsubsection{Discretization and solution}
Triangular first-order Lagrange elements discretize pressure, temperature and the 2 displacement components. The coupled nonlinear equations are solved by Newton iteration with the full Jacobian and a MUMPS direct linear solver. Adaptive time steps advance each simulation to $3.16\times10^8$~s, approximately 10 years.

\subsection{Simulation database and data partitioning}\label{app:data_split}

Each FE realization provides cooling $\Delta T=T_{\rm init}-T$ and pressure change $\Delta p=p_w-p_{w,\rm init}$ on a $160\times128$ grid. The central 128 rows represent the $800\times800$~m reservoir; the remaining rows represent the cap and bed layers. Responses are stored at $11$ times: $7\cdot10^3$; $6.3\cdot10^4$; $5.11\cdot10^5$; $4.095\cdot10^6$; $3.2183\cdot10^7$; $7.9583\cdot10^7$; $1.26983\cdot10^8$; $1.74383\cdot10^8$; $2.21783\cdot10^8$; $2.69183\cdot10^8$; and $3.16\cdot10^8$~s. The fifth, eighth and eleventh times correspond to approximately 1.02, 5.53 and 10.01 years.

A scenario fixes the characterization $(M,C)$, uncertainty amplitude $S_{\max}$, reservoir depth, well locations and operating conditions. Scenarios sharing the same $(M,C)$ pair are assigned to the same data split. All permeability realizations and stored times within a scenario remain together, and the realized permeability fields do not occur in more than one split.

Training and evaluation use successful FE runs with permeability fields generated by the Gaussian perturbations in Eq.~\eqref{eq:sample}, totaling 88,283 realizations across 7,811 scenarios. Training uses 72,939 permeability realizations from 6,582 scenarios. Validation and testing use 6,275 realizations from 542 scenarios and 8,621 realizations from 618 scenarios, respectively. A further 448 realizations from 69 scenarios form the separate pressure holdout. All training stages use the same training set. Distributional comparisons use the 532 test scenarios with at least 4 realizations, comprising 8,370 realizations. \textcolor{black}{At each stored time, FE and GeoUNO responses to the same permeability realizations define empirical distributions of cooling and pressure change within each scenario. The FE and GeoUNO distributions are compared for responses at individual reservoir grid points and for responses averaged over blocks around the wells.}

\subsection{Network architecture and training objective}\label{app:architecture}

\begin{figure}[!htbp]
\centering
\includegraphics[width=\textwidth]{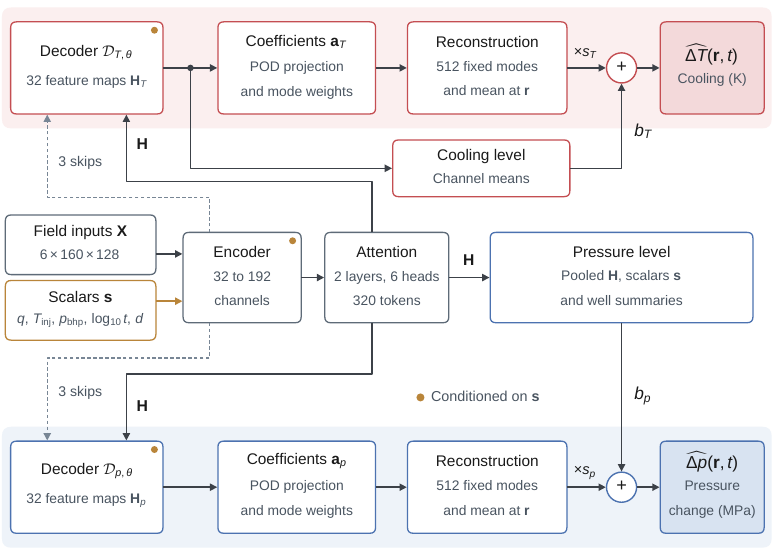}
\caption{\textcolor{black}{\textbf{GeoUNO architecture for cooling and pressure change.}} \textcolor{black}{The shared encoder and attention module feed separate decoders for cooling (top) and pressure change (bottom). Ocher dots indicate conditioning on the 5 scalar inputs. Each decoder projects 32 centered feature maps onto 512 fixed POD modes on the reference grid. Mode-specific weights and biases yield the coefficients. Bilinear interpolation evaluates the modes and mean shape at the query points. The cooling level $b_T$ in Eq.~\eqref{eq:field_reconstruction} is computed from the spatial means of the 32 cooling decoder channels. The pressure level $b_p$ combines pooled encoder features, scalar inputs and well-permeability summaries (Eq.~\eqref{eq:pressure_level_head}). Supplementary Table~\ref{tab:architecture} gives tensor dimensions.}}
\label{fig:arch}
\end{figure}

Supplementary Fig.~\ref{fig:arch} shows the GeoUNO network architecture, and Supplementary Table~\ref{tab:architecture} lists the tensor dimensions. For each realization and forecast time, $\bm X\in\mathbb R^{6\times160\times128}$ contains the encoded field channels, while $\bm s=\bm s(\bm v,t)\in\mathbb R^5$ collects the scalar inputs, as defined in Section~\ref{meth:network}. A learned embedding $\bm e=\mathcal C_\theta(\bm s)\in\mathbb R^{128}$ incorporates operating and temporal information into every convolutional block in the encoder and both decoders through feature-wise linear modulation (FiLM). The shared encoder and attention module $\mathcal E_\theta$ produce a coarse feature array $\bm H\in\mathbb R^{192\times20\times16}$, while 3 intermediate encoder feature arrays $\mathscr S=(\bm S_1,\bm S_2,\bm S_3)$ provide skip connections to both decoders. Their shapes are $32\times160\times128$, $64\times80\times64$ and $128\times40\times32$, respectively. The attention module acts on $320$ spatial tokens of dimension $192$, using 2 layers with 6 heads of dimension $32$. The temperature and pressure decoders $\mathcal D_{\ell,\theta}$ produce dimensionless feature arrays $\bm H_\ell\in\mathbb R^{32\times160\times128}$, with 32 channels for each field $\ell\in\{T,p\}$. The resulting mappings are
\begin{equation}
\begin{aligned}
(\bm H,\mathscr S)&=\mathcal E_\theta(\bm X,\bm e),\\
\bm H_\ell&=\mathcal D_{\ell,\theta}(\bm H,\mathscr S,\bm e)
\in\mathbb R^{32\times160\times128}.
\end{aligned}
\label{eq:encoder_decoder_maps}
\end{equation}
\par

The scalar $b_p$ in Eq.~\eqref{eq:field_reconstruction} is the predicted mean pressure change over the full $160\times128$ reference grid, including the cap and bed layers, in MPa. We predict this mean separately from spatial variations to capture changes in the overall pressure level. The pressure-level head $\mathcal B_\theta$ combines the spatial average and maximum of $\bm H$, scalar inputs $\bm s$, pooled spatial features $\bm P_\theta(\bm H)$ and well-permeability summaries $\bm q_{\rm well}(\bm X)$. The pressure-level prediction is given by the following expression, with $;$ denoting vector concatenation,
\begin{equation}
\begin{aligned}
\bm z_p&=\big[\operatorname{avg}\bm H;\operatorname{max}\bm H;\bm s;
\bm P_\theta(\bm H);\bm q_{\rm well}(\bm X)\big]\in\mathbb R^{657},\\
b_p&=s_{p,\mathrm{mean}}\mathcal B_\theta(\bm z_p).
\end{aligned}
\label{eq:pressure_level_head}
\end{equation}
The vectors $\operatorname{avg}\bm H,\operatorname{max}\bm H\in\mathbb R^{192}$ contain the spatial mean and maximum, respectively, of each channel of $\bm H$ over its $20\times16$ grid. The vector $\bm P_\theta(\bm H)\in\mathbb R^{256}$ is obtained from a learned $1\times1$ convolution to $16$ channels, GELU activation and average pooling onto a $4\times4$ grid, followed by flattening the $16\times4\times4$ array. Together with $\bm s\in\mathbb R^5$ and $\bm q_{\rm well}\in\mathbb R^{12}$, these give $192+192+5+256+12=657$ inputs. For each well and Gaussian radius of 6, 24 and 96~m, $\bm q_{\rm well}$ contains the weighted mean of encoded log-permeability and the logarithm of encoded harmonic-mean permeability. The head $\mathcal B_\theta:\mathbb R^{657}\to\mathbb R$ has hidden widths $256$ and $128$ with GELU activations; its dimensionless output is scaled by the fixed training pressure-field standard deviation $s_{p,\mathrm{mean}}$ to give $b_p$ in MPa.
\par

Eq.~\eqref{eq:field_reconstruction} reconstructs both fields from the POD coefficients $\bm a_\ell\in\mathbb R^{512}$, obtained from the mode-feature array $\bm Z_\ell\in\mathbb R^{512\times32}$ through Eq.~\eqref{eq:pod_projection} (Supplementary Section~\ref{app:pod_basis}). The temperature level is $b_T=s_T[\beta_T+\sum_{k=1}^{32}w_{Tk}\langle H_{Tk}\rangle_{\Omega_{\rm full}}]$ in K, where $\Omega_{\rm full}$ is the full reference grid and $\bm w_T=(w_{Tk})_{k=1}^{32}\in\mathbb R^{32}$ and $\beta_T\in\mathbb R$ are learned weights and a bias. Mean shapes and basis functions are centered on this grid, so the predicted fields have spatial averages $b_T$ and $b_p$.
\par

{\color{black}
The training objective, paired RMSE terms and empirical squared MMD are defined in Eqs.~\eqref{eq:training_loss}, \eqref{eq:paired_training_terms} and \eqref{eq:mmd}, respectively.
The normalized joint response vectors $\tilde{\bm u},\tilde{\bm v}\in\mathbb R^{32{,}768}$ contain cooling and pressure change over the $128\times128$ reservoir grid. To measure similarity at multiple scales, we use an equally weighted mixture of 3 Gaussian radial basis function (RBF) kernels,
\begin{equation}
\kappa(\tilde{\bm u},\tilde{\bm v})=\frac13\sum_{f\in\{1/4,1,4\}}
\exp\!\left[-\frac{\|\tilde{\bm u}-\tilde{\bm v}\|^2}{2fb^2}\right],
\label{eq:mmd_kernel}
\end{equation}
where the reference length scale $b$ is based on the median Euclidean distance within the FE ensemble.
\par}

\subsection{Construction of the spatial basis}\label{app:pod_basis}

For each physical variable $\ell\in\{T,p\}$, the representation of Eq.~\eqref{eq:field_reconstruction} comprises a fixed mean array $\bm\mu_\ell$ and 512 POD mode arrays $\{\bm\psi_{\ell r}\}_{r=1}^{512}$, with coefficients depending on the input realization and forecast time. The POD modes are constructed from 13,164 FE response fields (2 per training scenario). Each field is scaled by $s_\ell$ and centered by its spatial mean. The average of the resulting fields defines $\bm\mu_\ell$, which is subtracted before applying randomized singular-value decomposition~\cite{halko2011randomized}. The retained modes are orthonormal under the reference-grid inner product, with zero spatial mean and unit variance over the $N_{\rm grid}=160\times128$ cells. Both $\bm\mu_\ell$ and the POD mode arrays $\bm\psi_{\ell r}$ remain fixed during training.

\textcolor{black}{For each input realization and forecast time, the decoder produces $\bm H_\ell\in\mathbb R^{32\times160\times128}$. The value of channel $k$ at grid point $\xv_q$ is the scalar $H_{\ell k}(\xv_q)$, with $k=1,\ldots,32$. Each POD mode aggregates these features using its own learned channel weights:
\begin{equation}
\begin{aligned}
z_{\ell rk}&=\frac{1}{N_{\rm grid}}\sum_{q=1}^{N_{\rm grid}}
\left[H_{\ell k}(\xv_q)-\bar H_{\ell k}\right]\psi_{\ell r}(\xv_q),\\
a_{\ell r}&=\beta_{\ell r}+\sum_{k=1}^{32}W_{\ell rk}z_{\ell rk},\qquad r=1,\ldots,512,
\end{aligned}
\label{eq:pod_projection}
\end{equation}
where $\bar H_{\ell k}\in\mathbb R$ is the spatial mean of feature map $H_{\ell k}$. The projections coefficients form $\bm Z_\ell=(z_{\ell rk})\in\mathbb R^{512\times32}$, with one row per POD mode and one column per feature channel. The weight matrix $\bm W_\ell=(W_{\ell rk})\in\mathbb R^{512\times32}$ and bias vector $\bm\beta_\ell=(\beta_{\ell r})\in\mathbb R^{512}$ are optimized jointly with the encoder and decoders, yielding the coefficient vector $\bm a_\ell=(a_{\ell r})\in\mathbb R^{512}$. Mode-specific weights allow different spatial modes to use different combinations of the 32 features. }

\subsection{Baseline implementations and model ablations}\label{app:baselines}

\textcolor{black}{DeepONet~\cite{lu2021learning} uses a convolutional branch to produce 512 coefficients per field from the spatial maps and broadcast scalar inputs. Its coordinate trunk takes spatial coordinates augmented with Fourier features, with 3 hidden layers of width 256, with GELU activations including at the output, to learn 512 spatial basis functions shared by both fields. Each field is reconstructed by the branch--trunk inner product plus a learned bias and rescaled to physical units.} 

POD-DeepONet uses the same POD basis functions and mean shapes as GeoUNO, with 512 basis functions for each field, denoted by $\psi_{Tr}$ for temperature and $\psi_{pr}$ for pressure. Its branch network follows the convolutional architecture of Lu et al.~\cite{lu2022fair}, using two convolutional layers followed by a hidden layer of width 1,024 to process the six spatial input maps and five broadcast scalar inputs. For each field, the network outputs a 513-component vector containing the 512 POD coefficients $a_{\ell r}$ and the coefficient $c_{\ell 0}$ of an additional constant basis function. All coefficients are scaled by $1/513$, following the source implementation. The two fields are then reconstructed using Eq.~\eqref{eq:field_reconstruction}, with $b_T=s_Tc_{T0}$ and $b_p=s_{p,\mathrm{mean}}c_{p0}$. 

MIONet~\cite{jin2022mionet} and MIONet-FNN follow the baseline architectures of Jiang et al.~\cite{jiang2024fourier}, with separate networks for each output field. Each employs a convolutional branch for the six spatial maps, a fully connected branch for the four non-time scalar inputs, and a trunk network for log time and spatial coordinates. All three networks produce 512-dimensional feature vectors, with the two branch outputs combined by elementwise multiplication. At each query point, MIONet computes the dot product between the combined branch vector and the trunk vector. MIONet-FNN instead feeds their 512-dimensional elementwise product into a fully connected output network comprising three hidden layers of width 512 each with ReLU activations and a scalar output. This output network is shared across all query points. Both architectures add a learnable scalar bias to the resulting output and restore physical units by multiplying by the corresponding training-set standard deviation, $s_T$ or $s_{p,\mathrm{mean}}$. 

FNO uses Fourier-domain convolutional blocks~\cite{li2020fourier}; U-FNO adds U-Net paths to the Fourier blocks~\cite{wen2022u}; U-Net uses a convolutional encoder--decoder with skip connections~\cite{ronneberger2015unet}. Parameter counts are reported in Supplementary Table~\ref{tab:uniform_training_horizons}.

\subsubsection{Baseline comparison under a uniform training protocol}
Table~\ref{tab:uniform_training_runs} compares GeoUNO with seven baseline configurations, each trained under the same protocol with three random initialization seeds. Each epoch visits all 72,939 training realizations across 6,582 scenarios, and each 11-epoch cycle covers all stored times. All models use batches of eight scenarios, a loss combining paired RMSE with $0.2\,\mathrm{MMD}^2$, and AdamW with weight decay $10^{-4}$ and gradient clipping at 5.

Training comprises two 99-epoch stages. In the first stage, the learning rate follows a cosine decay from $3\times10^{-4}$ to $1.5\times10^{-5}$. The second stage resumes from the final checkpoint with the optimizer state retained. The learning rate is raised to $1.575\times10^{-4}$ and then decays to $1.5\times10^{-5}$ along a cosine schedule indexed over 198 epochs.

Validation uses all 542 validation scenarios at three times and is performed after the first epoch and every eleventh epoch. Testing includes every test realization at all 11 stored times. Supplementary Tables~\ref{tab:uniform_training_horizons} and~\ref{tab:training_epochs} report results of the 10-year errors for all baselines and individual GeoUNO runs, respectively.

\subsubsection{Public CO$_2$-storage benchmark and model comparison}
\label{app:co2_benchmark}
The U-FNO CO$_2$-storage dataset~\cite{wen2022u} contains 4,500 training, 500 validation and 500 test cases on a $96\times200$ radial--vertical grid with 24 stored times. GeoUNO, FNO, U-Net, POD-DeepONet and MIONet are trained from random initialization for 198 epochs with 3 seeds, using the same data and objective; POD functions use training outputs only. AdamW uses a base learning rate of $3\times10^{-4}$, weight decay $10^{-4}$, gradient clipping at 5 and batches of 32 case--time pairs, with a 500-step linear warm-up and cosine decay over the full training schedule to 5\% of the base rate. The objective sums the saturation and pressure-increment RMSEs, each normalized by its training scale and averaged over case--time pairs.

\textcolor{black}{For U-FNO, we evaluate the publicly released 
pretrained models for saturation and pressure without retraining. 
U-FNO uses separate networks for the two fields and follows its 
original training protocol.}

\begin{figure}[!htbp]
\centering
\includegraphics[width=\textwidth]{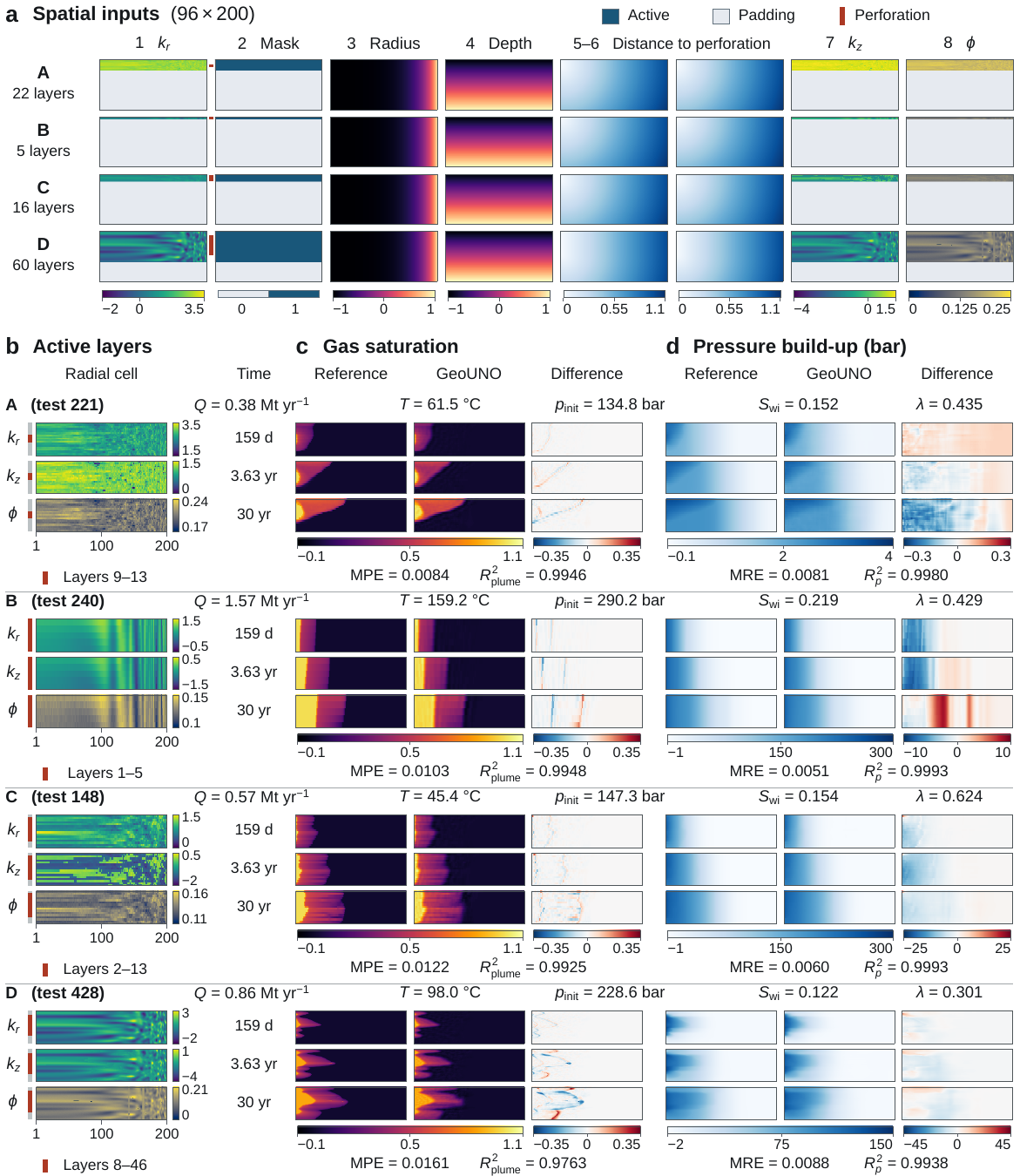}
\caption{\textbf{GeoUNO forecasts for CO$_2$ storage.} \textcolor{black}{\textbf{a}, Spatial inputs. Channels 5 and 6 both give the Euclidean grid distance to the nearest perforation divided by 200. \textbf{b}, Radial and vertical permeabilities $k_r$ and $k_z$ ($\log_{10}(k/\mathrm{mD})$) and porosity $\phi$. \textbf{c}, Gas saturation. \textbf{d}, Pressure build-up. Panels \textbf{b--d} show depth relative to each reservoir's thickness. $S_{\mathrm{wi}}$ denotes irreducible water saturation and $\lambda$ the van Genuchten parameter. GeoUNO was trained on the CO$_2$ benchmark~\cite{wen2022u} with 512 POD modes per field. Differences are predictions minus reference values. Metrics cover all 24 time steps (Supplementary Section~\ref{app:co2_benchmark}).}}
\label{fig:co2_transfer}
\end{figure}

{\color{black}
Following Wen et al.~\cite{wen2022u}, we evaluate the plume mean 
absolute error (MPE), field mean relative error (MRE), 
$R^2_{\mathrm{plume}}$ and $R^2_p$ over 500 test cases and 
24 time steps. Let $S=S_g$ and $p=\Delta p$, with hats denoting 
predictions. For case $i$, $\Omega_i$ denotes the active reservoir 
cells and $\mathcal P_{it}$ denotes the plume region at time $t$, 
including cells where the reference saturation or the absolute 
predicted saturation exceeds $10^{-3}$.
The casewise errors are
\begin{equation}
\begin{aligned}
\mathrm{MPE}_i
&=\frac{1}{T}\sum_{t=1}^{T}
\frac{1}{|\mathcal P_{it}|}
\sum_{x\in\mathcal P_{it}}|\hat S_{itx}-S_{itx}|,\\
\mathrm{MRE}_i
&=\frac{\sum_{t=1}^{T}\sum_{x\in\Omega_i}
|\hat p_{itx}-p_{itx}|}
{T|\Omega_i|(p_i^{\max}-p_i^{\min})},
\end{aligned}
\label{eq:co2_errors}
\end{equation}
where $T=24$. Following the pressure-range normalization of 
Tang et al.~\cite{tang2020surrogate}, $p_i^{\max}$ and $p_i^{\min}$ 
are taken over the reference pressure trajectory of case $i$.

The $R^2$ scores are computed as squared Pearson correlations:
\begin{equation}
R_i^2(q)=\operatorname{Corr}_i(q,\hat q)^2,
\label{eq:co2_r2}
\end{equation}
where the correlation is computed over all plume cells for 
saturation and all active reservoir cells for pressure, across 
the 24 time steps. All spatial cells are equally weighted, and 
the four metrics are averaged equally over test cases.

Supplementary Table~\ref{tab:ufno_benchmark} reports the evaluation 
results, and Supplementary Fig.~\ref{fig:co2_transfer} shows 
example fields.
}

\tableasset[!htbp]{ufno_benchmark}

\subsection{Forecast evaluation metrics}\label{app:forecast_metrics}
Within scenario $s$, $j=1,\ldots,n_s$ indexes the permeability realizations. We write the target FE cooling and pressure-change fields as $u_{T,j}=\Delta T_j$ and $u_{p,j}=\Delta p_j$, with hats denoting model predictions. On the selected grid-cell set $\mathcal A_{s\ell}$, with $\ell\in\{T,p\}$, paired and ensemble-mean RMSE are
\begin{equation}
\begin{aligned}
e_{s\ell}^{\rm pair}(t)
&=\left[\frac{1}{n_s|\mathcal A_{s\ell}|}
\sum_{j=1}^{n_s}\sum_{\xv\in\mathcal A_{s\ell}}
(\hat u_{\ell,j}(\xv,t)-u_{\ell,j}(\xv,t))^2\right]^{1/2},\\
e_{s\ell}^{\rm mean}(t)
&=\left[\frac{1}{|\mathcal A_{s\ell}|}
\sum_{\xv\in\mathcal A_{s\ell}}
(\overline{\hat u}_\ell(\xv,t)-\overline u_\ell(\xv,t))^2\right]^{1/2}.
\end{aligned}
\label{eq:forecast_errors}
\end{equation}
Bars denote ensemble means, and $|\mathcal A_{s\ell}|$ the number of evaluation cells. Whole-field RMSE uses all reservoir cells; near-well RMSE uses the regions $\mathcal B_{s\ell}$ defined below.

For each training run, we average paired RMSE equally over $N_s=618$ test scenarios and $11$ stored times $t_0,\ldots,t_{10}$,
\begin{equation}
E_\ell^{\rm pair}=\frac{1}{11N_s}\sum_{i=0}^{10}\sum_{s=1}^{N_s}e_{s\ell}^{\rm pair}(t_i).
\label{eq:metric_average}
\end{equation}
Table~\ref{tab:uniform_training_runs} reports mean $\pm$ sample standard deviation across 3 independent training runs per model. Ensemble-mean RMSE uses the same scenario--time averaging.

Well responses at time $t$ are arithmetic means over the corresponding 6-m regions,
\begin{equation}
\begin{aligned}
Q_{\ell,j}(t)&=\frac{1}{|\mathcal B_{s\ell}|}\sum_{\xv\in\mathcal B_{s\ell}}u_{\ell,j}(\xv,t),\\
\hat Q_{\ell,j}(t)&=\frac{1}{|\mathcal B_{s\ell}|}\sum_{\xv\in\mathcal B_{s\ell}}\hat u_{\ell,j}(\xv,t).
\end{aligned}
\label{eq:well_averages}
\end{equation}
The sets $\mathcal B_{sT}$ and $\mathcal B_{sp}$ contain grid points within 6~m of the producer and injector, respectively; $|\mathcal B_{s\ell}|$ denotes their number. The producer region contains 1 to 4 points and the injector region 4. Thus $Q_{T,j}(t)$ and $Q_{p,j}(t)$ are FE producer-block cooling (K) and injector-block pressure change (MPa), with hats denoting GeoUNO predictions.

\subsection{Thermal output and cumulative pressure proxy}
\label{app:well_outputs}

To characterize the trade-off between heat extraction and injection pressure requirements, we consider two quantities of engineering interest, the thermal power $W_h$, which measures the rate of heat extraction, and the cumulative pressure proxy $E_p$, which represents 
the cumulative hydraulic work associated with injection-induced pressure buildup. For each realization $j$, these quantities are defined as
\begin{equation}
\begin{aligned}
W_{h,j}(t)&=q c_w[T_0-Q_{T,j}(t)-T_{\rm inj}],\\
E_{p,j}(t)&=\frac{q}{\rho_w^{\rm proxy}}
\int_0^t Q_{p,j}(\tau)\,\mathrm d\tau.
\end{aligned}
\label{eq:cumulative_proxies}
\end{equation}
Here $q$ is the mass flow rate, 
$c_w=4.18\times10^3$~J\,kg$^{-1}$\,K$^{-1}$ is the specific heat capacity of water, $T_0$ is the initial temperature of the producer block, $T_{\rm inj}$ is the injection temperature, and $\rho_w^{\rm proxy}=10^3$~kg\,m$^{-3}$ is the reference water density.
GeoUNO evaluates these quantities using the predicted well responses $\hat Q_{\ell,j}$ in place of the FE responses $Q_{\ell,j}$ defined in Eq.~\eqref{eq:well_averages}. Thermal power and the cumulative pressure proxy are reported in kW and TJ, respectively, for the 5-m stage. Actual pumping energy depends on the injector--producer pressure 
difference and pump efficiency.

\subsection{Permeability prior and observation likelihood}\label{app:prior_likelihood}

For each reservoir, we draw a prior mean field $\textcolor{black}{\bm M_0=\overline M_{\rm train}\bm1+0.5\mathcal I\bm L_{\rm corr}\bm\epsilon_0}$ \cite{rasmussen2006} and hold it fixed throughout inference and across observation configurations. Here $\overline M_{\rm train}$ is the scalar training-wide mean log-permeability, \textcolor{black}{$\bm1$ is the vector of ones on the reservoir grid,} and $\bm\epsilon_0\sim\mathcal N(\bm 0,\bm I)$ is a standard Gaussian vector independently drawn for each reservoir. The prescribed 0.5-dec perturbation uses the correlation factor $\bm L_{\rm corr}$ defined in Eq.~\eqref{eq:permeability_prior}, with $\mathcal I$ interpolating from the $64\times64$ grid.

The inversion prior covariance is defined as $\bm\Sigma_*=\bm\Sigma_{\rm fit}+0.25\bm L_{\rm corr}\bm L_{\rm corr}
^{\mathsf T}$, where $\bm\Sigma_{\rm fit}$ is a stationary covariance estimated on the sampling grid using one log-permeability realization from each of 1,024 training scenarios, after subtracting the training-wide mean. The additional term allows corrections to the initial mean perturbation. We factorize the resulting covariance as $ \bm\Sigma_*=\bm L_*\bm L_*^{\mathsf T}$. This covariance governs inversion uncertainty. Monitoring comparisons use the same prior, truth, standardized noise and initial latent draws for each reservoir.

The observation-error covariance $\bm R_{c,t}$ in the likelihood combines measurement (aleatoric) uncertainty with surrogate approximation error, a source of model (epistemic) uncertainty. Assuming these error sources are independent, $\bm R_{c,t}=\bm R^{\rm ale}_{c,t}+\bm R^{\rm app}_{c,t}$ for observation channel $c$ and time $t$~\cite{kaipio2007approximation,kennedy2001calibration}. For observation blocks $i$ and $j$, the temperature covariance is $[\bm R_{T,t}]_{ij}=(\sigma_T^2+v_{T,t})\delta_{ij}$, whereas the pressure covariance is $[\bm R_{p,t}]_{ij}=(\sigma_p^2+v_{p,t})\delta_{ij}+q_t$. Here, $\sigma_c$ is the prescribed measurement-error standard deviation, $v_{c,t}$ is the local surrogate-error variance, and $\delta_{ij}$ equals 1 when $i=j$ and 0 otherwise. The additional pressure variance $q_t$ represents an additive surrogate prediction error shared by all observation blocks, contributing to both diagonal and off-diagonal entries. The surrogate-error terms $v_{c,t}$ and $q_t$ are estimated from GeoUNO–FE residuals using 4 permeability realizations from each of 30 validation scenarios at every stored time. The resulting covariances are held fixed and used by all inference algorithms.

\clearpage
\section*{Supplementary Figures}

\FloatBarrier

\begin{figure}[!htbp]
\centering
\includegraphics[width=0.97\textwidth]{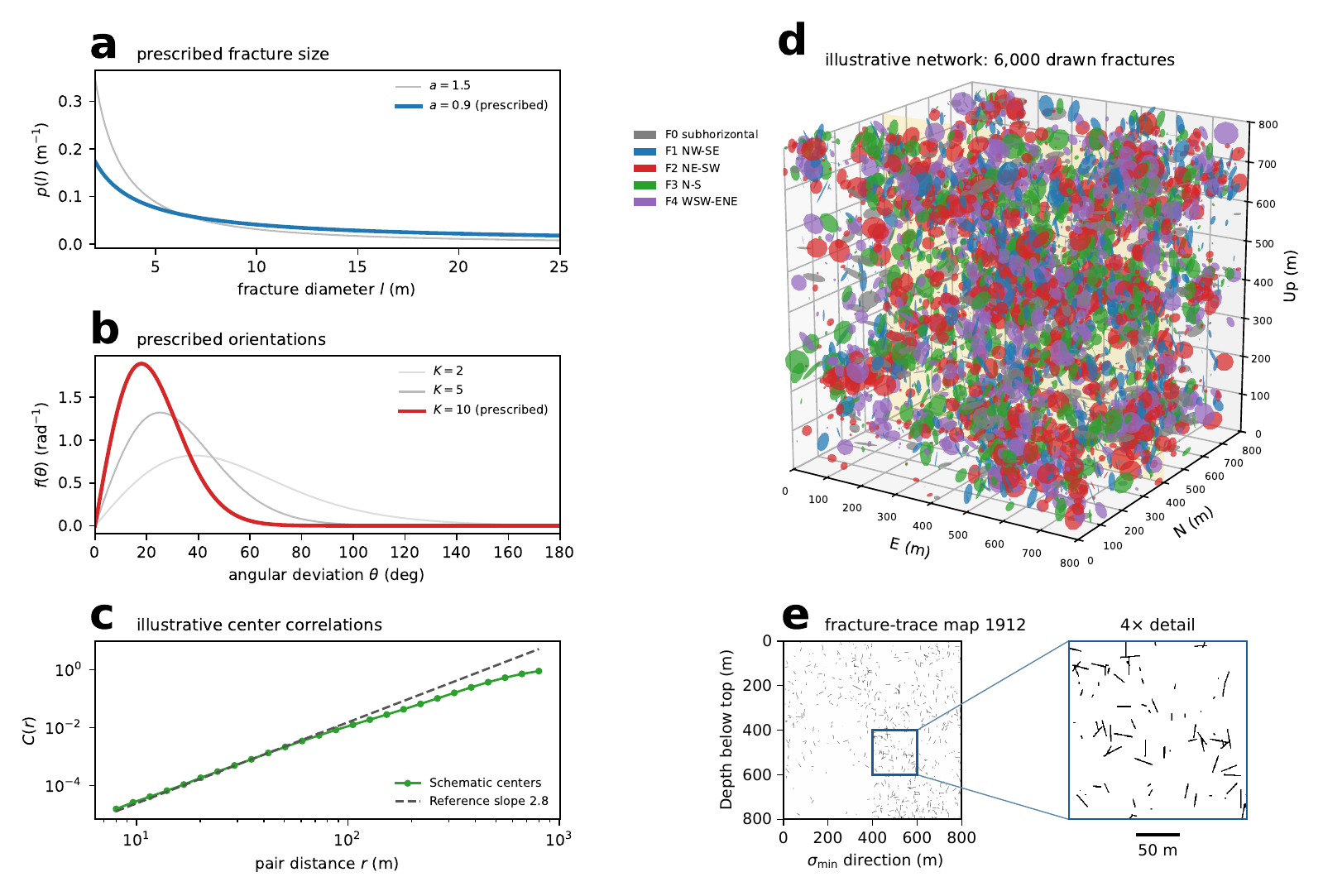}
\caption{\textbf{Statistical fracture network modeled in this study.} \textbf{a}, Truncated power law $n(l)=A_l\,l^{-a}$ for fracture diameters $l\in[2,25]$~m. The blue curve shows the normalized density $p(l)$ for $a=0.9$. \textbf{b}, Fisher distribution of fracture poles about each family mean. The red curve shows the density $f(\theta)$ of the angular deviation $\theta$ for concentration $K=10$. \textbf{c}, Correlation integral $C(r)$ for the fracture centers in \textbf{d}, defined as the fraction of pairs separated by less than $r$. The dashed line shows the reference scaling $r^{D_c}$ with $D_c=2.8$. \textbf{d}, Illustrative three-dimensional discrete fracture network (DFN) with 6,000 fractures in an 800-m cube. Colors indicate fracture families. Diameters are enlarged by a factor of 2.5 for visibility. \textbf{e}, Fracture-trace map $F(\xv)$ from a vertical section (slice 1912) in the $\sigma_{\min}$--$\sigma_V$ plane, normal to the $\sigma_{\max}$ direction. Each of the 20 DFN realizations used to construct the permeability fields contains approximately $8\times10^4$ fractures. Taking 100 parallel sections per realization yields $\nTraceMaps$ trace maps (Supplementary Section~\ref{app:dfn}).}
\label{fig:dfn}
\end{figure}

\FloatBarrier

\FloatBarrier

\begin{figure}[!htbp]
\centering
\includegraphics[width=\textwidth]{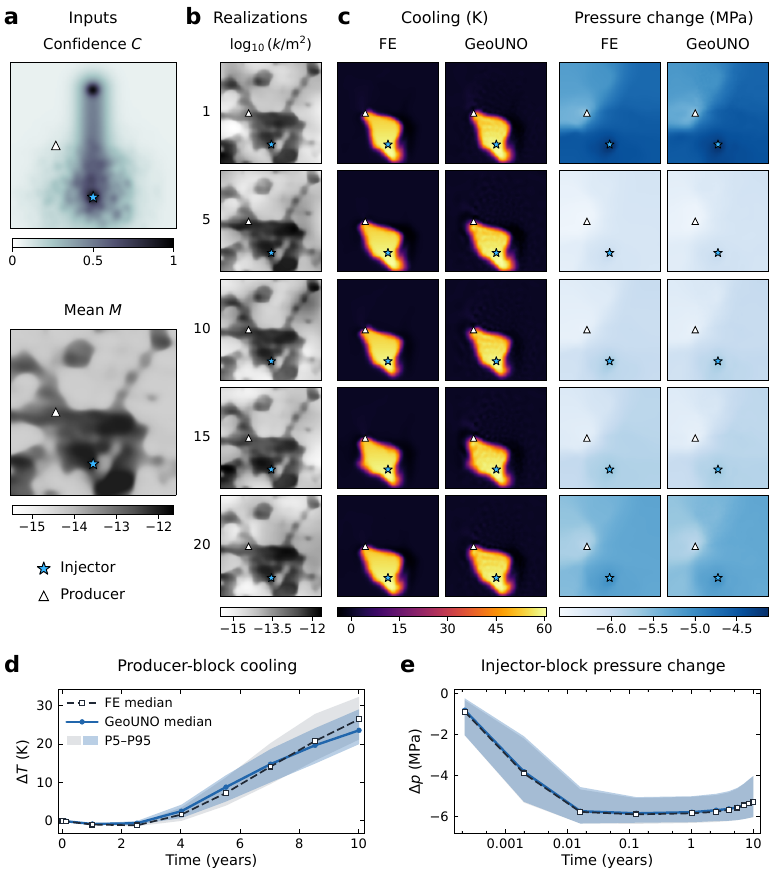}
\caption{\textbf{Paired FE and GeoUNO uncertainty propagation.} One held-out characterization supplies 20 permeability realizations with fixed wells and controls. \textbf{a}, confidence $C$ and mean log-permeability $M$ of the characterization. \textbf{b}, log-permeability fields for realizations 1, 5, 10, 15 and 20. \textbf{c}, their 10-year cooling and pressure-change fields from FE and GeoUNO, with color limits shared within each physical channel. Stars and triangles mark injector and producer. \textbf{d,e}, producer-block cooling and injector-block pressure change for all 20 permeability realizations, averaged over grid points within 6~m of each well: dashed FE and solid GeoUNO medians at the $11$ stored times, with empirical P5--P95 bands. Time is linear in \textbf{d} and logarithmic in \textbf{e}. The bands represent permeability-induced response uncertainty.}
\label{fig:workflow}
\end{figure}

\FloatBarrier

\FloatBarrier

\begin{figure}[!p]
\centering
\includegraphics[width=\textwidth]{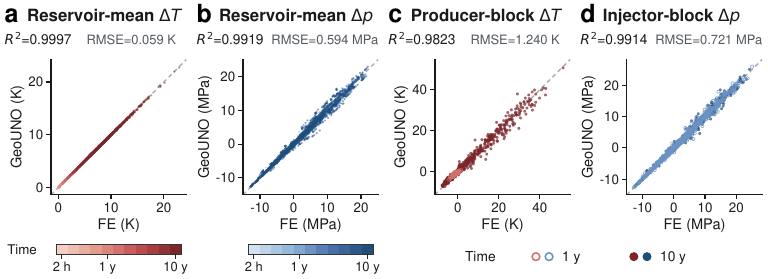}
\caption{\textbf{GeoUNO and FE ensemble means across 618 test scenarios.} \textcolor{black}{Each point compares ensemble means for one scenario at one time. \textbf{a,b}, Cooling and pressure change averaged over the reservoir grid at 11 times, colored by time. \textbf{c,d}, Producer-block cooling and injector-block pressure change at approximately 1 year (open) and 10 years (filled). Dashed lines denote equality. For the points in each panel, $R^2=1-\sum_i(\hat y_i-y_i)^2/\sum_i(y_i-\bar y)^2$, where $y_i$ and $\hat y_i$ are FE and GeoUNO values and $\bar y$ is the FE mean.}}
\label{fig:regress}
\end{figure}

\begin{figure}[!p]\centering
\includegraphics[width=0.93\textwidth]{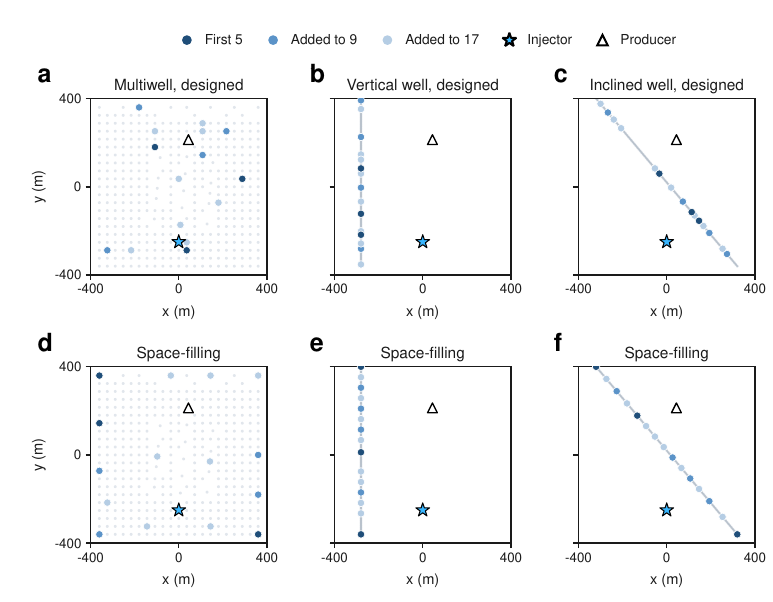}
\caption{\textbf{Monitoring geometries and placement strategies.} The first test reservoir illustrates guided arrays in \textbf{a--c} and geometry-only space-filling arrays in \textbf{d--f}. Columns show unrestricted multiwell access, an independent vertical monitoring borehole and an independent inclined monitoring borehole. Markers distinguish the nested 5-, 9- and 17-location arrays; every count includes the injector and producer. Additional unrestricted locations represent intersections with separate parallel laterals, whereas constrained locations lie along the indicated monitoring borehole.}
\label{fig:monitoring_layouts}\end{figure}

\FloatBarrier

\begin{figure}[!htbp]\centering
\includegraphics[width=\textwidth]{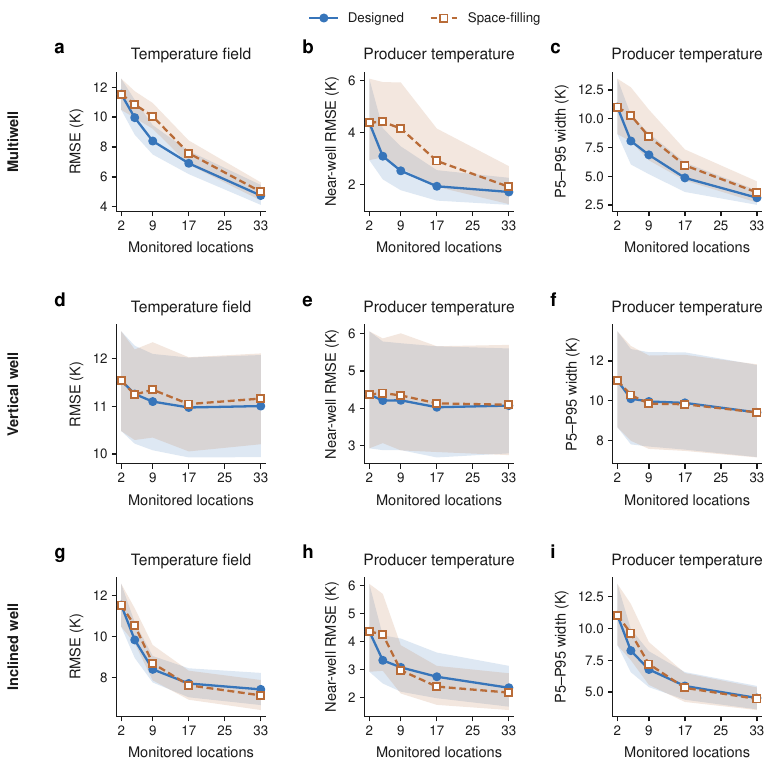}
\caption{\textcolor{black}{\textbf{Temperature forecasts with guided and space-filling monitoring arrays.}} \textcolor{black}{Rows compare guided (solid) and space-filling (dashed) arrays under unrestricted multiwell (\textbf{a--c}), vertical-well (\textbf{d--f}) and inclined-well (\textbf{g--i}) access. Both designs start with the injector and producer. Columns show 10-year temperature RMSE over the reservoir and within 6~m of the producer, followed by the P5--P95 interval width for producer-block temperature. Points show means across 24 reservoirs. Bands show pointwise 95\% intervals from 10,000 bootstrap resamples of the reservoirs.}}
\label{fig:temperature_by_layout}\end{figure}

\FloatBarrier

\begin{figure}[!htbp]\centering
\includegraphics[width=\textwidth]{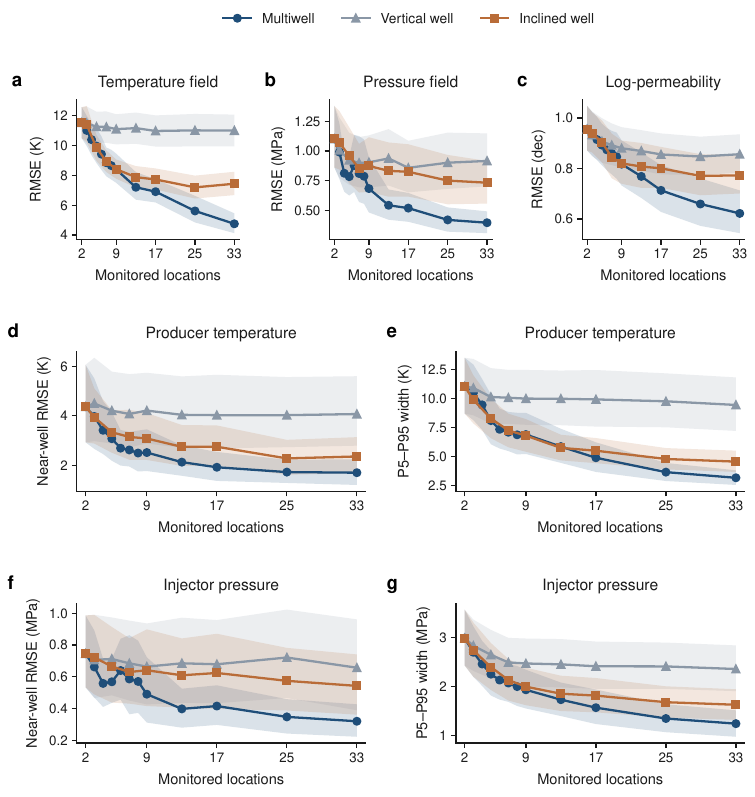}
\caption{\textcolor{black}{\textbf{Ten-year forecasts as the number of monitoring locations increases.}} \textcolor{black}{Each guided array includes both operating wells and retains existing locations as it expands. \textbf{a--c}, Whole-field RMSE for temperature, pressure and log-permeability. \textbf{d,e}, Temperature RMSE within 6~m of the producer and P5--P95 interval width for producer-block temperature. \textbf{f,g}, Corresponding pressure metrics at the injector. RMSE compares ensemble means with FE responses or true log-permeability. Points show means across 24 reservoirs. Bands show pointwise 95\% intervals from 10,000 bootstrap resamples of the reservoirs.}}
\label{fig:monitoring_size}\end{figure}

\FloatBarrier

\begin{figure}[!p]\centering
\includegraphics[width=0.98\textwidth]{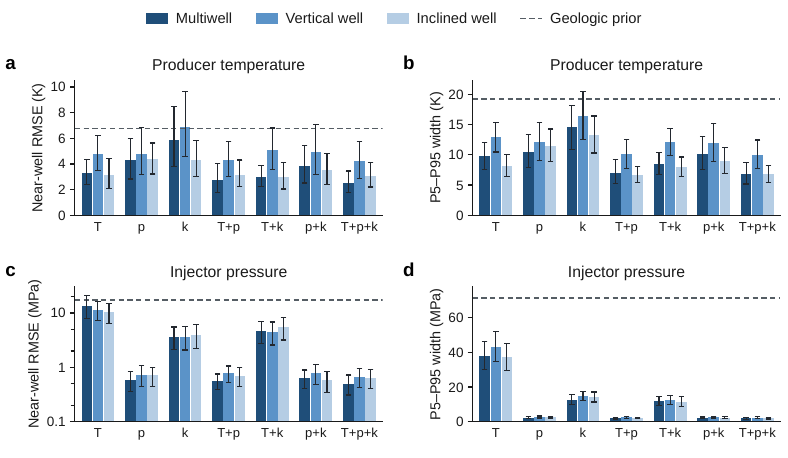}
\caption{\textcolor{black}{\textbf{Ten-year well forecasts by observation type and geometry.}} \textcolor{black}{Each geometry uses 9 guided locations. $T$ and $p$ denote temperature and pressure histories through 4.02 years, and $k$ denotes local permeability measurements. \textbf{a,c}, Temperature RMSE within 6~m of the producer (\textbf{a}) and pressure RMSE within 6~m of the injector (\textbf{c}, log scale). \textbf{b,d}, P5--P95 interval widths for producer-block temperature (\textbf{b}) and injector-block pressure (\textbf{d}). Bars show means across 24 reservoirs with 95\% bootstrap confidence intervals. Dashed lines mark geologic prior means.}}
\label{fig:well_forecasts}\end{figure}

\begin{figure}[!p]\centering
\includegraphics[width=0.98\textwidth]{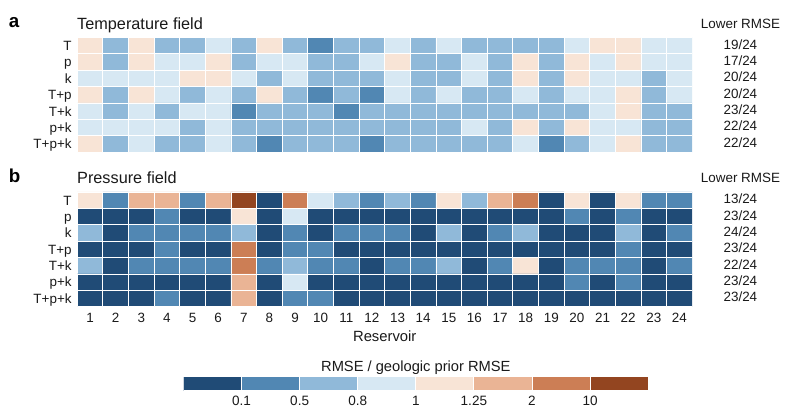}
\caption{\textbf{Ten-year field errors by reservoir.} \textcolor{black}{Rows show observation combinations at 9 guided multiwell locations. Cells show the ratio of forecast to geologic prior RMSE for temperature (\textbf{a}) and pressure (\textbf{b}). Blue indicates lower RMSE and brown higher RMSE. The right column counts reservoirs with lower RMSE.}}
\label{fig:reservoir_errors}\end{figure}

\FloatBarrier

\FloatBarrier

\clearpage
\begingroup
\makeatletter
\setlength{\@fptop}{0pt}
\setlength{\@fpsep}{14pt}
\setlength{\@fpbot}{0pt plus 1fil}
\makeatother
\tableasset[!p]{operating_controls}
\tableasset[!p]{temporal_fields}
\tableasset[!p]{forward_wasserstein}
\tableasset[!p]{temporal_pressure}
\tableasset[!p]{forward_speed}
\tableasset[!p]{inference_cost}
\tableasset[!p]{inverse_well_scores}
\tableasset[!p]{hm_metrics}
\tableasset[!p]{monitoring_budget}
\tableasset[!p]{monitoring_paired}
\tableasset[!p]{monitoring_channels}
\tableasset[!p]{monitoring_horizon}
\tableasset[!p]{architecture}
\tableasset[!p]{training_epochs}
\tableasset[!p]{uniform_training_horizons}
\clearpage
\endgroup

\end{appendices}
\FloatBarrier
\begingroup
\color{black}
\bibliography{references}
\endgroup
\end{document}